\ifdefined\pdfinfoomitdate\pdfinfoomitdate=1\fi
\ifdefined\pdftrailerid\pdftrailerid{}\fi
\ifdefined\pdfsuppressptexinfo\pdfsuppressptexinfo=15\fi
\documentclass[10pt,twocolumn,letterpaper]{article}
\usepackage[pagenumbers]{cvpr}
\usepackage{microtype}
\usepackage{balance}
\usepackage{float}
\usepackage{subcaption}
\usepackage{placeins}
\makeatletter
\newcommand\runinheading{\@startsection{paragraph}{4}{\z@}{0.79625ex \@plus.245ex \@minus.049ex}{-1em}{\normalfont\normalsize\bfseries}}
\makeatother
\usepackage{array}
\newlength{\gainwidth}
\newlength{\gainmethodwidth}
\usepackage{amssymb}
\usepackage{graphicx}
\usepackage{multirow}
\usepackage{colortbl}
\definecolor{heatblue}{RGB}{25,85,155}
\definecolor{heatlow}{RGB}{255,245,170}
\definecolor{heathigh}{RGB}{180,15,38}
\newcommand{\warmheat}[2]{\cellcolor{heathigh!#1!heatlow}\ifnum#1>60\relax\textcolor{white}{#2}\else#2\fi}
\newcommand{\heat}[2]{\cellcolor{heatblue!#1}\ifnum#1>60\color{white}\fi #2}
\definecolor{cvprblue}{rgb}{0.21,0.49,0.74}
\usepackage[pagebackref,breaklinks,colorlinks,allcolors=cvprblue]{hyperref}
\definecolor{frameblue}{RGB}{0,70,180}

\newcommand{\tablehead}[1]{\begin{tabular}[c]{@{}c@{}}#1\end{tabular}}
\newcommand{\tableheadleft}[1]{\begin{tabular}[c]{@{}l@{}}#1\end{tabular}}

\hypersetup{pdftitle={},pdfauthor={},pdfcreator={},pdfproducer={},pdfsubject={},pdfkeywords={}}

\title{RwR: Reconstructing High-Resolution Features\\without Reconstruction Loss}
\author{
{\normalsize MinKyu Lee$^{1}$ \quad Eunseo Koh$^{1}$ \quad Kangmin Seo$^{1}$ \quad Hyun-Cheol Kim$^{2}$ \quad Hyon-Gon Choo$^{2}$ \quad Jae-Pil Heo$^{1\dagger}$}\\[1pt]
{\small $^{1}$Sungkyunkwan University}\\[-3pt]
{\small $^{2}$Electronics and Telecommunications Research Institute}
}
\makeatletter
\patchcmd{\@maketitle}{\vspace*{24pt}}{\vspace*{18pt}}{}{}
\makeatother
\begin{document}
\twocolumn[{
\renewcommand\twocolumn[1][]{#1}
\maketitle
\vspace*{-23pt}
\begin{center}
\resizebox{0.95\textwidth}{!}{\begingroup
\space
\newsavebox{\teaserrowbox}
\newcommand{\teaserrowlabel}[2]{\sbox{\teaserrowbox}{#2}\smash{\llap{\raisebox{0.5\ht\teaserrowbox}{\raisebox{-0.5\height}{\rotatebox{90}{#1}}}\hspace{3pt}}}\usebox{\teaserrowbox}}
\setlength{\tabcolsep}{0pt}
\renewcommand{\arraystretch}{1}
\begin{tabular}{@{}c@{\hspace{3pt}}c@{\hspace{3pt}}c@{\hspace{3pt}}c@{\hspace{3pt}}c@{}}
Raw Feature / RGB & \textcolor{frameblue}{\textbf{RwR (Ours)}} & PixelUp & NAF & AnyUp \\[3pt]
\teaserrowlabel{Feature PCA}{\includegraphics[trim=0pt 32bp 62bp 116bp,clip,width=0.195\textwidth]{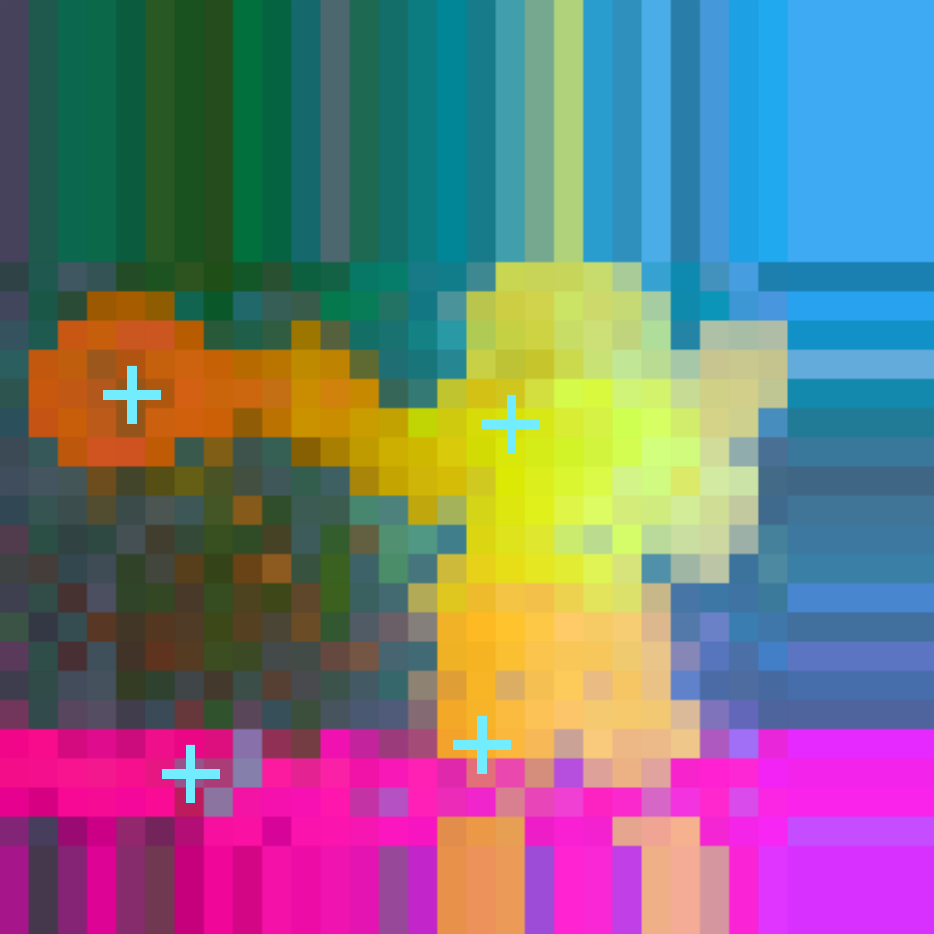}} & \includegraphics[trim=0pt 32bp 62bp 116bp,clip,width=0.195\textwidth]{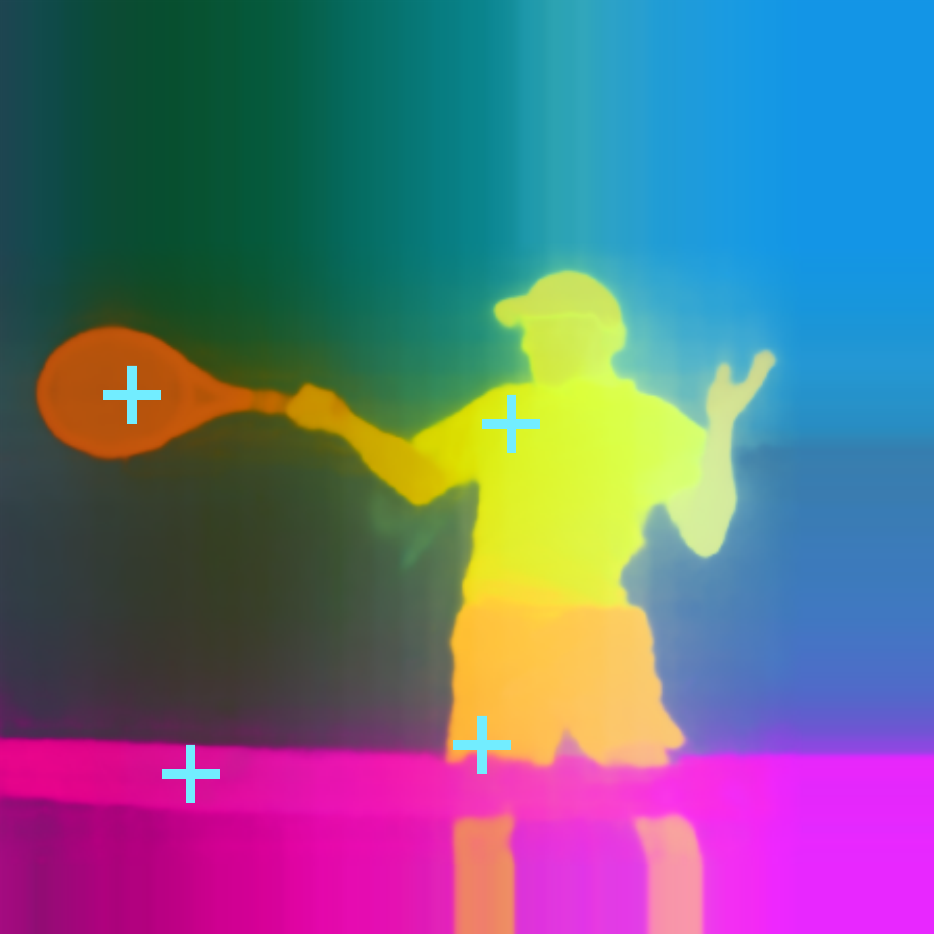} & \includegraphics[trim=0pt 32bp 62bp 116bp,clip,width=0.195\textwidth]{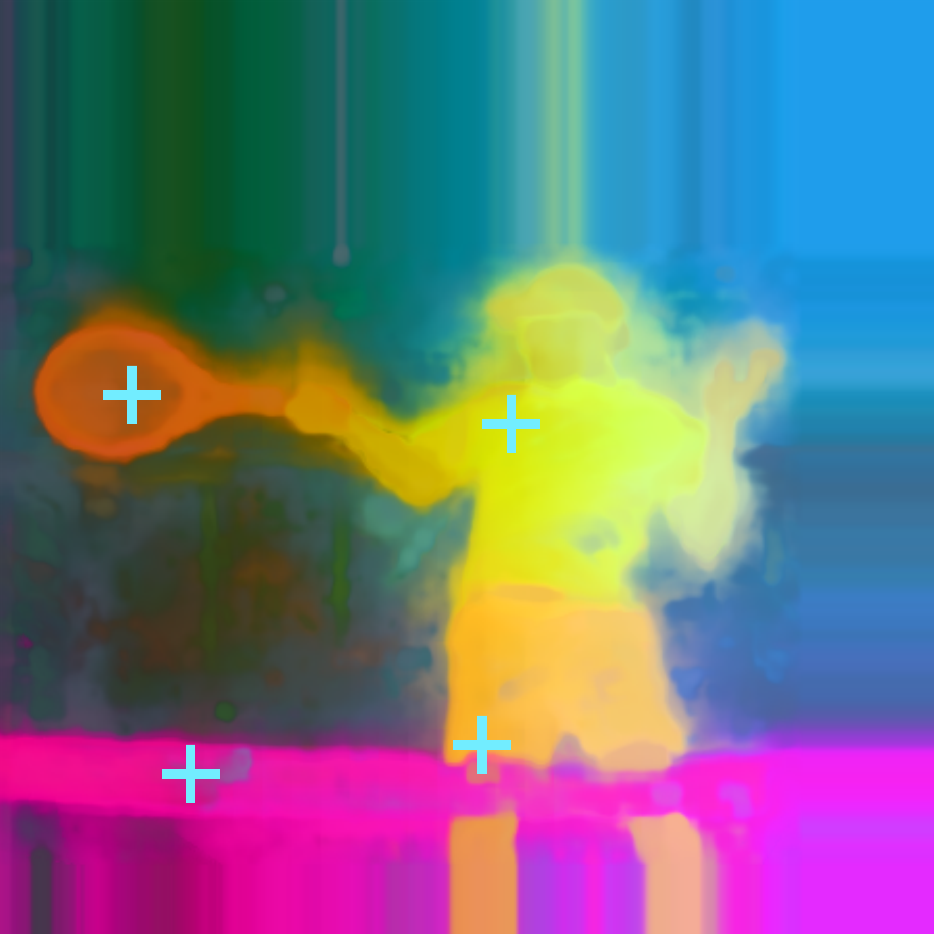} & \includegraphics[trim=0pt 32bp 62bp 116bp,clip,width=0.195\textwidth]{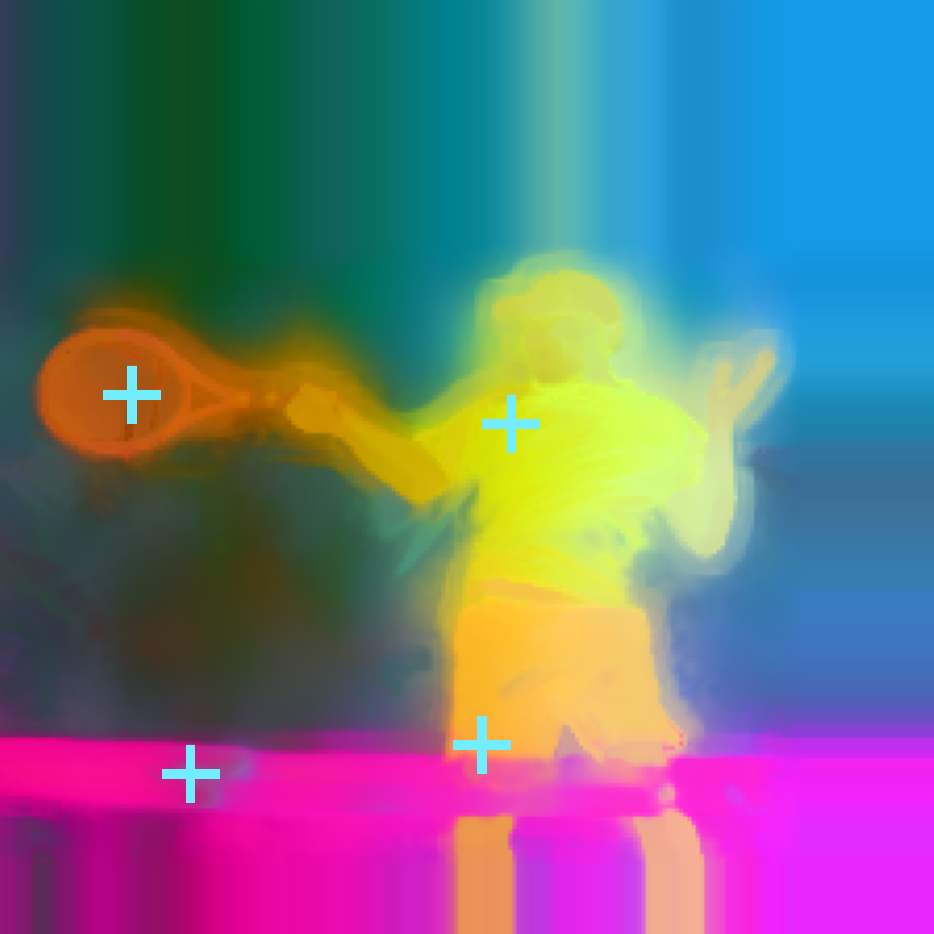} & \includegraphics[trim=0pt 32bp 62bp 116bp,clip,width=0.195\textwidth]{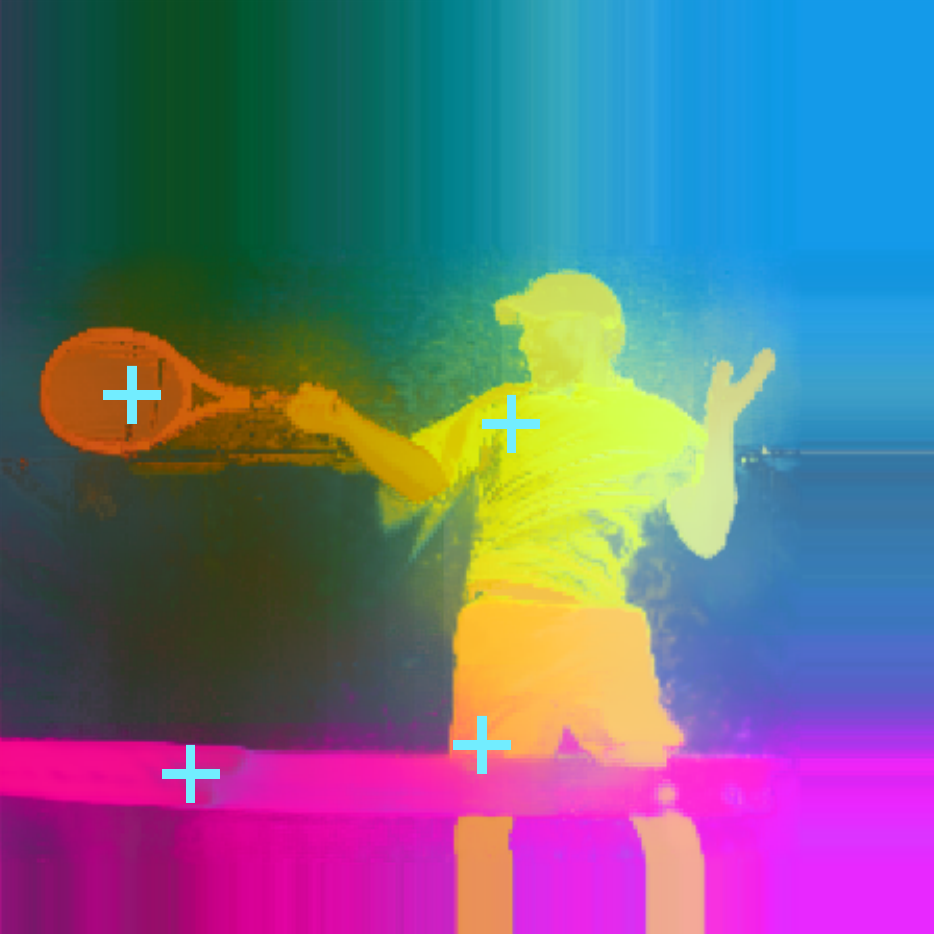} \\[1pt]
\teaserrowlabel{Kernel}{\includegraphics[trim=0pt 32bp 62bp 116bp,clip,width=0.195\textwidth]{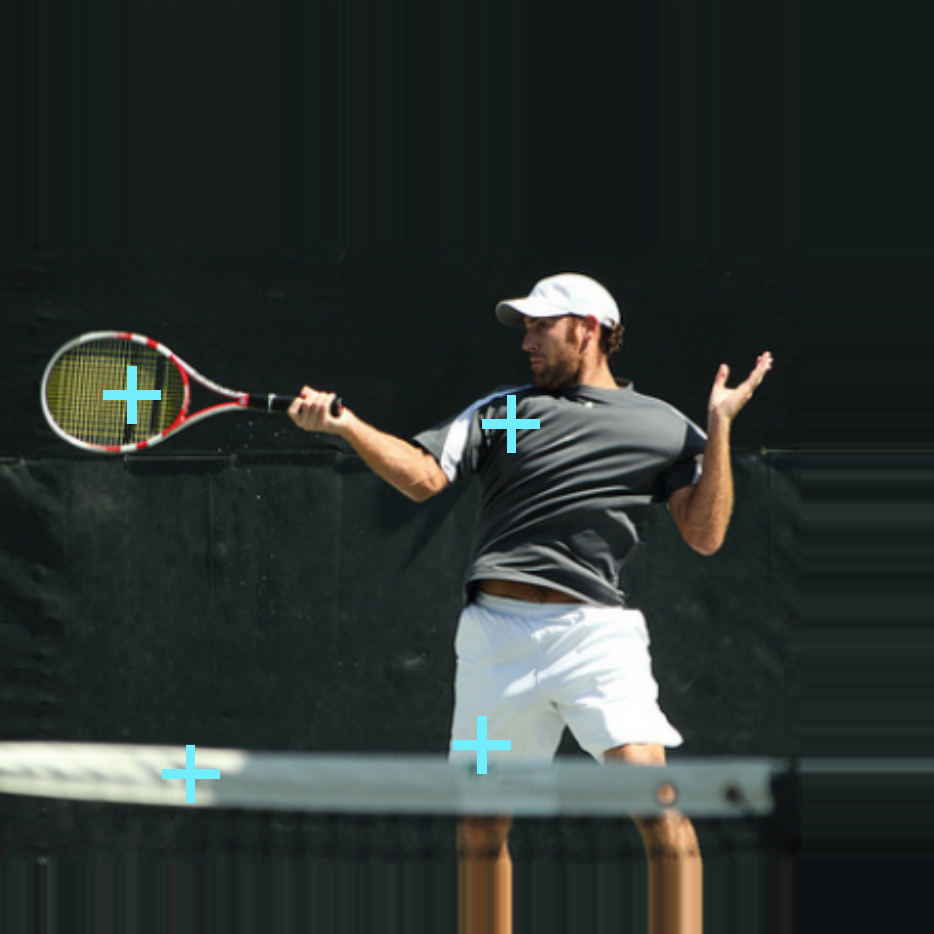}} & \includegraphics[trim=0pt 32bp 62bp 116bp,clip,width=0.195\textwidth]{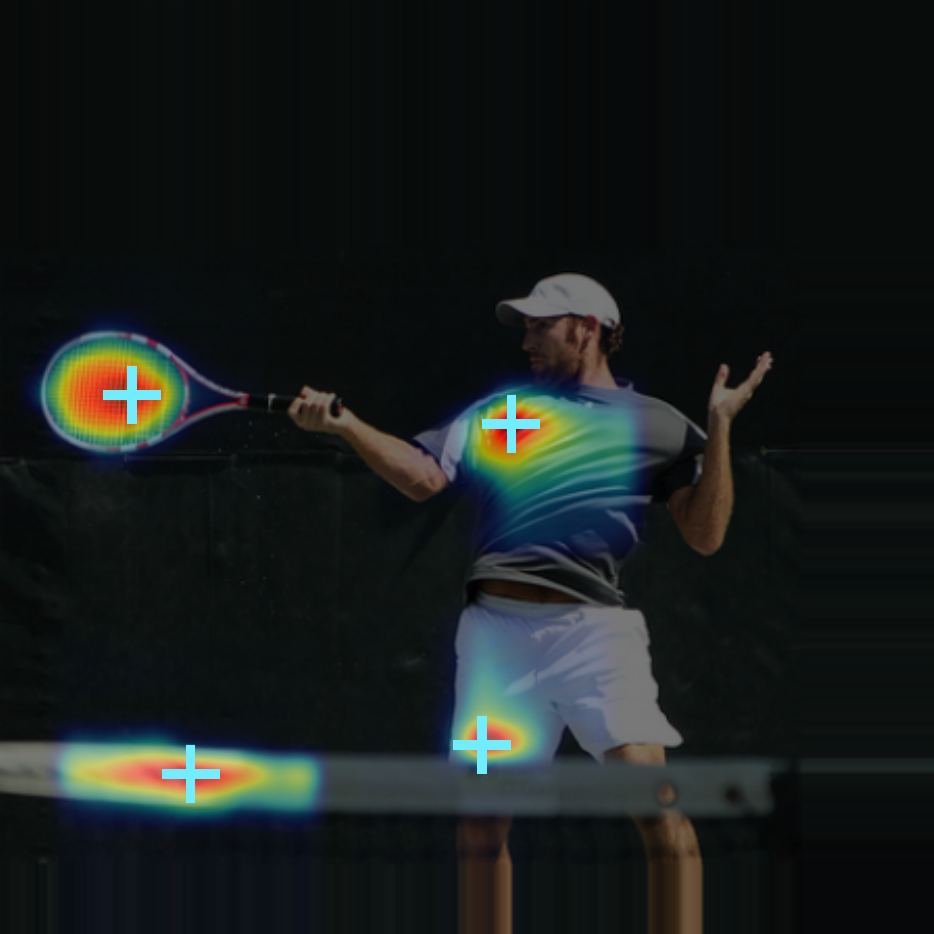} & \includegraphics[trim=0pt 32bp 62bp 116bp,clip,width=0.195\textwidth]{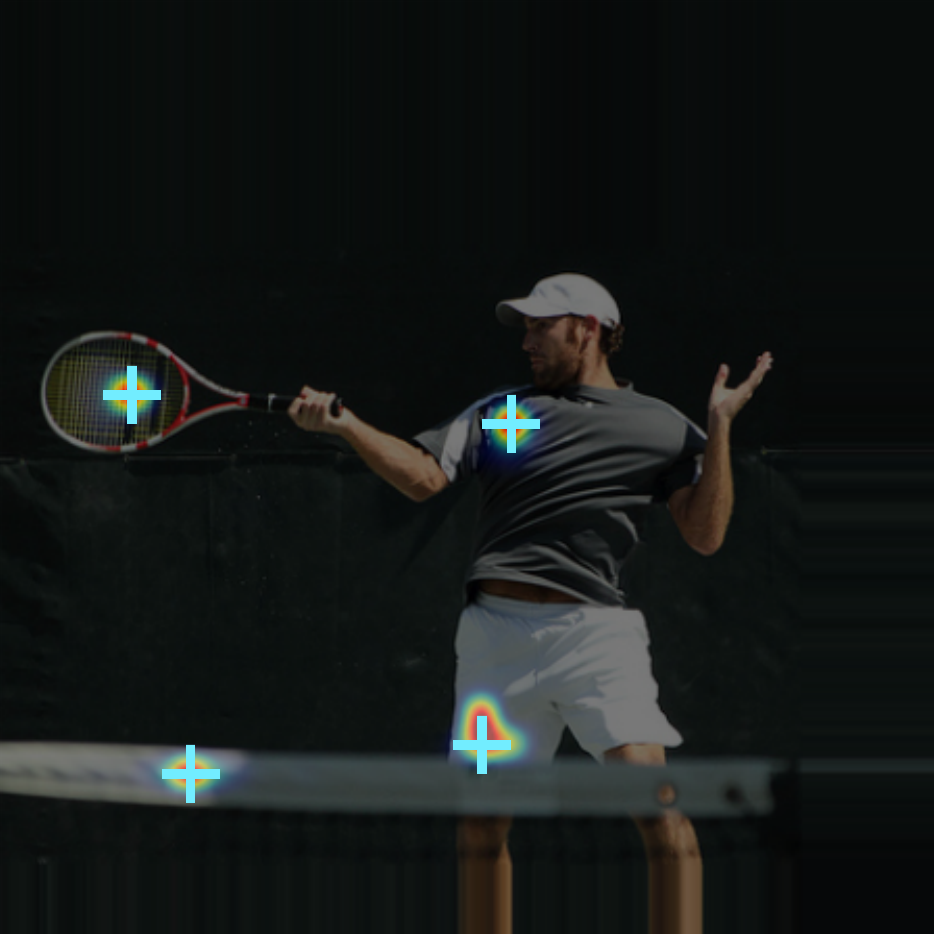} & \includegraphics[trim=0pt 32bp 62bp 116bp,clip,width=0.195\textwidth]{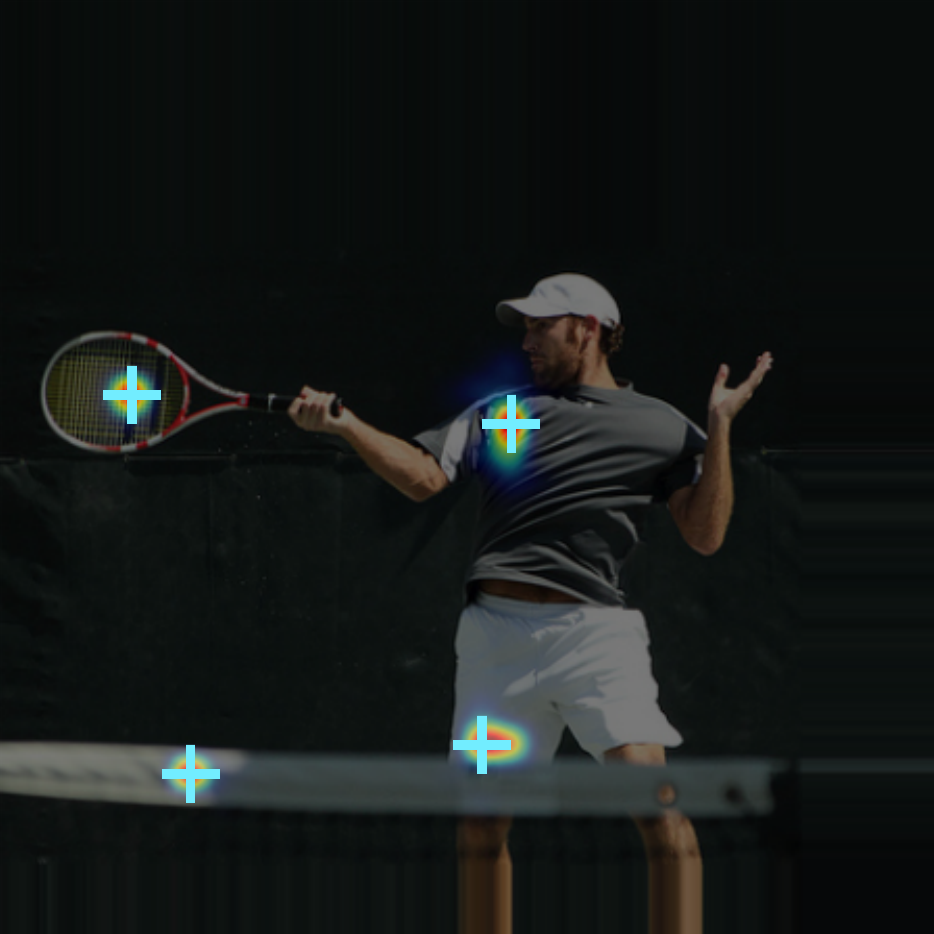} & \includegraphics[trim=0pt 32bp 62bp 116bp,clip,width=0.195\textwidth]{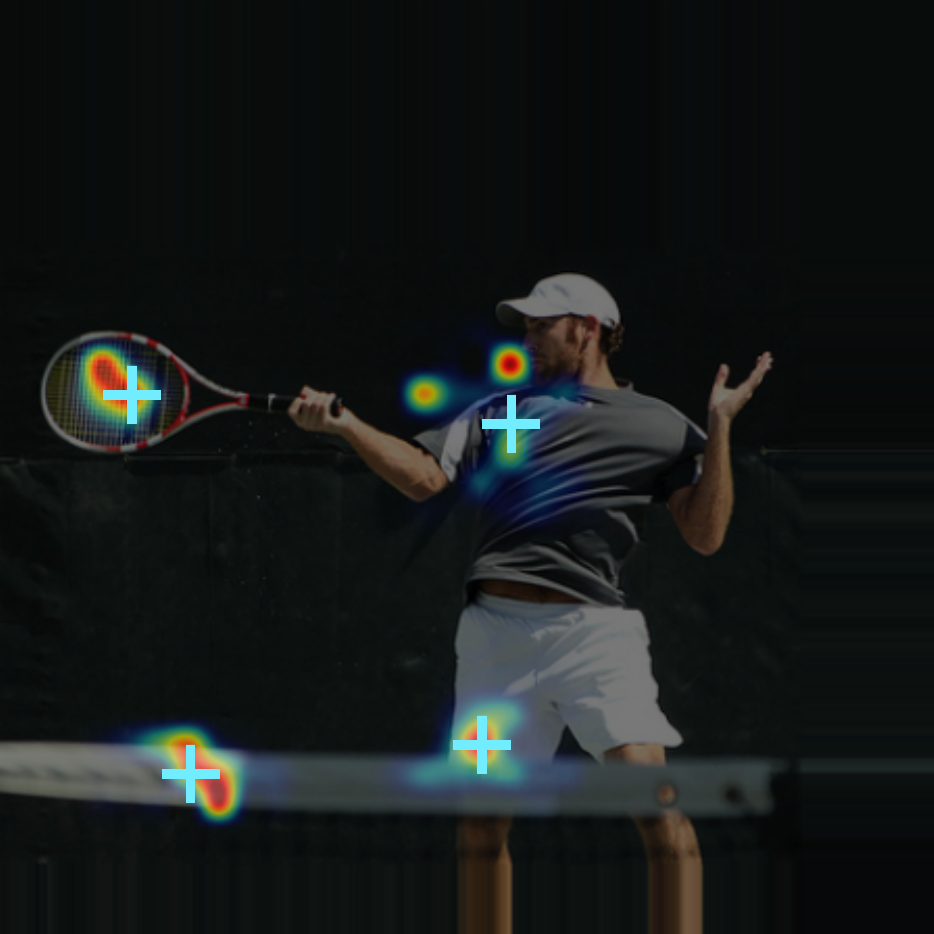} \\[1pt]
\end{tabular}
\endgroup
}
\par\vspace{-2pt}
\captionsetup{type=figure,hypcap=false}
\vspace{-5pt}
\captionof{figure}{Upsampled features and aggregation kernels of universal upsamplers.
Top: PCA of raw DINOv2-reg-B features and upsampled features.
Bottom: aggregation kernels at query locations (+).
Prior upsamplers collapse weight onto the nearest candidates or scatter it over similarly colored ones, whereas RwR draws from the coherent region of the same object.
}\vspace{-5pt}
\label{r1}
\end{center}

\vspace*{10.45pt}
}]
\enlargethispage{16pt}
\vspace*{2.324pt}
\begin{abstract}
Universal feature upsamplers recover high-resolution (HR) features from arbitrary vision foundation models (VFMs), which is done by aggregating low-resolution (LR) features with a predicted kernel.
Here, the kernel alone determines how LR features are aggregated, making it a key component in universal feature upsampling.
However, existing methods supervise the kernel only by proxy through an output-level reconstruction. This leaves room for shortcuts such as RGB appearance or spatial proximity. In contrast, we find that a desirable kernel that aggregates LR features by semantic coherence is already available: a kernel directly built from the HR--LR feature affinity. We refer to this as the oracle kernel\footnotemark{} and show that oracle kernels already outperform recent state-of-the-art learned feature upsamplers, even without any training.
Inspired by this, we propose Reconstruction without Reconstruction loss (RwR), which directly supervises the predicted kernel with oracle kernels. As a result, RwR learns kernels that transfer across VFMs, significantly outperforming prior universal upsamplers, and also favor semantically coherent regions rather than low-level shortcuts.
Code is available at \href{https://github.com/2minkyulee/RwR}{https://github.com/2minkyulee/RwR}.
\end{abstract}

\newpage
\begin{figure}[H]
\centering
\vspace{14.015pt}
\includegraphics[width=\linewidth]{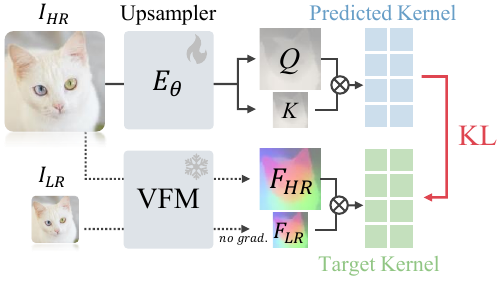}
\vspace{-5pt}
\caption{Overview of RwR training. The kernel predictor $E_\theta$ takes only the RGB image, and its predicted kernel aggregates the LR features of any VFM into HR features. During training, this kernel is matched to a target kernel built from HR--LR feature relations, without any reconstruction loss. Since the target kernel observes HR features, we refer to it as the oracle kernel. The oracle kernel serves only as this training target and is not needed at inference.}\vspace{-10pt}
\label{r2}\label{r3}
\end{figure}

{\renewcommand{\thefootnote}{\fnsymbol{footnote}}\footnotetext[2]{Corresponding author.}}
\footnotetext{``Oracle'' refers to the privileged information of observing HR features. It does not imply that the kernel is optimal for reconstruction MSE.}
\section{Introduction}
\label{r51}

Vision foundation models (VFMs) provide transferable representations for diverse tasks, but their coarse feature grids limit spatial precision in dense prediction. Universal feature upsampling addresses this limitation by recovering high-resolution (HR) features across different VFMs with a single upsampler~\cite{anyup,naf,pixelup}. Representative universal upsamplers recover the HR output as $A\cdot V$, where $A$ is a predicted spatial aggregation kernel, and $V$ is the low-resolution (LR) features as values, which does not undergo any transformation.

A key property of this design is that the kernel alone determines how LR information is composed into the HR output.
Moreover, since a single kernel is shared across every VFM, the quality of the predicted kernel directly determines the upsampling quality for arbitrary feature space.
We therefore regard learning the kernel itself as the central challenge of universal upsampling.

\suppressfloats[t]
\begin{figure}[t]
\centering
\includegraphics[width=0.8\linewidth]{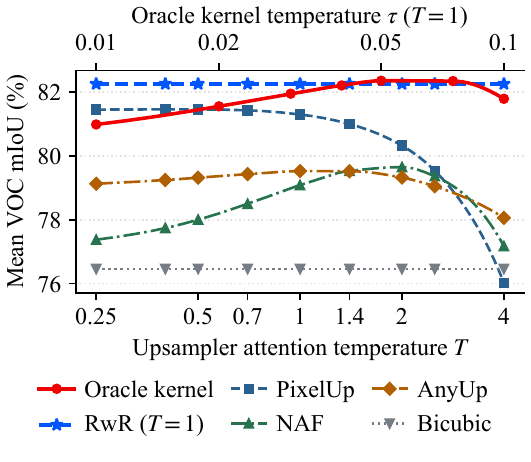}
\vspace{-10pt}
\caption{Oracle kernels versus learned universal upsamplers, each swept over its temperature to compare kernels independently of their sharpness (LR-to-HR feature-grid upsampling, shared probes). Without any training, oracle kernels built from the HR--LR relations of a single VFM outperform prior upsamplers when applied to the values of other VFMs, and RwR nearly matches the best oracle without access to HR features.}\vspace{-5pt}
\label{r4}\label{r5}
\end{figure}

Yet existing methods remain limited in this respect, since they supervise this kernel only by proxy.
Specifically, they minimize an MSE reconstruction loss between their prediction and the target HR features $F^{\mathrm{HR}}$ by $\|F^{\mathrm{HR}} - AV\|_2^2$.
That is, the kernel $A$ is learned only indirectly, through this output-level objective.
When local LR features are similar, different allocations of weight to LR features yield similar outputs. Thus, the training objective provides limited guidance on how much each LR feature should contribute.
As a result, kernels remain underconstrained, leaving room for low-level shortcuts based on RGB appearance or spatial proximity (\cref{r1}).
Thus, we argue that the kernel needs a direct supervision on how much each LR feature should contribute when aggregating into individual HR feature pixels.

To obtain such a supervision, we first ask what aspects a desirable kernel  should have.
We consider a desirable kernel as one that aggregates LR features by semantic coherence, and find that a kernel like this can be easily constructed: the cross-resolution relations between the HR and LR VFM features\footnote{This does not indicate additional external data; these are the training pairs used in prior works for output-level reconstruction (MSE) losses.}, which we refer as the oracle kernel.
Since the HR and LR features of the same image are semantically consistent, their affinity directly indicates which LR tokens each HR output should favor. In \cref{r4},
we show that such oracle kernels built from a single VFM (DINOv3-L~\cite{dinov3}) already outperform prior state-of-the-art learned upsamplers when applied to the features of other VFMs.

Inspired by this, we propose Reconstruction without Reconstruction loss (RwR), a universal feature upsampler that uses the oracle kernel as direct supervision for its predicted aggregation kernel.
While the oracle kernel requires HR features that are unavailable at inference, these features are always available during training.
RwR thus uses oracle kernels only as training targets, so that an RGB-guided predictor learns to produce them without HR features at test time.

A favorable aspect of RwR training is that its supervision target directly specifies how each HR feature should be formed from the LR inputs.
Consequently, unlike kernels learned through reconstruction, RwR kernels aggregate LR features by semantic coherence and are thus more robust to low-level shortcuts such as RGB appearance and spatial proximity.
Instead of relying on such cues, RwR draws from broader, semantically coherent regions while respecting object boundaries, as shown in \cref{r1}.

Through extensive experiments, we show that RwR significantly outperforms prior state-of-the-art universal upsamplers on various dense prediction tasks, including segmentation of camouflaged and thin-structured objects, with substantially larger gains on unseen VFM families.
Moreover, interpolating only the kernel shows that these gains stem from the kernel itself (\cref{r12}), and they are not reproduced by simple kernel smoothing (\cref{r97}).

We further find that models split into clusters by design choice in accuracy versus reconstruction error, whereas relation alignment places all models on a single trend (\cref{r39}(b)). Also, RwR transfers much better to VFMs whose HR--LR relations agree little with those of DINOv3-L, the source of our oracle kernels (\cref{r47}). This indicates that a single kernel can generalize across diverse VFM families despite their differing feature spaces, when coupled with adequate supervision.
Overall, we find cross-resolution relations as a underlying key factor for universal upsampling quality, often overlooked by reconstruction-based training.

\section{Related Work}
\label{r68}

\paragraph{Feature upsampling for VFMs.}
FeatUp, LoftUp, and JAFAR upsample VFM features through multi-view consistency, coordinate-based prediction, and image-guided attention, respectively, but are trained separately for each VFM~\cite{featup,jafar,loftup}.
LoftUp additionally uses an affinity loss, but computes the affinity among features at the same resolution~\cite{loftup}.
Of interest to this work are universal upsamplers, including AnyUp, NAF, and PixelUp, which instead apply a single trained model to arbitrary VFMs~\cite{anyup,naf,pixelup}.
They learn the aggregation kernel through output-level reconstruction objectives; RwR supervises the kernel itself.

\paragraph{Relation-supervised aggregation.}
Knowledge distillation transfers outputs, attention maps, or representational relations from one network to another~\cite{attention-transfer,minilm,relational-kd,structured-kd,cirkd}, and feature distillation aligns internal representations with VFM features~\cite{yu2025repa,ranzinger2024amradio}.
In these methods, the matched relations or features shape representations internal to the trained network, whereas RwR supervises the aggregation kernel applied to external values.
Closer to our approach, CLIP-DINOiser trains a light convolutional layer on CLIP~\cite{clip} features to predict DINO feature correlations, pools CLIP features with the predicted correlations, and removes DINO at inference~\cite{wysoczanska2024clipdinoiser}; ProxyCLIP uses such correspondences as proxy attention without training~\cite{lan2024proxyclip}.
RwR shares this principle of supervising feature aggregation with VFM relations.
However, it differs in two ways.
First, its target is a cross-resolution relation between each HR output location and the LR inputs it is composed from, rather than a correlation within one patch grid.
Second, its predictor observes only the RGB image rather than the features it aggregates, so that one predictor upsamples arbitrary VFM features without retraining.

\paragraph{Similarity-based upsampling.}
Inside dense-prediction networks, task-specific upsamplers replace decoder upsampling layers, guided by high-resolution backbone features.
CARAFE predicts content-aware reassembly kernels from the features being upsampled, and SAPA and ReSFU derive them from feature similarity~\cite{carafe,sapa,sapa-extended,resfu}.
Their kernels are computed at inference and learned through the task loss.
RwR instead uses similarity only as a training target, and at inference predicts the kernel from the image alone.

\paragraph{Remark.}
The novelty of this work does not lie in technically new relation formulations or architectures.
Instead, it lies in identifying the kernel itself as what a universal upsampler should supervise.
We find that cross-resolution relations suffice as the sole supervision of the upsampler and even improve transfer to unseen VFMs.
Moreover, these relations come from a general-purpose VFM that is not trained for upsampling, and they also do not require any additional training data compared to prior reconstruction-based supervision.

\begingroup
\addtolength{\abovedisplayskip}{-1pt}
\addtolength{\belowdisplayskip}{-1pt}
\section{Method}
\label{r52}

\subsection{Universal Upsampling as Kernel Prediction}
\label{r53}

Let $\mathcal{F}$ be a VFM, and let $I_{\mathrm{HR}}$ and $I_{\mathrm{LR}}$ be spatially aligned high- and low-resolution views of an image, with features $F^{\mathrm{HR}}=\mathcal{F}(I_{\mathrm{HR}})$ and $F^{\mathrm{LR}}=\mathcal{F}(I_{\mathrm{LR}})$ indexed by HR locations $i$ and LR locations $j$.
A universal upsampler consists of a kernel predictor $E_\theta$, which observes RGB images, optionally with a channel-agnostic encoding of the LR features~\cite{anyup}, followed by a parameter-free aggregation operator.
Specifically, the predictor takes the RGB image and produces queries $q_i$ on the HR grid and keys $k_j$ on the LR grid:
\begin{equation}
\{q_i\},\{k_j\}=E_\theta(I_{\mathrm{HR}}).
\label{r54}
\end{equation}
Here, we consider the RGB-only form: the LR features to be upsampled, which may come from an arbitrary VFM, serve only as values $V$ and do not enter the predictor.
The queries and keys then define an aggregation kernel that composes the output from the values\footnote{For clarity, we present a single attention head with global support. Our implementation uses multi-head attention over a local $9\times9$ LR neighborhood, where $A$ is the average of the per-head attention probabilities.}:
\begin{equation}
A_{ij}=\frac{\exp(s_{ij})}{\sum_{j'}\exp(s_{ij'})},
\qquad
\hat{F}_i=\sum_{j}A_{ij}V_j,
\label{r55}
\end{equation}
where $s_{ij}=q_i^\top k_j/\sqrt{d}$ and $d$ is the query/key dimension per attention head, with rotary positional encoding (RoPE)~\cite{rope} applied to $q_i$ and $k_j$.
Because $V$ undergoes no learned transformation, the kernel is the only learned quantity that determines the output; moreover, a single predictor is shared by every VFM whose features are upsampled.
Learning a universal upsampler therefore amounts to learning the kernel.
Prior works learn this kernel indirectly, by setting $V=F^{\mathrm{LR}}$ and reconstructing $F^{\mathrm{HR}}$:
\begin{equation}
\mathcal{L}_{\mathrm{rec}}=\frac{1}{N_{\mathrm{HR}}C}\sum_{i}\bigl\|\hat{F}_i-F^{\mathrm{HR}}_i\bigr\|_2^2,
\label{r56}
\end{equation}
where $N_{\mathrm{HR}}$ and $C$ denote the numbers of HR locations and channels.

However, $\mathcal{L}_{\mathrm{rec}}$ reaches the kernel only through the output.
Its gradient therefore provides little signal on how weight should be divided among LR candidates with similar values, and vanishes once the output is matched, regardless of which candidates produce it.
As a result, the kernel can remain underconstrained, leaving room for shortcuts such as RGB appearance or spatial proximity.
Both shortcuts are easy for an RGB-guided predictor to adopt.
Pixels of the same object often share color, so RGB similarity serves as a cheap proxy for semantic similarity.
Moreover, without the semantic relation, the predictor cannot locate object boundaries precisely.
It thus conservatively favors nearby candidates, which most likely belong to the same object.

\subsection{Oracle Kernel from HR--LR Relations}
\label{r57}\label{r58}\label{r59}

Instead of constraining the kernel through the output, we ask what the kernel itself should be.
If the content of each HR location were known, a desirable kernel for \textbf{feature} upsampling would follow directly: it should weight the LR inputs whose content is \textbf{semantically} compatible with that location.
We find that the HR--LR VFM feature pairs $(F^{\mathrm{HR}},F^{\mathrm{LR}})$, which prior works already use for training, already provide this information.
Thus, we measure the compatibility of each HR feature with each LR candidate and normalize it into a distribution, which we refer to as the \textit{oracle kernel}, $P$:
\begin{equation}
c_{ij}=\frac{\langle F^{\mathrm{HR}}_i,F^{\mathrm{LR}}_j\rangle}{\|F^{\mathrm{HR}}_i\|_2\,\|F^{\mathrm{LR}}_j\|_2},
\qquad
P_{ij}=\frac{\exp(c_{ij}/\tau)}{\sum_{j'}\exp(c_{ij'}/\tau)} .
\label{r60}
\end{equation}
The oracle kernel $P$ thus relates the desired output of upsampling to its actual input.

A natural question is whether this relation is specific to the VFM it is computed from.
Different VFMs encode image content in distinct feature spaces, so a kernel from one VFM need not suit the others.
We examine this question next.

\subsection{Motivation: Is the Oracle Worth Learning?}
\label{r61}\label{r62}
Before asking whether a predictor can learn the oracle kernel, we ask whether the oracle kernel itself is worth learning.
Here, we apply oracle kernels computed from DINOv3-L directly to the unchanged LR values of four VFMs and evaluate them with shared probes (\cref{r15}) on VOC (\cref{r4}).
Every method upsamples the LR features of a $224\times224$ image to the HR feature grid of its $448\times448$ version (e.g., from $14\times14$ to $28\times28$ tokens for patch-16 VFMs), and the result is bilinearly resized to $448\times448$ for the probe.
Without any training, oracle aggregation already outperforms all prior universal upsamplers.
Because the kernels come from one VFM and the values from others, the HR--LR relation encodes an aggregation rule that transfers across feature spaces.
Universal upsampling can thus be cast as predicting this relation from the image.
Whether a learned predictor can approach the oracle is examined in \cref{r17}.
Detailed configurations are provided in \cref{r92}.

\subsection{Reconstruction without Reconstruction Loss}
\label{r63}\label{r64}

Although the oracle kernel $P$ requires HR features which are unavailable at inference, it is readily available during training.
RwR therefore trains the predictor $E_\theta$ to reproduce it, matching each row of the predicted kernel to the oracle with forward KL divergence:
\begin{equation}
\mathcal{L}_{\mathrm{RwR}}=\frac{1}{N_{\mathrm{HR}}}\sum_{i}\mathrm{KL}\bigl(\operatorname{stopgrad}(P_i)\,\|\,A_i\bigr).
\label{r65}
\end{equation}
The key difference from prior work is that we train solely with $\mathcal{L}_{\mathrm{RwR}}$, without any output-level supervision as $\mathcal{L}_{\mathrm{rec}}$.

\runinheading*{Inference.} Neither $F^{\mathrm{HR}}$ nor $P$ is used.
Instead, the predictor $E_\theta$ computes the kernel $A$ from the raw RGB image.

\runinheading{Architecture.}
\label{r66}\label{r67}
For the predictor $E_\theta$, we adopt the architecture of PixelUp~\cite{pixelup} and remove operations that become unnecessary once the kernel is supervised directly (\cref{r81}).
Here, our goal is not higher accuracy but a simpler architecture that isolates the effect of supervising only the kernel.
However, the benefit of RwR does not depend on this simplification (\cref{r12,r79}).

\par\endgroup
\begingroup
\addtolength{\textfloatsep}{-2pt}
\addtolength{\dbltextfloatsep}{-2pt}
\begin{table*}[!t]
\centering
\begin{minipage}[t]{0.745\textwidth}
\vspace{0pt}
\centering
\fontsize{7}{8.5}\selectfont
\setlength{\tabcolsep}{1pt}\renewcommand{\arraystretch}{1.12}
\setlength{\gainwidth}{6mm}
\newcommand{\allUnseenGain}[3]{\textcolor{black!35}{\rule{0.2pt}{1.8mm}}\makebox[\gainwidth][l]{\textcolor{#1}{\raisebox{0.3mm}{\rule{#2\gainwidth}{1.2mm}}}}\hspace{2pt}\makebox[22pt][c]{#3}}
\captionsetup{position=top}
\caption{PASCAL VOC semantic segmentation (mIoU).
RwR performs best on every backbone, with larger margins on unseen ones.
Avg.\ and Gain are computed over the eight unseen backbones.}
\label{r9}\label{r10}\label{r11}
\vspace{-5pt}
\begin{tabular*}{\linewidth}{@{\extracolsep{\fill}}l*{5}{>{\centering\arraybackslash}p{24.2pt}}>{\centering\arraybackslash}p{31.2pt}*{2}{>{\centering\arraybackslash}p{24.2pt}}>{\centering\arraybackslash}p{30.2pt}>{\centering\arraybackslash}p{24.2pt}c@{}}
\toprule
 & Seen & \multicolumn{10}{c}{Unseen} \\
\cmidrule(lr){2-2}\cmidrule(lr){3-12}
 & \multicolumn{3}{c}{Self-supervised} & Distilled & \multicolumn{2}{c}{Image-Text} & \multicolumn{3}{c}{Supervised} & & \\
\cmidrule(lr){2-4}\cmidrule(lr){5-5}\cmidrule(lr){6-7}\cmidrule(lr){8-10}
Method & \tablehead{DINO\\v3-B} & \tablehead{DINO\\v2r-B} & \tablehead{Franca\\B} & \tablehead{RADIO\\v2.5-B} & \tablehead{SigLIP2\\B/16} & \tablehead{ClearCLIP\\B/16} & \tablehead{DeiT-III\\B/16} & \tablehead{Swin\\B} & \tablehead{ConvNeXt\\B} & \tablehead{Unseen\\Avg.} & \tablehead{Unseen\\Gain} \\
\midrule
Bilinear & 86.95 & 83.03 & 82.29 & 84.39 & 71.70 & 69.36 & 69.75 & 57.56 & 55.19 & 71.66 & \allUnseenGain{gray}{0.000000}{0.00} \\
AnyUp & 86.58 & 85.54 & 83.22 & 85.68 & \underline{78.39} & \underline{73.80} & \underline{73.48} & 61.72 & 58.81 & 75.08 & \allUnseenGain{gray}{0.382881}{+3.42} \\
NAF & 87.90 & \underline{86.44} & 84.27 & 86.64 & 77.58 & 73.47 & 73.29 & 59.49 & 56.96 & 74.77 & \allUnseenGain{gray}{0.347711}{+3.11} \\
PixelUp & \underline{88.72} & 86.37 & \underline{84.35} & \underline{87.08} & 76.65 & 73.19 & 72.92 & \underline{64.13} & \underline{61.62} & \underline{75.79} & \allUnseenGain{gray}{0.462050}{\underline{+4.13}} \\
\midrule
RwR & \textbf{88.80} & \textbf{88.09} & \textbf{85.61} & \textbf{88.60} & \textbf{83.49} & \textbf{77.29} & \textbf{77.40} & \textbf{73.25} & \textbf{71.01} & \textbf{80.59} & \allUnseenGain{frameblue}{1.000000}{\textbf{+8.93}} \\
\bottomrule
\end{tabular*}
\vspace{-5pt}
\end{minipage}\hfill
\begin{minipage}[t]{0.24\textwidth}
\vspace{0pt}
\centering
\includegraphics[width=\linewidth]{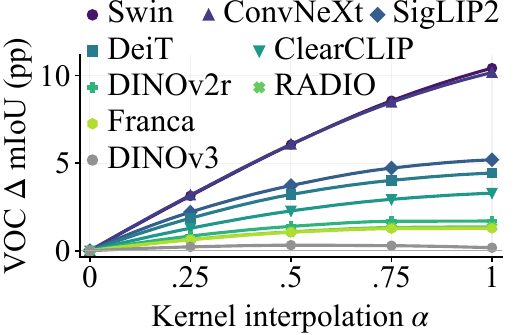}
\par\vspace{-5pt}
\captionsetup{type=figure,hypcap=false}
\captionof{figure}{Interpolating only the kernel from PixelUp to PixelUp + RwR on all VFMs of \cref{r9}, with the LR values and the shared probe fixed (VOC mIoU gain).}
\label{r12}\label{r13}
\vspace{-5pt}
\end{minipage}
\end{table*}

\section{Experiments}
\label{r14}

We organize our experiments around a single claim: one kernel can serve VFMs whose feature spaces differ substantially.
Here, we first show that RwR learns such a kernel and outperforms prior universal upsamplers (\cref{r17}), and verify that the gains indeed stem from the kernel (\cref{r25}).
We then examine how this kernel can be learned (\cref{r26}), how it behaves (\cref{r34}), and whether its benefit reduces to kernel smoothing (\cref{r43}).
Finally, we identify what characterizes a good kernel (\cref{r46}) and show that it transfers even to VFMs whose relations differ from those of the relation source (\cref{r48}).

\subsection{Experimental Setup}
\label{r15}\label{r16}

\runinheading*{Training and evaluation.}
Following PixelUp~\cite{pixelup}, we train RwR on SA-1B/COCO~\cite{segment-anything,coco} for 50K iterations with DINOv3-L as the relation source, the VFM whose HR--LR features define the oracle kernel, and $\tau=0.1$.
A single trained upsampler is then applied, without retraining, to every evaluated VFM.
DINOv3-B~\cite{dinov3} belongs to the training family and is treated as seen; DINOv2-reg-B~\cite{dinov2,dinov2-registers}, Franca-B~\cite{franca}, and RADIOv2.5-B~\cite{radio25} are unseen, and VOC further includes SigLIP2-B/16~\cite{siglip2}, ClearCLIP-B/16~\cite{clearclip}, DeiT-III-B/16~\cite{deitiii}, Swin-B~\cite{swin}, and ConvNeXt-B~\cite{convnext} as unseen backbones from other pretraining paradigms.
Seen and unseen are defined with respect to RwR; PixelUp and NAF also use DINOv3 features, whereas AnyUp uses DINOv2-reg.
We report mIoU on PASCAL VOC~\cite{pascal-voc} and ADE20K~\cite{ade20k}, $\delta_1$ on NYUv2~\cite{nyuv2}, and foreground IoU on COD10K~\cite{fan2020cod} and DIS5K~\cite{qin2022dis}.
Gain: improvement over Bilinear.

\runinheading*{Probing protocols.}
Since a downstream head can partly compensate for a weak upsampler, we use two protocols: a fitted probe trained for each method--VFM pair, and a shared probe that reuses one Bilinear-trained head per VFM, so that differences reflect the upsampled features alone.
Unless otherwise noted, ablations and diagnostics average over the four VFMs with the strongest dense features: DINOv3-B, DINOv2-reg-B, Franca-B, and RADIOv2.5-B.
Baselines use released checkpoints; repr.\ denotes our retrained PixelUp, PixelUp + RwR the original PixelUp architecture trained with $\mathcal{L}_{\mathrm{RwR}}$, and RwR + $\mathcal{L}_{\mathrm{rec}}$ a reconstruction-augmented variant of RwR.
Details are provided in \cref{r82}.

\subsection{Does RwR Learn a Good Kernel?}
\label{r17}\label{r18}

\runinheading{Approaching the oracle.}
\cref{r61} showed that oracle kernels built from HR--LR relations already outperform prior universal upsamplers.
Here, we ask whether RwR, which never observes HR features at inference, can learn such kernels from the image alone.
As shown in \cref{r4}, RwR nearly reaches the oracle.
However, this comparison upsamples LR features only to the HR feature grid, a lower resolution than in downstream tasks.
We therefore evaluate RwR at the input-image resolution on dense prediction benchmarks.

\begin{table}[!t]
\centering
\setlength{\tabcolsep}{0pt}
\renewcommand{\arraystretch}{1.02}
\fontsize{8.5}{9.5}\selectfont
\settowidth{\gainmethodwidth}{Bilinear}
\setlength{\gainwidth}{\dimexpr\linewidth-\gainmethodwidth-169pt-2mm-0.2pt\relax}
\captionsetup{position=top}
\caption{NYUv2 depth estimation ($\delta_1$).}
\label{r19}\label{r20}
\vspace{-5pt}
\begin{tabular*}{\linewidth}{@{}l@{\hspace{1pt}}*{4}{>{\centering\arraybackslash}p{28pt}}>{\centering\arraybackslash}p{30pt}@{\hspace{2pt}}c@{}}
\toprule
 & Seen & \multicolumn{5}{c}{Unseen} \\
\cmidrule(lr){2-2}\cmidrule(lr){3-7}
Method & \tablehead{DINO\\v3-b} & \tablehead{DINO\\v2r-b} & \tablehead{Franca\\b} & \tablehead{RADIO\\v2.5-b} & \tablehead{Uns.\\Avg.} & \tablehead{Unseen\\Gain} \\
\midrule
Bilinear & 86.20 & 81.66 & 80.10 & 84.07 & 81.94 & \makebox[2mm][r]{}\textcolor{black!35}{\rule{0.2pt}{1.7mm}}\makebox[\gainwidth][l]{}\hspace{2pt}\makebox[22pt][c]{0.00} \\
AnyUp & 86.49 & \underline{83.91} & 81.38 & 85.06 & \underline{83.45} & \makebox[2mm][r]{}\textcolor{black!35}{\rule{0.2pt}{1.7mm}}\makebox[\gainwidth][l]{\textcolor{gray}{\raisebox{0.45ex}{\rule{0.524889\gainwidth}{1mm}}}}\hspace{2pt}\makebox[22pt][c]{\underline{+1.51}} \\
NAF & 86.59 & 83.57 & \underline{81.57} & \underline{85.07} & 83.40 & \makebox[2mm][r]{}\textcolor{black!35}{\rule{0.2pt}{1.7mm}}\makebox[\gainwidth][l]{\textcolor{gray}{\raisebox{0.45ex}{\rule{0.507333\gainwidth}{1mm}}}}\hspace{2pt}\makebox[22pt][c]{+1.46} \\
PixelUp & \underline{86.73} & 83.04 & 80.80 & 84.96 & 82.93 & \makebox[2mm][r]{}\textcolor{black!35}{\rule{0.2pt}{1.7mm}}\makebox[\gainwidth][l]{\textcolor{gray}{\raisebox{0.45ex}{\rule{0.343889\gainwidth}{1mm}}}}\hspace{2pt}\makebox[22pt][c]{+0.99} \\
\midrule
RwR & \textbf{87.41} & \textbf{85.71} & \textbf{82.67} & \textbf{86.09} & \textbf{84.82} & \makebox[2mm][r]{}\textcolor{black!35}{\rule{0.2pt}{1.7mm}}\makebox[\gainwidth][l]{\textcolor{frameblue}{\raisebox{0.45ex}{\rule{1.000000\gainwidth}{1mm}}}}\hspace{2pt}\makebox[22pt][c]{\textbf{+2.88}} \\
\bottomrule
\end{tabular*}
\vspace{-5pt}
\end{table}

\begin{table}[!t]
\centering
\setlength{\tabcolsep}{0pt}
\renewcommand{\arraystretch}{1.02}
\fontsize{8.5}{9.5}\selectfont
\settowidth{\gainmethodwidth}{Bilinear}
\setlength{\gainwidth}{\dimexpr\linewidth-\gainmethodwidth-169pt-2mm-0.2pt\relax}
\captionsetup{position=top}
\caption{ADE20K semantic segmentation (mIoU).}
\label{r21}\label{r22}
\vspace{-5pt}
\begin{tabular*}{\linewidth}{@{}l@{\hspace{1pt}}*{4}{>{\centering\arraybackslash}p{28pt}}>{\centering\arraybackslash}p{30pt}@{\hspace{2pt}}c@{}}
\toprule
 & Seen & \multicolumn{5}{c}{Unseen} \\
\cmidrule(lr){2-2}\cmidrule(lr){3-7}
Method & \tablehead{DINO\\v3-b} & \tablehead{DINO\\v2r-b} & \tablehead{Franca\\b} & \tablehead{RADIO\\v2.5-b} & \tablehead{Uns.\\Avg.} & \tablehead{Unseen\\Gain} \\
\midrule
Bilinear & 45.54 & 43.48 & 38.91 & 43.83 & 42.07 & \makebox[2mm][r]{}\textcolor{black!35}{\rule{0.2pt}{1.7mm}}\makebox[\gainwidth][l]{}\hspace{2pt}\makebox[22pt][c]{0.00} \\
AnyUp & 45.28 & 45.15 & 39.76 & 44.63 & 43.18 & \makebox[2mm][r]{}\textcolor{black!35}{\rule{0.2pt}{1.7mm}}\makebox[\gainwidth][l]{\textcolor{gray}{\raisebox{0.45ex}{\rule{0.284814\gainwidth}{1mm}}}}\hspace{2pt}\makebox[22pt][c]{+1.11} \\
NAF & 46.44 & \underline{46.27} & 40.64 & 45.82 & 44.25 & \makebox[2mm][r]{}\textcolor{black!35}{\rule{0.2pt}{1.7mm}}\makebox[\gainwidth][l]{\textcolor{gray}{\raisebox{0.45ex}{\rule{0.558155\gainwidth}{1mm}}}}\hspace{2pt}\makebox[22pt][c]{+2.18} \\
PixelUp & \underline{47.26} & 46.25 & \underline{40.76} & \underline{46.19} & \underline{44.40} & \makebox[2mm][r]{}\textcolor{black!35}{\rule{0.2pt}{1.7mm}}\makebox[\gainwidth][l]{\textcolor{gray}{\raisebox{0.45ex}{\rule{0.598313\gainwidth}{1mm}}}}\hspace{2pt}\makebox[22pt][c]{\underline{+2.33}} \\
\midrule
RwR & \textbf{47.53} & \textbf{48.05} & \textbf{42.35} & \textbf{47.50} & \textbf{45.97} & \makebox[2mm][r]{}\textcolor{black!35}{\rule{0.2pt}{1.7mm}}\makebox[\gainwidth][l]{\textcolor{frameblue}{\raisebox{0.45ex}{\rule{1.000000\gainwidth}{1mm}}}}\hspace{2pt}\makebox[22pt][c]{\textbf{+3.90}} \\
\bottomrule
\end{tabular*}
\vspace{-5pt}
\end{table}

\runinheading{Dense prediction.}
\cref{r9,r19,r21} compare RwR with prior universal upsamplers on semantic segmentation and depth estimation.
Although trained without any reconstruction loss, RwR achieves the best accuracy on every VFM in every dataset.
Moreover, its advantage is larger on unseen VFMs than on DINOv3-B from the training family, on both segmentation and depth.
That is, the learned kernel remains effective even for VFMs whose features differ from those it was trained with, which we examine further in \cref{r48}.

\begin{table}[!t]
\centering
\setlength{\tabcolsep}{0pt}
\renewcommand{\arraystretch}{1.02}
\fontsize{8.5}{9.5}\selectfont
\settowidth{\gainmethodwidth}{Bilinear$^{*}$}
\setlength{\gainwidth}{\dimexpr\columnwidth-\gainmethodwidth-158pt\relax}
\captionsetup{position=top}
\caption{Open-vocabulary segmentation with RADSeg (mIoU).
}
\label{r23}\label{r24}
\vspace{-5pt}
\begin{tabular*}{\columnwidth}{@{}l@{\hspace{2pt}}*{5}{>{\centering\arraybackslash}p{26pt}}@{\hspace{2pt}}c@{}}
\toprule
Method & VOC & City & ADE & KITTI & Avg. & Gain \\
\midrule
Bilinear & 89.11 & 40.12 & 28.78 & 45.45 & 50.87 & \makebox[\gainwidth][l]{}\hspace{2pt}\makebox[22pt][c]{0.00} \\
AnyUp & 90.48 & 39.16 & 30.28 & 44.06 & 51.00 & \makebox[\gainwidth][l]{\textcolor{gray}{\raisebox{0.45ex}{\rule{0.036200\gainwidth}{1mm}}}}\hspace{2pt}\makebox[22pt][c]{+0.13} \\
NAF & \underline{90.53} & 40.52 & 30.61 & 46.89 & 52.14 & \makebox[\gainwidth][l]{\textcolor{gray}{\raisebox{0.45ex}{\rule{0.353800\gainwidth}{1mm}}}}\hspace{2pt}\makebox[22pt][c]{+1.27} \\
PixelUp & 90.44 & \underline{43.48} & \underline{30.62} & \underline{49.37} & \underline{53.48} & \makebox[\gainwidth][l]{\textcolor{gray}{\raisebox{0.45ex}{\rule{0.727200\gainwidth}{1mm}}}}\hspace{2pt}\makebox[22pt][c]{\underline{+2.61}} \\
RwR & \textbf{91.54} & \textbf{44.18} & \textbf{31.71} & \textbf{50.40} & \textbf{54.46} & \makebox[\gainwidth][l]{\textcolor{frameblue}{\raisebox{0.45ex}{\rule{1.000000\gainwidth}{1mm}}}}\hspace{2pt}\makebox[22pt][c]{\textbf{+3.59}} \\
\bottomrule
\end{tabular*}
\vspace{-10pt}
\end{table}

\subsection{Is the Kernel the Source of the Gains?}
\label{r25}
An accuracy difference between two upsamplers may stem from the kernel or its interaction with the downstream head.
Here, we verify that RwR's gains stem from the kernel.

\runinheading{Evaluation without method-specific probes.}
\cref{r23} evaluates open-vocabulary segmentation with RADSeg~\cite{radseg}, where features are projected into a language-aligned space before upsampling and no task-specific probe is trained.
RwR improves on every dataset, showing that the learned kernels remain effective in a feature space defined by text alignment.
Likewise, under a shared linear probe fixed across upsamplers, RwR outperforms prior upsamplers (\cref{r4}).
In both settings, the gains directly reflect the upsampled features rather than a probe fitted to each method.

\runinheading{Isolating the kernel.}
However, these evaluations still compare upsamplers that differ in more than the kernel.
Here, we use PixelUp + RwR, which keeps the PixelUp architecture and only replaces $\mathcal{L}_{\mathrm{rec}}$ with $\mathcal{L}_{\mathrm{RwR}}$ for training.
\cref{r12} therefore isolates the kernel by interpolating between the kernels of PixelUp and PixelUp + RwR, while keeping the LR values and the shared VOC probe fixed.
Accuracy rises steadily as the kernel moves toward PixelUp + RwR, particularly on unseen VFMs, where the gain reaches about ten points.
Thus, the kernel learned through relation supervision is itself the source of the gains.

\subsection{How Can a Good Kernel Be Learned?}
\label{r26}\label{r27}\label{r28}
Given that the kernel drives the gains, we next ask how to learn it.
An HR--LR pair can supervise an upsampler either as query and key features to imitate or as a relation for the kernel to realize.
We compare both with the same source.

\begin{table}[!t]
\centering
\fontsize{8}{9}\selectfont
\setlength{\tabcolsep}{0pt}
\renewcommand{\arraystretch}{1.16}
\captionsetup{position=top}
\caption{Feature vs.\ kernel matching. O.V.: open-vocabulary segmentation with RADSeg, averaged over four datasets as in \cref{r23}. FPS is measured as in \cref{r88}. $\dagger$ indicates single-head attention without RoPE.}
\label{r29}\label{r30}
\vspace{-5pt}
\begin{tabular*}{\linewidth}{@{\extracolsep{\fill}}llccc@{}}
\toprule
Backbone & Matching target & VOC mIoU & O.V. mIoU & FPS \\
\midrule
Bilinear & -- & 84.17 & 50.87 & -- \\
\midrule
RwR & Kernels ($\mathcal{L}_{\mathrm{RwR}}$) & \textbf{87.77} & \textbf{54.46} & 19.24 \\
RwR$^{\dagger}$ & Kernels ($\mathcal{L}_{\mathrm{RwR}}$) & 87.65 & 54.33 & 20.48 \\
PixelUp & Kernels ($\mathcal{L}_{\mathrm{RwR}}$) & 87.71 & 54.32 & 16.99 \\
\midrule
RwR & Features (linear adapter) & 85.56 & 52.06 & 19.24 \\
RwR & Features (1,024-ch.\ Q/K) & 86.80 & 53.67 & 6.93 \\
RwR$^{\dagger}$ & Features (1,024-ch.\ Q/K) & 86.84 & 53.58 & 9.24 \\
\bottomrule
\end{tabular*}
\vspace{-5pt}

\end{table}

\runinheading*{What matters: features or relations?}
We first examine whether the gain of RwR simply comes from distilling VFM features.
To this end, instead of supervising the query--key relation, we apply feature matching (distillation), which trains the queries and keys separately to reproduce HR and LR VFM features (\cref{r29}).
However, with a linear adapter that matches the channels, feature matching remains closer to Bilinear than to RwR.
Because the adapter does not guarantee that the queries and keys lie in the exact VFM feature space, we further widen them to the 1,024 channels of DINOv3-L and match the features directly.
Even with $4.6\times$ the GFLOPs and $2.8\times$ lower FPS than RwR, this variant still falls short of RwR (\cref{r29}).
To further isolate the effect of multi-head aggregation and RoPE, we also compare single-head variants without RoPE ($\dagger$), and the trend is unchanged.
Therefore, learning the relation through kernel matching captures information that simple feature distillation misses.
Moreover, this benefit does not require a large relation source: even with DINOv3-S as the source, RwR outperforms PixelUp, which reconstructs DINOv3-L features (\cref{r108,r110}).

\begin{table}[!t]
\begingroup
\centering\fontsize{8}{9}\selectfont\setlength{\tabcolsep}{1pt}
\captionsetup{position=top}
\caption{
(a) Supervising the final aggregation kernel (head-averaged post-RoPE probabilities) outperforms per-head logit-level and pre-RoPE alternatives.
(b) Relations to the actual LR view outperform relations to pooled HR features.
Gray rows denote the default.
Averaged over four datasets as in \cref{r23}.}
\label{r31}\label{r32}\label{r33}
\vspace{-5pt}
\begin{minipage}[t]{0.60\linewidth}
\centering\vspace{0pt}
\begin{tabular}{@{}lcc@{}}\toprule
\tablehead{Objective} & \tablehead{VOC\\mIoU} & \tablehead{O.V.\\mIoU} \\\midrule
\rowcolor{black!10}Post-RoPE kernel KL & 87.77 & 54.46 \\
Post-RoPE logit MSE & 85.77 & 51.73 \\
Pre-RoPE logit MSE & 86.14 & 52.54 \\
Pre-RoPE kernel KL & 87.50 & 54.15 \\
\bottomrule\end{tabular}\par\vspace{3pt}\textbf{(a) Objective and\\supervision placement}
\end{minipage}\hfill
\begin{minipage}[t]{0.38\linewidth}
\centering\vspace{0pt}
\begin{tabular}{@{}lcc@{}}\toprule
\tablehead{Target} & \tablehead{VOC\\mIoU} & \tablehead{O.V.\\mIoU} \\\midrule
\rowcolor{black!10}Actual LR & 87.77 & 54.46 \\
Pooled HR & 87.52 & 54.12 \\
\bottomrule\end{tabular}\par\vspace{3pt}\textbf{(b) Relation-target\\keys}
\end{minipage}
\vspace{-10pt}
\endgroup

\end{table}

\runinheading{Where and how should the cross-resolution relation be supervised?}
Here, we compare where the relation is supervised, before or after RoPE and on logits or probabilities (\cref{r31}a), and how the training pair is built (\cref{r31}b).
The conclusion is simple: matching the final aggregation kernel, i.e., the head-averaged post-RoPE probabilities computed with the actual LR tokens, which mirrors the actual upsampling process, performs best.
We therefore use this objective and training pair by default.

\runinheading*{Does the benefit hold across architectures and data?}
Because PixelUp freezes a pretrained semantic backbone, we also train PixelUp from scratch, including this backbone; in this setting, $\mathcal{L}_{\mathrm{RwR}}$ again outperforms $\mathcal{L}_{\mathrm{rec}}$, and the gap persists with a doubled training budget (\cref{r99}).
The same holds for NAF with a ConvNeXt-based U-Net encoder~\cite{convnext,unet} (NAF-UNext16), and when RwR is trained on ImageNet~\cite{imagenet} instead of SA-1B/COCO (\cref{r134,r137}).

\subsection{How Does the Learned Kernel Behave?}
\label{r34}\label{r35}\label{r36}

\cref{r53} argued that reconstruction leaves room for the kernel to follow low-level cues such as RGB appearance and spatial proximity.
In contrast, a kernel supervised by HR--LR relations should aggregate by semantics.
Here, we examine whether the learned kernels indeed behave in this way.

\runinheading{Kernel and feature visualization.}
We first inspect the kernels qualitatively.
\cref{r1,r71,r72} visualize kernels at marked HR locations with the upsampled features.
Across these examples, reconstruction-trained kernels collapse onto the nearest candidates or scatter over similarly colored ones, often across the boundary, whereas RwR kernels draw from candidates of the same object, including distant ones.
The upsampled features reflect this difference: those of prior upsamplers carry noisy patterns that follow image texture, indicating a preference for raw RGB signals.
In contrast, RwR yields features that are coherent within objects and change sharply along semantic boundaries.

\begin{table}[!t]
\centering
\fontsize{8}{9}\selectfont
\setlength{\tabcolsep}{1pt}
\newcommand{\camoGain}[3]{\textcolor{black!35}{\rule{0.2pt}{1.8mm}}\makebox[6mm][l]{\textcolor{#1}{\raisebox{0.3mm}{\rule{#2mm}{1.2mm}}}}\hspace{1pt}\makebox[22pt][r]{#3}}
\captionsetup{position=top}
\caption{Camouflaged object segmentation on COD10K (foreground IoU).
Camouflaged objects resemble their surroundings in color and texture, making RGB appearance a misleading cue for aggregation.
RwR improves on every VFM, most on unseen ones.
Visual examples are in \cref{r74,r73}.}
\label{r6}\label{r7}
\vspace{-5pt}
\begin{tabular*}{\linewidth}{@{\extracolsep{\fill}}lcccccc@{}}
\toprule
\multicolumn{7}{c}{COD10K foreground IoU (\%)} \\
\midrule
 & Seen & \multicolumn{5}{c}{Unseen} \\
\cmidrule(lr){2-2}\cmidrule(lr){3-7}
Method & \tablehead{DINO\\v3-B} & \tablehead{DINO\\v2r-B} & \tablehead{Franca\\B} & \tablehead{RADIO\\v2.5-B} & \tablehead{Uns.\\Avg.} & \tablehead{Unseen\\Gain} \\
\midrule
Bilinear & 80.59 & 78.60 & 76.45 & 73.04 & 76.03 & \camoGain{gray}{0}{0.00} \\
AnyUp & 79.55 & 79.21 & 76.78 & 73.48 & 76.49 & \camoGain{gray}{0.457805}{+0.46} \\
NAF & 82.80 & 82.16 & 79.53 & 75.84 & 79.18 & \camoGain{gray}{3.150156}{+3.15} \\
PixelUp & \underline{84.05} & \underline{82.91} & \underline{80.28} & \underline{76.95} & \underline{80.05} & \camoGain{gray}{4.022202}{\underline{+4.02}} \\
\midrule
RwR & \textbf{84.57} & \textbf{84.38} & \textbf{82.37} & \textbf{79.31} & \textbf{82.02} & \camoGain{frameblue}{6}{\textbf{+5.99}} \\
\bottomrule
\end{tabular*}
\vspace{-10pt}
\end{table}

\runinheading{Camouflaged object segmentation.}
Such texture-following behavior is most harmful when objects share color and texture with their surroundings.
Accordingly, we evaluate camouflaged object segmentation on COD10K~\cite{fan2020cod}.
RwR improves on every VFM, with larger margins on unseen VFMs (\cref{r6}).
The difference is especially evident in \cref{r73,r74}: prior upsamplers produce features that follow the surrounding texture, whereas RwR yields features that are coherent within the camouflaged objects.

\begin{figure}[!t]
\centering
\includegraphics[width=\columnwidth]{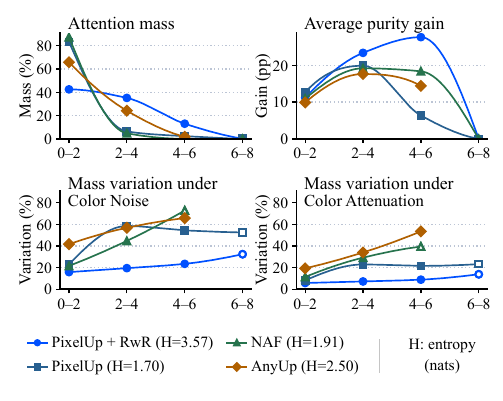}
\vspace{-20pt}
\caption{Kernel weights by distance from the query (VOC, DINOv2-reg-B). Top: attention mass and purity gain. Bottom: relative variation of the weights under color noise and attenuation in the RGB guidance (lower is more stable). \textbf{x-axis}:  distance between the query and each LR cell, in units of the LR grid.}\vspace{-5pt}
\label{r37}\label{r38}
\end{figure}

\runinheading{Does the kernel avoid low-level shortcuts?}
We then quantify these observations with the inference kernels (\cref{r37}).
To analyze proximity shortcuts, we measure the attention mass and its purity gain\footnote{Purity gain indicates the fraction of the attention mass on the ground-truth class of the query, minus that of uniform weighting.} at each distance from the query.
Intuitively, the purity gain measures the precision of LR token choices at each distance.
To analyze color shortcuts, we perturb the RGB guidance with color noise or attenuation while keeping the VFM values fixed, and measure the relative variation of the candidate weights\footnote{Relative variation indicates the variation of the candidate weights over perturbation levels, normalized by their magnitude (\cref{r123}).}.
Prior upsamplers concentrate most of their mass (attention weights) on the nearest candidates, consistent with the proximity shortcut.
Moreover, their weights change substantially under both perturbations, indicating a reliance on RGB appearance.
In contrast, PixelUp + RwR assigns substantially more weight to distant candidates, with the highest purity gain at these distances.
Its weights also remain far more stable under both perturbations at every distance.
Thus, our kernel-level supervision leads networks to look further, select LR tokens more accurately, and rely less on RGB appearance.
That is, these observations are consistent with \cref{r53}.

\begin{figure*}[!t]
\centering
\includegraphics[width=\textwidth]{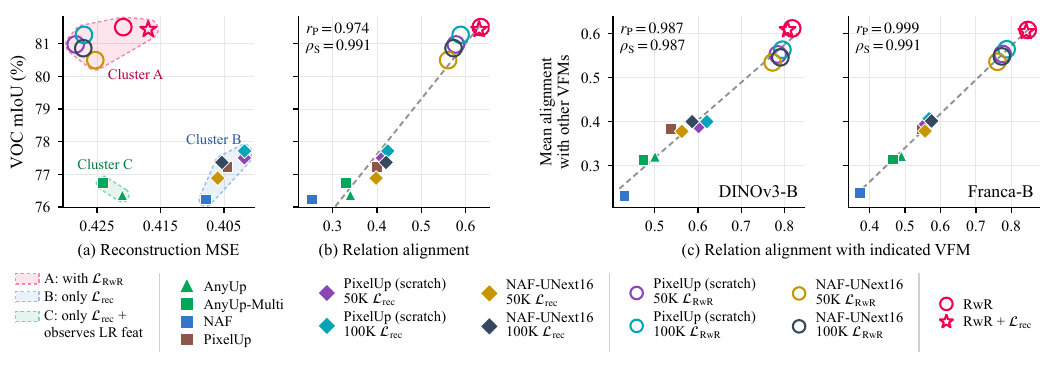}
\vspace{-25pt}
\caption{\textbf{(a-b)} Accuracy versus (a) held-out reconstruction error and (b) relation alignment, averaged over all VFMs in \cref{r9}. Relation alignment is the Pearson correlation between the post-RoPE query--key cosine relations of each upsampler, before softmax, and the HR--LR cosine relations of the VFM (\cref{r119}). \textbf{(c)} Cross-VFM consistency of relation alignment: alignment with DINOv3-B or Franca-B ($x$) versus the mean alignment with the other VFMs ($y$). $\rho_S$, $r_P$: Spearman and Pearson correlations.}\vspace{-5pt}
\label{r39}\label{r40}
\label{r41}\label{r42}
\end{figure*}

\subsection{Is It Simply Kernel Smoothing?}
\label{r43}
Since RwR kernels draw from more distant candidates, one may ask whether their benefit merely stems from smoothing.
If so, they would blur fine structure, and simple smoothing would reproduce their gains.
Here, we examine both.

\begin{table}[!t]
\centering
\fontsize{8}{9}\selectfont
\setlength{\tabcolsep}{1pt}
\newcommand{\disGain}[3]{\textcolor{black!35}{\rule{0.2pt}{1.8mm}}\makebox[6mm][l]{\textcolor{#1}{\raisebox{0.3mm}{\rule{#2mm}{1.2mm}}}}\hspace{1pt}\makebox[22pt][r]{#3}}
\captionsetup{position=top}
\caption{Dichotomous image segmentation on DIS5K~\cite{qin2022dis}. DIS5K objects contain thin and intricate structures. RwR improves on every VFM, with large gains on these fine objects.}
\label{r8}
\vspace{-5pt}
\begin{tabular*}{\linewidth}{@{\extracolsep{\fill}}lcccccc@{}}
\toprule
\multicolumn{7}{c}{DIS foreground IoU (\%)} \\
\midrule
 & Seen & \multicolumn{5}{c}{Unseen} \\
\cmidrule(lr){2-2}\cmidrule(lr){3-7}
Method & \tablehead{DINO\\v3-B} & \tablehead{DINO\\v2r-B} & \tablehead{Franca\\B} & \tablehead{RADIO\\v2.5-B} & \tablehead{Uns.\\Avg.} & \tablehead{Unseen\\Gain} \\
\midrule
Bilinear & 64.07 & 59.58 & 61.17 & 62.74 & 61.16 & \disGain{gray}{0}{0.00} \\
AnyUp & 66.04 & 64.59 & 64.74 & 66.13 & 65.15 & \disGain{gray}{2.210980}{+3.99} \\
NAF & 69.21 & 66.29 & 66.92 & 68.13 & 67.12 & \disGain{gray}{3.299018}{+5.95} \\
PixelUp & \underline{71.98} & \underline{67.94} & \underline{68.92} & \underline{70.74} & \underline{69.20} & \disGain{gray}{4.453472}{\underline{+8.04}} \\
\midrule
RwR & \textbf{73.34} & \textbf{71.26} & \textbf{71.64} & \textbf{73.08} & \textbf{71.99} & \disGain{frameblue}{6}{\textbf{+10.83}} \\
\bottomrule
\end{tabular*}
\vspace{-5pt}
\end{table}

\begin{table}[!t]
\centering
\fontsize{8}{9.5}\selectfont
\setlength{\tabcolsep}{0pt}
\renewcommand{\arraystretch}{1.12}
\settowidth{\gainmethodwidth}{Bilinear}
\setlength{\gainwidth}{\dimexpr\columnwidth-\gainmethodwidth-146pt\relax}
\setlength{\gainwidth}{0.5\gainwidth}
\captionsetup{position=top}
\caption{Accuracy within 4-pixel ground-truth boundary bands (VOC mIoU, NYUv2 $\delta_1$).
Seen: DINOv3-B. Unseen: average over DINOv2-reg-B, Franca-B, and RADIOv2.5-B.
The margin of RwR grows at object boundaries, where fine structure matters most.}
\label{r44}\label{r45}
\vspace{-5pt}
\begin{tabular*}{\columnwidth}{@{}l@{\hspace{1pt}}>{\centering\arraybackslash}p{22pt}>{\centering\arraybackslash}p{25pt}@{\hspace{1pt}}c@{\hspace{3pt}}>{\centering\arraybackslash}p{22pt}>{\centering\arraybackslash}p{25pt}@{\hspace{1pt}}c@{}}
\toprule
\multirow[c]{3}{*}{Method} & \multicolumn{3}{c}{VOC mIoU@4} & \multicolumn{3}{c}{NYU $\delta_1$@4} \\
\cmidrule(lr){2-4}\cmidrule(lr){5-7}
 & \tablehead{Seen} & \tablehead{Unseen} & \tablehead{Uns. Gain\\vs AnyUp} & \tablehead{Seen} & \tablehead{Unseen} & \tablehead{Uns. Gain\\vs AnyUp} \\
\midrule
\textcolor{gray}{Bilinear} & \textcolor{gray}{58.92} & \textcolor{gray}{54.29} &  & \textcolor{gray}{71.78} & \textcolor{gray}{67.98} &  \\
AnyUp & 66.30 & 65.98 & \makebox[\gainwidth][l]{\rlap{\hspace{0.00000000\gainwidth}\textcolor{black!35}{\raisebox{0.1ex}{\rule{0.25pt}{1.8mm}}}}\hspace{0.00000000\gainwidth}\textcolor{gray}{\raisebox{0.45ex}{\rule{0.00000000\gainwidth}{1mm}}}}\hspace{1pt}\makebox[22pt][r]{0.00} & 74.37 & 72.11 & \makebox[\gainwidth][l]{\rlap{\hspace{0.25339395\gainwidth}\textcolor{black!35}{\raisebox{0.1ex}{\rule{0.25pt}{1.8mm}}}}\hspace{0.25339395\gainwidth}\textcolor{gray}{\raisebox{0.45ex}{\rule{0.00000000\gainwidth}{1mm}}}}\hspace{1pt}\makebox[22pt][r]{0.00} \\
NAF & 69.05 & 67.71 & \makebox[\gainwidth][l]{\rlap{\hspace{0.00000000\gainwidth}\textcolor{black!35}{\raisebox{0.1ex}{\rule{0.25pt}{1.8mm}}}}\hspace{0.00000000\gainwidth}\textcolor{gray}{\raisebox{0.45ex}{\rule{0.23591012\gainwidth}{1mm}}}}\hspace{1pt}\makebox[22pt][r]{+1.73} & 75.02 & \underline{72.32} & \makebox[\gainwidth][l]{\rlap{\hspace{0.25339395\gainwidth}\textcolor{black!35}{\raisebox{0.1ex}{\rule{0.25pt}{1.8mm}}}}\hspace{0.25339395\gainwidth}\textcolor{gray}{\raisebox{0.45ex}{\rule{0.08815365\gainwidth}{1mm}}}}\hspace{1pt}\makebox[22pt][r]{\underline{+0.21}} \\
PixelUp & \underline{72.67} & \underline{68.87} & \makebox[\gainwidth][l]{\rlap{\hspace{0.00000000\gainwidth}\textcolor{black!35}{\raisebox{0.1ex}{\rule{0.25pt}{1.8mm}}}}\hspace{0.00000000\gainwidth}\textcolor{gray}{\raisebox{0.45ex}{\rule{0.39477988\gainwidth}{1mm}}}}\hspace{1pt}\makebox[22pt][r]{\underline{+2.90}} & \underline{75.38} & 71.50 & \makebox[\gainwidth][l]{\rlap{\hspace{0.25339395\gainwidth}\textcolor{black!35}{\raisebox{0.1ex}{\rule{0.25pt}{1.8mm}}}}\hspace{0.00000000\gainwidth}\textcolor{gray}{\raisebox{0.45ex}{\rule{0.25339395\gainwidth}{1mm}}}}\hspace{1pt}\makebox[22pt][r]{-0.61} \\
\midrule
RwR & \textbf{73.30} & \textbf{73.31} & \makebox[\gainwidth][l]{\rlap{\hspace{0.00000000\gainwidth}\textcolor{black!35}{\raisebox{0.1ex}{\rule{0.25pt}{1.8mm}}}}\hspace{0.00000000\gainwidth}\textcolor{frameblue}{\raisebox{0.45ex}{\rule{1.00000000\gainwidth}{1mm}}}}\hspace{1pt}\makebox[22pt][r]{\textbf{+7.34}} & \textbf{75.88} & \textbf{73.89} & \makebox[\gainwidth][l]{\rlap{\hspace{0.25339395\gainwidth}\textcolor{black!35}{\raisebox{0.1ex}{\rule{0.25pt}{1.8mm}}}}\hspace{0.25339395\gainwidth}\textcolor{frameblue}{\raisebox{0.45ex}{\rule{0.74660605\gainwidth}{1mm}}}}\hspace{1pt}\makebox[22pt][r]{\textbf{+1.79}} \\
\bottomrule
\end{tabular*}
\vspace{-5pt}
\end{table}

\runinheading{Does RwR recover fine structure?}
The value of feature upsampling lies in fine structure that LR features cannot resolve, such as object boundaries and thin parts.
Although RwR kernels often draw from more distant candidates than reconstruction-trained kernels, they weight candidates by semantic coherence rather than proximity, and thus do not blur such structure.
We verify this in two settings.
First, we measure accuracy within narrow bands around ground-truth boundaries (\cref{r44}).
Within these bands, the margin of RwR over PixelUp on unseen VOC backbones is about three times its whole-image margin, and depth boundaries improve as well.
Next, we evaluate dichotomous image segmentation on DIS5K~\cite{qin2022dis}, whose objects contain thin and intricate structures (\cref{r8}).
To preserve fine details and to evaluate the transferability of the kernels to higher resolutions, we use a higher input resolution of $896\times896$.
RwR outperforms PixelUp on every VFM, by 2.8 points on the unseen average.
This indicates that referring to more LR tokens within each semantic region does not come at the cost of thin boundaries; rather, RwR preserves them better.

\runinheading{Can smoothing reproduce the gains?}
Conversely, we test whether smoothing a reconstruction-trained kernel reproduces the gains of RwR.
However, smoothing PixelUp's attention by temperature scaling or regularization toward a uniform kernel yields little or no improvement (\cref{r97}).
Thus, the gains of RwR are not reproduced by simple smoothing, but stem from where the kernel places its weight.

\subsection{What Characterizes a Good Kernel?}
\label{r46}
Having seen how the learned kernel behaves, we now ask which measurable property characterizes a good kernel.

\runinheading{Relation alignment or reconstruction error?}
We first examine the most intuitive candidate, reconstruction error, which prior methods optimize, and compare it with relation alignment.
However, accuracy against reconstruction error splits into three clusters by design choice (\cref{r39}(a)): models trained with $\mathcal{L}_{\mathrm{RwR}}$, models trained only with $\mathcal{L}_{\mathrm{rec}}$, and models whose encoders also observe the LR features.
Moreover, within each cluster, reconstruction error correlates little with accuracy.
Reconstruction error alone thus does not fully reflect upsampling quality.
In contrast, against relation alignment, all evaluated models follow a single trend with a strong correlation (\cref{r39}(b)).
We therefore suggest that relation alignment deserves more attention as an indicator of upsampling quality.
Exact values are in \cref{r127}.

\runinheading{Is the trend specific to the VFM pool?}
However, this trend could depend on the VFMs over which alignment is averaged.
We therefore measure the alignment of each upsampler with a single VFM, such as DINOv3-B or Franca-B.
It closely tracks the mean alignment with the other VFMs in \cref{r9} (\cref{r39}(c)).
Thus, the link between relation alignment and accuracy is consistent across the VFMs we evaluate.
Moreover, RwR aligns best with every VFM (\cref{r127}), suggesting that its gains may extend to other VFMs.

\begin{table}[!t]
\centering
\scriptsize
\setlength{\tabcolsep}{2pt}
\renewcommand{\arraystretch}{1.2}
\setlength{\aboverulesep}{0pt}
\setlength{\belowrulesep}{0pt}
\newcommand{\relationgaincell}[2]{\warmheat{#1}{{\fontsize{9}{10.5}\selectfont\strut #2}}}
\captionsetup{position=top}
\caption{$r$: agreement (Pearson) between the HR--LR relations of DINOv3-L and each VFM. Gain: VOC mIoU gain (pp) from interpolating only the kernel from PixelUp to PixelUp + RwR (\cref{r12}). Full matrix in \cref{r122}.}
\label{r47}

\begin{tabular}{@{}l*{9}{c}}
\toprule
& \shortstack{DINO\\v3-B} & \shortstack{DINO\\v2r-B} & \shortstack{Franca\\B} & \shortstack{RADIO\\v2.5-B} & \shortstack{\raisebox{-1.412pt}[\height][\depth]{SigLIP2}\\B-16} & \shortstack{Clear-\\CLIP-B} & \shortstack{DeiT-\\III-B} & \shortstack{Swin\\B} & \shortstack{Conv-\\NeXt-B} \\
\midrule
{\fontsize{9}{10.5}\selectfont $r$} & \relationgaincell{100}{.97} & \relationgaincell{66}{.76} & \relationgaincell{76}{.82} & \relationgaincell{58}{.71} & \relationgaincell{0}{.35} & \relationgaincell{6}{.39} & \relationgaincell{24}{.50} & \relationgaincell{29}{.53} & \relationgaincell{40}{.60} \\
{\fontsize{9}{10.5}\selectfont Gain} & \relationgaincell{0}{0.2} & \relationgaincell{15}{1.7} & \relationgaincell{11}{1.3} & \relationgaincell{12}{1.4} & \relationgaincell{49}{5.2} & \relationgaincell{30}{3.3} & \relationgaincell{41}{4.4} & \relationgaincell{100}{10.4} & \relationgaincell{98}{10.2} \\
\bottomrule
\end{tabular}
\vspace{-5pt}
\end{table}

\subsection{Does Transfer Require Similar VFM Relations?}
\label{r48}\label{r49}\label{r50}
Finally, one may suspect that RwR transfers simply because the evaluated VFMs have HR--LR relations similar to those of the relation source, so that a kernel suited to one VFM trivially suits the others.
To test this, we measure the agreement between the HR--LR relations of DINOv3-L, our relation source, and those of every VFM in \cref{r9} (\cref{r47}).
The relation of DINOv3-L agrees strongly with those of DINO-style VFMs, but much less with those of image--text and supervised VFMs.
However, RwR still yields clear gains on these VFMs (\cref{r47}).
That is, RwR is effective even where the relations of VFMs differ substantially from those of the relation source.
Therefore, a single value-agnostic kernel learned by matching cross-resolution relations serves the diverse VFM families we evaluate.
This indicates that kernel matching on cross-resolution relations is an effective route to universal feature upsampling.

\nobalance\section{Conclusion}

We proposed RwR, which trains a universal feature upsampler to match the HR--LR relations of a VFM, without any reconstruction loss.
The learned kernels aggregate semantically coherent regions with less reliance on low-level shortcuts.
As a result, RwR outperforms prior universal upsamplers, especially on unseen VFMs.
Moreover, relation alignment tracks upsampling quality better than reconstruction error.
Notably, RwR remains effective even on VFMs whose relations differ substantially from those of the relation source, so a single kernel can serve diverse VFM families.
We hope these results encourage treating aggregation kernels as learning targets in their own right.

\par\endgroup
\bibliographystyle{ieeenat_fullname}
\section*{LLM Usage Statement}
We used OpenAI Codex and Anthropic Claude as a coding agent to assist with manuscript editing, code implementation, and writing scripts to generate figures and tables. The authors are responsible for the scientific content and results.

\begingroup
\small
\emergencystretch=1em
\bibliography{references}

@inproceedings{adamw,
  author       = {Ilya Loshchilov and
                  Frank Hutter},
  title        = {Decoupled Weight Decay Regularization},
  booktitle    = {7th International Conference on Learning Representations, {ICLR} 2019,
                  New Orleans, LA, USA, May 6-9, 2019},
  publisher    = {OpenReview.net},
  year         = {2019}
}

@inproceedings{ade20k,
  title={Scene parsing through ade20k dataset},
  author={Zhou, Bolei and Zhao, Hang and Puig, Xavier and Fidler, Sanja and Barriuso, Adela and Torralba, Antonio},
  booktitle={2017 IEEE conference on computer vision and pattern recognition (CVPR)},
  pages={5122--5130},
  year={2017},
  organization={IEEE}
}

@inproceedings{anyup,
  title={Anyup: Universal feature upsampling},
  author={Wimmer, Thomas and Truong, Prune and Rakotosaona, Marie-Julie and Oechsle, Michael and Tombari, Federico and Schiele, Bernt and Lenssen, Jan Eric},
  booktitle={International Conference on Learning Representations},
  volume={2026},
  pages={140700--140720},
  year={2026}
}

@article{attention-transfer,
  title={Paying more attention to attention: Improving the performance of convolutional neural networks via attention transfer},
  author={Zagoruyko, Sergey and Komodakis, Nikos},
  journal={arXiv preprint arXiv:1612.03928},
  year={2016}
}

@inproceedings{carafe,
  title={Carafe: Content-aware reassembly of features},
  author={Wang, Jiaqi and Chen, Kai and Xu, Rui and Liu, Ziwei and Loy, Chen Change and Lin, Dahua},
  booktitle={2019 IEEE/CVF International Conference on Computer Vision (ICCV)},
  pages={3007--3016},
  year={2019},
  organization={IEEE}
}

@inproceedings{cirkd,
  title={Cross-image relational knowledge distillation for semantic segmentation},
  author={Yang, Chuanguang and Zhou, Helong and An, Zhulin and Jiang, Xue and Xu, Yongjun and Zhang, Qian},
  booktitle={2022 IEEE/CVF Conference on Computer Vision and Pattern Recognition (CVPR)},
  pages={12309--12318},
  year={2022},
  organization={IEEE}
}

@inproceedings{cityscapes,
  title={The cityscapes dataset for semantic urban scene understanding},
  author={Cordts, Marius and Omran, Mohamed and Ramos, Sebastian and Rehfeld, Timo and Enzweiler, Markus and Benenson, Rodrigo and Franke, Uwe and Roth, Stefan and Schiele, Bernt},
  booktitle={Proceedings of the IEEE conference on computer vision and pattern recognition},
  pages={3213--3223},
  year={2016}
}

@inproceedings{clearclip,
  title={Clearclip: Decomposing clip representations for dense vision-language inference},
  author={Lan, Mengcheng and Chen, Chaofeng and Ke, Yiping and Wang, Xinjiang and Feng, Litong and Zhang, Wayne},
  booktitle={European Conference on Computer Vision},
  pages={143--160},
  year={2024},
  organization={Springer}
}

@InProceedings{clip,
  title = 	 {Learning Transferable Visual Models From Natural Language Supervision},
  author =       {Radford, Alec and Kim, Jong Wook and Hallacy, Chris and Ramesh, Aditya and Goh, Gabriel and Agarwal, Sandhini and Sastry, Girish and Askell, Amanda and Mishkin, Pamela and Clark, Jack and Krueger, Gretchen and Sutskever, Ilya},
  booktitle = 	 {Proceedings of the 38th International Conference on Machine Learning},
  pages = 	 {8748--8763},
  year = 	 {2021},
  editor = 	 {Meila, Marina and Zhang, Tong},
  volume = 	 {139},
  series = 	 {Proceedings of Machine Learning Research},
  month = 	 {18--24 Jul},
  publisher =    {PMLR}
}

@inproceedings{coco,
  title={Microsoft coco: Common objects in context},
  author={Lin, Tsung-Yi and Maire, Michael and Belongie, Serge and Hays, James and Perona, Pietro and Ramanan, Deva and Doll{\'a}r, Piotr and Zitnick, C Lawrence},
  booktitle={European conference on computer vision},
  pages={740--755},
  year={2014},
  organization={Springer}
}

@inproceedings{convnext,
  title={A convnet for the 2020s},
  author={Liu, Zhuang and Mao, Hanzi and Wu, Chao-Yuan and Feichtenhofer, Christoph and Darrell, Trevor and Xie, Saining},
  booktitle={2022 IEEE/CVF conference on computer vision and pattern recognition (CVPR)},
  pages={11966--11976},
  year={2022},
  organization={IEEE}
}

@inproceedings{deitiii,
  title={Deit iii: Revenge of the vit},
  author={Touvron, Hugo and Cord, Matthieu and J{\'e}gou, Herv{\'e}},
  booktitle={European conference on computer vision},
  pages={516--533},
  year={2022},
  organization={Springer}
}

@article{dinov2,
  title={Dinov2: Learning robust visual features without supervision},
  author={Oquab, Maxime and Darcet, Timoth{\'e}e and Moutakanni, Th{\'e}o and Vo, Huy and Szafraniec, Marc and Khalidov, Vasil and Fernandez, Pierre and Haziza, Daniel and Massa, Francisco and El-Nouby, Alaaeldin and others},
  journal={arXiv preprint arXiv:2304.07193},
  year={2023}
}

@inproceedings{dinov2-registers,
  title={Vision transformers need registers},
  author={Darcet, Timoth{\'e}e and Oquab, Maxime and Mairal, Julien and Bojanowski, Piotr},
  booktitle={International conference on learning representations},
  volume={2024},
  pages={2632--2652},
  year={2024}
}

@article{dinov3,
  title={Dinov3},
  author={Sim{\'e}oni, Oriane and Vo, Huy V and Seitzer, Maximilian and Baldassarre, Federico and Oquab, Maxime and Jose, Cijo and Khalidov, Vasil and Szafraniec, Marc and Yi, Seungeun and Ramamonjisoa, Micha{\"e}l and others},
  journal={arXiv preprint arXiv:2508.10104},
  year={2025}
}

@inproceedings{elbanani2024probe3d,
  title={Probing the 3d awareness of visual foundation models},
  author={El Banani, Mohamed and Raj, Amit and Maninis, Kevis-Kokitsi and Kar, Abhishek and Li, Yuanzhen and Rubinstein, Michael and Sun, Deqing and Guibas, Leonidas and Johnson, Justin and Jampani, Varun},
  booktitle={2024 IEEE/CVF Conference on Computer Vision and Pattern Recognition (CVPR)},
  pages={21795--21806},
  year={2024},
  organization={IEEE}
}

@inproceedings{fan2020cod,
  title={Camouflaged object detection},
  author={Fan, Deng-Ping and Ji, Ge-Peng and Sun, Guolei and Cheng, Ming-Ming and Shen, Jianbing and Shao, Ling},
  booktitle={2020 IEEE/CVF Conference on Computer Vision and Pattern Recognition (CVPR)},
  pages={2774--2784},
  year={2020},
  organization={IEEE}
}

@inproceedings{featup,
  title={Featup: A model-agnostic framework for features at any resolution},
  author={Fu, Stephanie and Hamilton, Mark and Brandt, Laura E and Feldmann, Axel and Zhang, Zhoutong and Freeman, William},
  booktitle={International Conference on Learning Representations},
  volume={2024},
  pages={45324--45350},
  year={2024}
}

@inproceedings{franca,
  title={Franca: Nested matryoshka clustering for scalable visual representation learning},
  author={Venkataramanan, Shashanka and Pariza, Valentinos and Salehi, Mohammadreza and Knobel, Lukas and Ramzi, Elias and Gidaris, Spyros and Bursuc, Andrei and Asano, Yuki M},
  booktitle={Proceedings of the IEEE/CVF Conference on Computer Vision and Pattern Recognition},
  pages={10533--10544},
  year={2026}
}

@inproceedings{imagenet,
  title={Imagenet: A large-scale hierarchical image database},
  author={Deng, Jia and Dong, Wei and Socher, Richard and Li, Li-Jia and Li, Kai and Fei-Fei, Li},
  booktitle={2009 IEEE conference on computer vision and pattern recognition},
  pages={248--255},
  year={2009},
  organization={Ieee}
}

@article{jafar,
  title={Jafar: Jack up any feature at any resolution},
  author={Couairon, Paul and Chambon, Loick and Serrano, Louis and Haugeard, Jean-Emmanuel and Cord, Matthieu and Thome, Nicolas},
  journal={Advances in Neural Information Processing Systems},
  volume={38},
  pages={99265--99292},
  year={2026}
}

@inproceedings{kitti,
  title={Are we ready for autonomous driving? the kitti vision benchmark suite},
  author={Geiger, Andreas and Lenz, Philip and Urtasun, Raquel},
  booktitle={2012 IEEE conference on computer vision and pattern recognition},
  pages={3354--3361},
  year={2012},
  organization={IEEE}
}

@inproceedings{lan2024proxyclip,
  title={Proxyclip: Proxy attention improves clip for open-vocabulary segmentation},
  author={Lan, Mengcheng and Chen, Chaofeng and Ke, Yiping and Wang, Xinjiang and Feng, Litong and Zhang, Wayne},
  booktitle={European Conference on Computer Vision},
  pages={70--88},
  year={2024},
  organization={Springer}
}

@inproceedings{loftup,
  title={LoftUp: Learning a coordinate-based feature upsampler for vision foundation models},
  author={Huang, Haiwen and Chen, Anpei and Havrylov, Volodymyr and Geiger, Andreas and Zhang, Dan},
  booktitle={2025 IEEE/CVF International Conference on Computer Vision (ICCV)},
  pages={9913--9923},
  year={2025},
  organization={IEEE}
}

@article{minilm,
  title={Minilm: Deep self-attention distillation for task-agnostic compression of pre-trained transformers},
  author={Wang, Wenhui and Wei, Furu and Dong, Li and Bao, Hangbo and Yang, Nan and Zhou, Ming},
  journal={Advances in neural information processing systems},
  volume={33},
  pages={5776--5788},
  year={2020}
}

@inproceedings{naf,
  title={NAF: Zero-shot feature upsampling via neighborhood attention filtering},
  author={Chambon, Lo{\"\i}ck and Couairon, Paul and Zablocki, Eloi and Boulch, Alexandre and Thome, Nicolas and Cord, Matthieu},
  booktitle={Proceedings of the IEEE/CVF Conference on Computer Vision and Pattern Recognition},
  pages={26604--26613},
  year={2026}
}

@inproceedings{nyuv2,
  title={Indoor segmentation and support inference from rgbd images},
  author={Silberman, Nathan and Hoiem, Derek and Kohli, Pushmeet and Fergus, Rob},
  booktitle={European conference on computer vision},
  pages={746--760},
  year={2012},
  organization={Springer}
}

@article{pascal-voc,
  title={The pascal visual object classes challenge: A retrospective},
  author={Everingham, Mark and Eslami, SM Ali and Van Gool, Luc and Williams, Christopher KI and Winn, John and Zisserman, Andrew},
  journal={International journal of computer vision},
  volume={111},
  number={1},
  pages={98--136},
  year={2015},
  publisher={Springer}
}

@article{pixelup,
  title={PixelUp: Zero-Shot Semantic Feature Upsampling for Fine-Grained Vision Tasks},
  author={Singh, Deepank and Nihal, Anurag and Hoskere, Vedhus},
  journal={arXiv preprint arXiv:2608.02792},
  year={2026}
}

@inproceedings{qin2022dis,
  title={Highly accurate dichotomous image segmentation},
  author={Qin, Xuebin and Dai, Hang and Hu, Xiaobin and Fan, Deng-Ping and Shao, Ling and Van Gool, Luc},
  booktitle={European conference on computer vision},
  pages={38--56},
  year={2022},
  organization={Springer}
}

@inproceedings{radio25,
  title={Radiov2. 5: Improved baselines for agglomerative vision foundation models},
  author={Heinrich, Greg and Ranzinger, Mike and Yin, Hongxu and Lu, Yao and Kautz, Jan and Tao, Andrew and Catanzaro, Bryan and Molchanov, Pavlo},
  booktitle={Proceedings of the IEEE/CVF Conference on Computer Vision and Pattern Recognition},
  pages={22487--22497},
  year={2025}
}

@inproceedings{radseg,
  title={Radseg: Unleashing parameter and compute efficient zero-shot open-vocabulary segmentation using agglomerative models},
  author={Alama, Omar and Jariwala, Darshil and Bhattacharya, Avigyan and Kim, Seungchan and Wang, Wenshan and Scherer, Sebastian},
  booktitle={Proceedings of the IEEE/CVF Conference on Computer Vision and Pattern Recognition},
  pages={9294--9304},
  year={2026}
}

@inproceedings{ranzinger2024amradio,
  title={Am-radio: Agglomerative vision foundation model reduce all domains into one},
  author={Ranzinger, Mike and Heinrich, Greg and Kautz, Jan and Molchanov, Pavlo},
  booktitle={2024 IEEE/CVF Conference on Computer Vision and Pattern Recognition (CVPR)},
  pages={12490--12500},
  year={2024},
  organization={IEEE}
}

@inproceedings{relational-kd,
  title={Relational knowledge distillation},
  author={Park, Wonpyo and Kim, Dongju and Lu, Yan and Cho, Minsu},
  booktitle={2019 IEEE/CVF Conference on Computer Vision and Pattern Recognition (CVPR)},
  pages={3962--3971},
  year={2019},
  organization={IEEE}
}

@article{resfu,
  title={A refreshed similarity-based upsampler for direct high-ratio feature upsampling},
  author={Zhou, Minghao and Wang, Hong and Zheng, Yefeng and Meng, Deyu},
  journal={IEEE Transactions on Neural Networks and Learning Systems},
  year={2025},
  publisher={IEEE}
}

@article{rope,
  title={Roformer: Enhanced transformer with rotary position embedding},
  author={Su, Jianlin and Ahmed, Murtadha and Lu, Yu and Pan, Shengfeng and Bo, Wen and Liu, Yunfeng},
  journal={Neurocomputing},
  volume={568},
  pages={127063},
  year={2024},
  publisher={Elsevier}
}

@article{sapa,
  title={SAPA: Similarity-aware point affiliation for feature upsampling},
  author={Lu, Hao and Liu, Wenze and Ye, Zixuan and Fu, Hongtao and Liu, Yuliang and Cao, Zhiguo},
  journal={Advances in Neural Information Processing Systems},
  volume={35},
  pages={20889--20901},
  year={2022}
}

@article{sapa-extended,
  title={On point affiliation in feature upsampling},
  author={Liu, Wenze and Lu, Hao and Liu, Yuliang and Cao, Zhiguo},
  journal={arXiv preprint arXiv:2307.08198},
  year={2023}
}

@inproceedings{segment-anything,
  title={Segment anything},
  author={Kirillov, Alexander and Mintun, Eric and Ravi, Nikhila and Mao, Hanzi and Rolland, Chloe and Gustafson, Laura and Xiao, Tete and Whitehead, Spencer and Berg, Alexander C and Lo, Wan-Yen and others},
  booktitle={2023 IEEE/CVF international conference on computer vision (ICCV)},
  pages={3992--4003},
  year={2023},
  organization={IEEE}
}

@article{siglip2,
  title={Siglip 2: Multilingual vision-language encoders with improved semantic understanding, localization, and dense features},
  author={Tschannen, Michael and Gritsenko, Alexey and Wang, Xiao and Naeem, Muhammad Ferjad and Alabdulmohsin, Ibrahim and Parthasarathy, Nikhil and Evans, Talfan and Beyer, Lucas and Xia, Ye and Mustafa, Basil and others},
  journal={arXiv preprint arXiv:2502.14786},
  year={2025}
}

@inproceedings{structured-kd,
  title={Structured knowledge distillation for semantic segmentation},
  author={Liu, Yifan and Chen, Ke and Liu, Chris and Qin, Zengchang and Luo, Zhenbo and Wang, Jingdong},
  booktitle={Proceedings of the IEEE/CVF conference on computer vision and pattern recognition},
  pages={2604--2613},
  year={2019}
}

@inproceedings{swin,
  title={Swin transformer: Hierarchical vision transformer using shifted windows},
  author={Liu, Ze and Lin, Yutong and Cao, Yue and Hu, Han and Wei, Yixuan and Zhang, Zheng and Lin, Stephen and Guo, Baining},
  booktitle={2021 IEEE/CVF international conference on computer vision (ICCV)},
  pages={9992--10002},
  year={2021},
  organization={Ieee}
}

@inproceedings{unet,
  title={U-net: Convolutional networks for biomedical image segmentation},
  author={Ronneberger, Olaf and Fischer, Philipp and Brox, Thomas},
  booktitle={International Conference on Medical image computing and computer-assisted intervention},
  pages={234--241},
  year={2015},
  organization={Springer}
}

@inproceedings{wysoczanska2024clipdinoiser,
  title={Clip-dinoiser: Teaching clip a few dino tricks for open-vocabulary semantic segmentation},
  author={Wysocza{\'n}ska, Monika and Sim{\'e}oni, Oriane and Ramamonjisoa, Micha{\"e}l and Bursuc, Andrei and Trzci{\'n}ski, Tomasz and P{\'e}rez, Patrick},
  booktitle={European Conference on Computer Vision},
  pages={320--337},
  year={2024},
  organization={Springer}
}

@article{yu2025repa,
  title={Representation alignment for generation: Training diffusion transformers is easier than you think},
  author={Yu, Sihyun and Kwak, Sangkyung and Jang, Huiwon and Jeong, Jongheon and Huang, Jonathan and Shin, Jinwoo and Xie, Saining},
  journal={arXiv preprint arXiv:2410.06940},
  year={2024}
}
\endgroup
\clearpage
\nobalance
\appendix
\setcounter{table}{0}\renewcommand{\thetable}{S\arabic{table}}
\renewcommand{\theHtable}{supp.\arabic{table}}
\setcounter{figure}{0}\renewcommand{\thefigure}{S\arabic{figure}}
\renewcommand{\theHfigure}{supp.\arabic{figure}}
\maketitlesupplementary

\cref{r81,r82} describe the implementation and evaluation protocols, \cref{r92,r94,r117,r128} provide details and additional results for \cref{r61,r26,r34,r43,r46,r48}, and \cref{r131} reports robustness to training data and training runs.

\section{Implementation Details}
\label{r81}

\runinheading*{Kernel predictor.}
For the kernel predictor, RwR mostly follows PixelUp~\cite{pixelup}. However, we simplify it in two ways: we remove the shallow RGB pixel encoder and we remove the final query and key projections.
These simplifications increase throughput from 16.99 to 19.24 FPS (\cref{r88}), with slight performance gain in most cases. The final attention uses four heads with a total width of 256, and the values never enter the computation of queries or keys, which is identical to the original implementation of PixelUp.

\runinheading*{Local multi-head aggregation.}
For each output location $i$, $\mathcal{N}(i)$ is the $9\times9$ LR neighborhood around its corresponding LR position.
With $M=4$ heads, the kernel and the aggregation are

\begin{equation}\begin{gathered}
A^{(m)}_{ij}=\frac{\exp\bigl(s^{(m)}_{ij}\bigr)}{\sum_{k\in\mathcal{N}(i)}\exp\bigl(s^{(m)}_{ik}\bigr)},
\\
A_{ij}=\frac{1}{M}\sum_{m=1}^{M}A^{(m)}_{ij},
\quad
\hat{F}_i=\sum_{j\in\mathcal{N}(i)}A_{ij}V_j .
\end{gathered}
\end{equation}
Per-head probabilities are averaged and the resulting kernel is applied to all channels of $V$ without splitting or projecting them, so the output keeps the feature space of the input VFM.

\runinheading*{Relation target and loss.}
Following PixelUp, $F^{\mathrm{HR}}$ and $F^{\mathrm{LR}}$ are extracted with DINOv3-L from the aligned HR and LR views, and $P$ is computed as in \cref{r60} over the same $\mathcal{N}(i)$.
$P$ is detached, and the KL divergence is averaged over HR locations and images.

\runinheading*{Training.}
We train for 50K iterations on SA-1B and COCO, sampled at a 1:1 ratio, with batch size 4, AdamW~\cite{adamw} (learning rate $2\times10^{-4}$, weight decay 0.05), and cosine decay, sampling HR image sizes from $\{576,640,896\}$ and LR scale factors from $\{1/4,1/2\}$.
We use $\tau=0.1$ and report EMA weights with a decay of 0.999.
We use a single temperature, $\tau=0.1$, across all experiments and all evaluated VFMs, without any additional tuning. The temperature sweep in \cref{r114} is the only exception. We note that the primary source of the performance gain is not in the training data changes as shown in \cref{r134}.

\runinheading*{Inference.}
Queries are placed on the desired output grid and keys on the native LR grid of the evaluated VFM; the relation target is not computed. In most cases, $F^{\mathrm{HR}}$ is considered as the \textit{low}-resolution feature, and is upsampled up to the native RGB resolution.

\section{Evaluation Protocols}
\label{r82}\label{r83}

\subsection{Probes and dense prediction}\label{r84}
We use the fitted and shared probes of \cref{r15}; scores under the two protocols are not directly comparable.
Upsamplers and VFMs remain frozen. All probing results are re-evaluated under our settings with official upsampler weights.

\runinheading*{Segmentation.}
Following our baselines PixelUp~\cite{pixelup}, NAF~\cite{naf} and AnyUp~\cite{anyup}, each probe is a $1\times1$ linear layer on the upsampled features. This design choice is to deliberately avoid deeper or convolutional heads, since such heads have their own spatial receptive field and can therefore learn to refine boundaries or aggregate context on their own.
The linear layer is trained with cross-entropy on $448\times448$ center crops for 20 epochs with batch size 2, AdamW (learning rate $5\times10^{-4}$, weight decay $10^{-5}$), and per-iteration cosine decay to zero.
Void pixels are ignored, and mIoU is computed from a confusion matrix accumulated over the full validation set.
ADE20K probes are trained for 5 epochs with the 151-class configuration of NAF~\cite{naf}.

\runinheading*{Depth.}
The NYUv2 probe follows the segmentation setting except for its output, loss, and metric.
Following NAF~\cite{naf} and Probe3D~\cite{elbanani2024probe3d}, it predicts weights over 256 uniform depth bins in $[0.001, 10]$\,m, and the depth is the weighted sum of the bin centers.
It is trained with a scale-invariant log loss and a multi-scale gradient matching loss.
We evaluate pixels with ground-truth depth in $(0.001, 10)$\,m without median scaling or other alignment, and report $\delta_1$, the fraction of valid pixels with $\max(\hat{d}/d,\,d/\hat{d})<1.25$, averaged over images.

\subsection{Additional VOC backbones}\label{r85}
For the additional backbones of \cref{r9}, we use the final patch tokens of SigLIP2-B/16 and DeiT-III-B/16, the final-block output of ClearCLIP-B/16 after its visual projection, and the final-stage feature maps of Swin-B and ConvNeXt-B.
The same RwR checkpoint is applied without adaptation, and probes follow \cref{r84}.

\subsection{Open-vocabulary segmentation}\label{r86}
We follow RADSeg~\cite{radseg} with frozen C-RADIOv3-B and SigLIP2, upsampling the language-aligned features before classification; Bilinear instead interpolates class score maps.
We evaluate VOC, Cityscapes~\cite{cityscapes}, ADE20K, and KITTI~\cite{kitti} with whole-image inference and report mIoU at the original label resolution.

\subsection{Camouflaged and dichotomous image segmentation}
We use the camouflaged-object training and test splits of COD10K~\cite{fan2020cod}, fit a linear probe for binary foreground segmentation as in \cref{r84}, and report foreground IoU.
For DIS5K~\cite{qin2022dis}, probes are trained on DIS-TR and evaluated on DIS-VD.
Unlike \cref{r84}, each image is resized to a longer side of 896 and zero-padded to $896\times896$ without cropping, padded pixels are excluded from the loss, and probes are trained for 5 epochs.
We report foreground IoU averaged over images.

\subsection{Baselines and inference efficiency}\label{r87}
AnyUp, NAF, and PixelUp use released checkpoints, and PixelUp repr.\ is our retrained PixelUp.
\cref{r88} measures the upsampler alone, including RGB guidance but excluding the VFM and task head, with batch size 1, $28\times28$ LR values, and $448\times448$ outputs on RTX 3090 GPUs.

\begin{table}[!t]
\centering\fontsize{8.5}{10}\selectfont
\setlength{\tabcolsep}{4pt}
\captionsetup{position=top}
\caption{Inference cost of universal upsamplers.}
\label{r88}\label{r89}
\vspace{-5pt}
\begin{tabular*}{\linewidth}{@{\extracolsep{\fill}}lcc@{}}\toprule
Method & ms $\downarrow$ & FPS $\uparrow$\\\midrule
NAF & 77.60 & 12.89 \\
PixelUp & 58.87 & 16.99 \\
AnyUp & 152.23 & 6.57 \\
RwR & \textbf{51.98} & \textbf{19.24} \\
\bottomrule\end{tabular*}
\vspace{-5pt}
\end{table}

\runinheading{Comparison with larger inputs.}
An alternative way to obtain HR features is to run the VFM on an enlarged image.
Following NAF~\cite{naf}, \cref{r90} compares this with RwR on DINOv3-B.
The VFM processes $1792^2$ and $3584^2$ inputs to produce $112^2$ and $224^2$ features directly, whereas RwR upsamples the $28\times28$ features of a $448\times448$ input to the same resolutions.
For a fair comparison, the RwR time includes the VFM forward pass on the $448\times448$ input.
Both are measured on the same GPU as \cref{r88} in BF16, excluding input resizing and the task head, and averaged over 10 runs after warm-up.
Since the cost of the VFM grows rapidly with the input size, RwR is about $2.8\times$ and $24\times$ faster at $\times4$ and $\times8$, respectively.

\begin{table}[!t]
\centering\fontsize{8.5}{10}\selectfont
\setlength{\tabcolsep}{4pt}
\captionsetup{position=top}
\caption{Inference time (ms) to obtain HR DINOv3-B features. The VFM on enlarged inputs is compared with the VFM on $448\times448$ inputs followed by RwR; the latter includes the VFM forward pass.}
\label{r90}

\begin{tabular*}{\linewidth}{@{\extracolsep{\fill}}lcc@{}}\toprule
Output resolution & $\times4$ ($112^2$) & $\times8$ ($224^2$) \\
\midrule
VFM on enlarged input & 99.03 & 959.20 \\
VFM ($448^2$) + RwR & \textbf{35.84} & \textbf{40.34} \\
\bottomrule\end{tabular*}

\end{table}

\subsection{Table conventions}\label{r91}
\cref{r9} averages the eight unseen backbones.
Bold and underline mark the best and second-best results; for paired comparisons, bold marks the better one.
Gain bars and heatmap colors are scaled separately for each table and metric.

\section{Oracle Kernel Analysis}
\label{r92}\label{r93}
This section supports \cref{r61}.
As in training, the oracle is defined between VFM feature grids: HR features are extracted from $448\times448$ VOC validation images ($28\times28$ tokens for patch-16 VFMs) and LR features from their $224\times224$ downsampled versions ($14\times14$ tokens).
Oracle kernels are computed from DINOv3-L features aligned to the feature grid of each evaluated VFM, over the same $9\times9$ neighborhoods as RwR, and applied to that VFM's LR features.
The resized outputs are classified by the shared probe of each VFM; Bicubic resizes the LR features directly.
\cref{r4} reports mIoU averaged over the four VFMs.

\section{Supervision Analyses}
\label{r94}\label{r95}
This section supports \cref{r26,r43}.
Unless stated otherwise, all variants follow the training setting of RwR (\cref{r81}) and the evaluation of \cref{r9}.

\subsection{Ablation definitions}\label{r96}

\runinheading{Feature matching.}
Queries and keys are trained to match HR and LR features of the relation source, respectively, by minimizing their cosine distance.
This objective replaces $\mathcal{L}_{\mathrm{RwR}}$.
Feature matching uses the RwR architecture and is applied to the final queries and keys after RoPE. Thus, the supervised queries and keys are those used to construct the kernel.
At each location, the four heads are concatenated into a 256-dimensional vector and mapped to the 1{,}024 channels of DINOv3-L by a linear layer without bias, which is shared between queries and keys and used only for this loss.
In the 1,024-channel variant, the queries and keys are widened to the 1,024 channels of DINOv3-L and matched without the adapter, in the same space that forms the kernel. Here, we additionally provide experimental results with a configuration without multi-heads and RoPE, so that the queries and keys that form the aggregation kernel may exactly match the distillation target (DINOv3-L).
In all cases, the targets receive no gradient, and the query and key losses are averaged with equal weight.

\runinheading*{Objectives and target keys.}
Logit MSE matches centered, L2-normalized logits of each head, and the pre-RoPE variants apply the same objectives to queries and keys before positional encoding.
Pooled HR replaces the LR features in the target with average-pooled HR features. Overall, we find that the simplest choice performs best: supervising the kernel directly (post-RoPE, KL divergence on the kernel).

\subsection{Attention smoothing controls}
We apply two generic smoothing controls to PixelUp trained with $\mathcal{L}_{\mathrm{rec}}$: temperature scaling, which divides the attention logits by $T$, and a KL term toward the uniform kernel over $\mathcal{N}(i)$ weighted by $\lambda_U$.
Neither approaches RwR (\cref{r97}), so the gains of RwR are not reproduced by simple smoothing.

\begin{table}[!t]
\centering
\fontsize{8.5}{10}\selectfont
\setlength{\tabcolsep}{1.5pt}
\renewcommand{\arraystretch}{1.10}
\captionsetup{position=top}
\caption{Generic attention smoothing on PixelUp.
Neither temperature scaling ($T$) nor a KL term toward a uniform kernel ($\lambda_U$) approaches RwR.}
\label{r97}\label{r98}
\vspace{-5pt}
\begin{tabular*}{\columnwidth}{@{\extracolsep{\fill}}lccccc@{}}
\toprule
\multirow{2}{*}{Setting} & \multirow{2}{*}{$L_{\mathrm{rec}}$} & \multirow{2}{*}{$\lambda_{\rm U}$} & \multirow{2}{*}{$T$} & VOC & NYUv2 \\
 & & & & mIoU & $\delta_1$ \\
\midrule
RwR & - & 0 & 1 & 87.77 & 85.47 \\
\midrule
PixelUp official & $\checkmark$ & 0 & 1 & 86.63 & 83.88 \\
PixelUp repr. & $\checkmark$ & 0 & 1 & 86.81 & 84.04 \\
\midrule
Uniform KL & $\checkmark$ & 0.01 & 1 & 86.94 & 84.42 \\
Uniform KL & $\checkmark$ & 0.1 & 1 & 83.73 & 83.55 \\
Uniform KL & $\checkmark$ & 1 & 1 & 76.91 & 82.40 \\
\midrule
Temperature & $\checkmark$ & 0 & 0.5 & 86.78 & 84.01 \\
Temperature & $\checkmark$ & 0 & 2 & 86.83 & 84.10 \\
Temperature & $\checkmark$ & 0 & 4 & 86.87 & 84.13 \\
Temperature & $\checkmark$ & 0 & 10 & 86.84 & 84.22 \\
\bottomrule
\end{tabular*}
\vspace{-5pt}
\end{table}

\subsection{Upsamplers trained from scratch}
\cref{r99} trains two architectures with $\mathcal{L}_{\mathrm{rec}}$ or $\mathcal{L}_{\mathrm{RwR}}$ with all parameters randomly initialized, including PixelUp's pretrained semantic backbone.
For NAF, whose original guidance encoder is too shallow to encode semantics, we replace it with a U-Net encoder built from ConvNeXt blocks where the compute is matched so that it is comparable to PixelUp.
$\mathcal{L}_{\mathrm{RwR}}$ outperforms $\mathcal{L}_{\mathrm{rec}}$ for both architectures and budgets.

\begin{table}[!t]
\centering\fontsize{7.5}{9}\selectfont\setlength{\tabcolsep}{1pt}
\renewcommand{\arraystretch}{1.12}
\captionsetup{position=top}
\caption{Upsamplers trained from scratch, with the main models for reference (bottom). Scratch rows train all parameters from random initialization. Bold marks the better objective within each pair.}
\label{r99}
\vspace{-5pt}
\begin{tabular*}{\linewidth}{@{\extracolsep{\fill}}lclcc@{}}\toprule
Backbone & Iter. & \tableheadleft{Train\\objective} & \tablehead{VOC avg.\\mIoU} & \tablehead{NYUv2 avg.\\$\delta_1$}\\\midrule
NAF-UNext16 (scratch) & 50K & $\mathcal{L}_{\mathrm{rec}}$ & 86.24 & 84.05\\
NAF-UNext16 (scratch) & 50K & $\mathcal{L}_{\mathrm{RwR}}$ & \textbf{86.89} & \textbf{85.28}\\
NAF-UNext16 (scratch) & 100K & $\mathcal{L}_{\mathrm{rec}}$ & 86.40 & 84.13\\
NAF-UNext16 (scratch) & 100K & $\mathcal{L}_{\mathrm{RwR}}$ & \textbf{87.07} & \textbf{85.35}\\
\midrule
PixelUp (scratch) & 50K & $\mathcal{L}_{\mathrm{rec}}$ & 86.53 & 84.10\\
PixelUp (scratch) & 50K & $\mathcal{L}_{\mathrm{RwR}}$ & \textbf{87.09} & \textbf{85.35}\\
PixelUp (scratch) & 100K & $\mathcal{L}_{\mathrm{rec}}$ & 86.62 & 84.05\\
PixelUp (scratch) & 100K & $\mathcal{L}_{\mathrm{RwR}}$ & \textbf{87.21} & \textbf{85.36}\\
\midrule
PixelUp & -- & $\mathcal{L}_{\mathrm{rec}}$ & 86.63 & 83.88\\
PixelUp & 50K & $\mathcal{L}_{\mathrm{RwR}}$ & 87.71 & 85.40\\
RwR & 50K & $\mathcal{L}_{\mathrm{RwR}}$ & \textbf{87.77} & \textbf{85.47}\\
\bottomrule\end{tabular*}
\vspace{-5pt}
\end{table}

\subsection{Kernel matching and reconstruction error}
\label{r100}
Let $A_i$ and $P_i$ be probability distributions over the same LR candidate set $\mathcal{N}(i)$.
For any fixed values $V$, let $\hat{F}_i=\sum_{j\in\mathcal{N}(i)} A_{ij}V_j$ be the output of the predicted kernel, and $\bar{F}_i=\sum_{j\in\mathcal{N}(i)} P_{ij}V_j$ that of the oracle kernel.
Writing $M_i=\max_{j\in\mathcal{N}(i)}\|V_j\|_2$, the triangle inequality and Pinsker's inequality (with the natural logarithm) give
\begin{equation}
\|\hat{F}_i-\bar{F}_i\|_2
\le M_i\|A_i-P_i\|_1
\le M_i\sqrt{2\,\mathrm{KL}(P_i \,\|\, A_i)}.
\end{equation}
Thus, kernel matching controls how far the output deviates from that of the oracle kernel for the values of any VFM, with the bound scaled by the norms of the values.

For $V=F^{\mathrm{LR}}$ and the corresponding HR features $F^{\mathrm{HR}}$ of the same VFM, the triangle inequality further gives
\begin{equation}
\|\hat{F}_i-F^{\mathrm{HR}}_i\|_2
\le M_i\sqrt{2\,\mathrm{KL}(P_i \,\|\, A_i)}
+ \|\bar{F}_i-F^{\mathrm{HR}}_i\|_2.
\end{equation}
The first term is controlled by the row-wise KL divergence minimized during RwR training, whereas the second is the reconstruction error of the oracle kernel itself and does not depend on the predictor.

This bound does not imply that the oracle kernel minimizes reconstruction error; rather, it bounds the additional error due to imperfect kernel prediction.
Together with the strong downstream performance of oracle aggregation (\cref{r4}), it provides a rationale for recovering useful HR features through kernel supervision alone, without requiring the lowest reconstruction error (\cref{r39}(a)).

\subsection{Adding reconstruction to kernel supervision}
Reconstruction-augmented variants add $\mathcal{L}_{\mathrm{rec}}$ with coefficients $(\lambda_{\mathrm{rec}},\lambda_{\mathrm{RwR}})=(1,0.1)$.
The two RwR variants differ by less than 0.1 points across tasks (\cref{r101,r103}), since a matched kernel already determines the output (\cref{r100}).
Sweeping the two coefficients gives the same conclusion (\cref{r106}).
For simplicity and to isolate the effect of $\mathcal{L}_{\mathrm{RwR}}$, all experiments use RwR without reconstruction unless stated otherwise.

\begin{table}[!t]
\centering\fontsize{8}{9}\selectfont\setlength{\tabcolsep}{3pt}
\captionsetup{position=top}
\caption{Adding $\mathcal{L}_{\mathrm{rec}}$ to RwR on VOC and NYUv2.
Accuracy is essentially unchanged.}
\label{r101}\label{r102}
\vspace{-5pt}
\begin{tabular}{lccccc}
\toprule
Method & \tablehead{DINO\\v3-B} & \tablehead{DINO\\v2r-B} & Franca-B & RADIO & \tablehead{Unseen\\Avg.} \\
\midrule
\multicolumn{6}{l}{\textit{VOC mIoU (\%)}} \\
RwR & 88.80 & 88.09 & 85.61 & 88.60 & 87.43 \\
RwR + $\mathcal{L}_{\mathrm{rec}}$ & \textbf{88.86} & \textbf{88.11} & \textbf{85.63} & \textbf{88.61} & \textbf{87.45} \\
\midrule
\multicolumn{6}{l}{\textit{NYUv2 $\delta_1$ (\%)}} \\
RwR & \textbf{87.41} & \textbf{85.71} & \textbf{82.67} & \textbf{86.09} & \textbf{84.82} \\
RwR + $\mathcal{L}_{\mathrm{rec}}$ & 87.39 & 85.64 & 82.63 & 86.06 & 84.78 \\
\bottomrule
\end{tabular}
\vspace{-5pt}
\end{table}
\begin{table}[!t]
\centering\fontsize{8}{9}\selectfont\setlength{\tabcolsep}{3pt}
\captionsetup{position=top}
\caption{Adding $\mathcal{L}_{\mathrm{rec}}$ to RwR on open-vocabulary segmentation with RADSeg (mIoU).}
\label{r103}\label{r104}
\vspace{-5pt}
\begin{tabular}{lccccc}
\toprule
Method & VOC & City & ADE & KITTI & Avg. \\
\midrule
RwR & \textbf{91.54} & 44.18 & \textbf{31.71} & \textbf{50.40} & \textbf{54.46} \\
RwR + $\mathcal{L}_{\mathrm{rec}}$ & 91.52 & \textbf{44.19} & 31.68 & 50.31 & 54.42 \\
\bottomrule
\end{tabular}
\vspace{-5pt}
\end{table}

\begin{table}[!t]
\centering
\fontsize{8}{9}\selectfont
\setlength{\tabcolsep}{7pt}
\captionsetup{position=top}
\caption{Reconstruction ($\lambda_{\mathrm{rec}}$) and RwR ($\lambda_{\mathrm{RwR}}$) loss coefficients. Accuracy is nearly unchanged across settings.}
\label{r105}\label{r106}
\vspace{-5pt}
\begin{tabular}{cccc}
\toprule
$\lambda_{\mathrm{rec}}$ & $\lambda_{\mathrm{RwR}}$ & VOC mIoU $\uparrow$ & NYUv2 $\delta_1$ $\uparrow$ \\
\midrule
1 & 0.1 & 87.80 & 85.43 \\
0.5 & 0.5 & 87.77 & 85.46 \\
0.1 & 1 & 87.78 & 85.47 \\
1 & 1 & 87.78 & 85.46 \\
0 & 1 & 87.77 & 85.47 \\
\bottomrule
\end{tabular}
\vspace{-5pt}
\end{table}

\subsection{Relation and reconstruction sources}\label{r107}
\cref{r108,r110} vary the relation source among DINOv3-L, -B, and -S and, for RwR + $\mathcal{L}_{\mathrm{rec}}$, the reconstruction VFM.
Even the smallest source, DINOv3-S, clearly outperforms PixelUp, which reconstructs DINOv3-L features (87.42 vs.\ 86.63 mIoU on VOC and 85.67 vs.\ 83.88 $\delta_1$ on NYUv2).
Moreover, segmentation accuracy increases with the size of the relation source, suggesting that stronger VFMs may provide even better relation targets.
With the DINOv3-L relation source fixed, the size of the reconstruction VFM barely matters (\cref{r112}). Overall, we find that learning the relation matters more than learning to simply reconstruct, a key contribution of this work.

\begin{table}[!t]

\centering\fontsize{9}{10}\selectfont
\setlength{\tabcolsep}{2pt}\renewcommand{\arraystretch}{1.25}
\captionsetup{position=top}
\caption{Relation sources (rows) and, for RwR + $\mathcal{L}_{\mathrm{rec}}$, reconstruction VFMs (columns) on VOC (mIoU).
All relation sources yield similar accuracy, each significantly above PixelUp (86.63 mIoU).}
\label{r108}\label{r109}
\vspace{-5pt}
\begin{tabular*}{\columnwidth}{@{\extracolsep{\fill}}l*{4}{c}@{}}
\toprule
\multirow{3}{*}{\tableheadleft{Relation\\source}} & \multirow{3}{*}{RwR} & \multicolumn{3}{c}{RwR + $\mathcal{L}_{\mathrm{rec}}$} \\
 & & \multicolumn{3}{c}{reconstruction VFM} \\
\cmidrule(lr){3-5}
 & & DINOv3-L & DINOv3-B & DINOv3-S \\
\midrule
DINOv3-L & 87.77 & 87.80 & 87.80 & 87.80 \\
DINOv3-B & 87.63 & 87.73 & 87.75 & 87.73 \\
DINOv3-S & 87.42 & 87.60 & 87.64 & 87.60 \\
\bottomrule\end{tabular*}
\vspace{-5pt}
\end{table}
\begin{table}[!t]

\centering\fontsize{9}{10}\selectfont
\setlength{\tabcolsep}{2pt}\renewcommand{\arraystretch}{1.25}
\captionsetup{position=top}
\caption{Relation sources (rows) and, for RwR + $\mathcal{L}_{\mathrm{rec}}$, reconstruction VFMs (columns) on NYUv2 ($\delta_1$).
Smaller relation sources give slightly higher depth accuracy. We note that all cases significantly outperform PixelUp (83.88 $\delta_1$).}
\label{r110}\label{r111}
\vspace{-5pt}
\begin{tabular*}{\columnwidth}{@{\extracolsep{\fill}}l*{4}{c}@{}}
\toprule
\multirow{3}{*}{\tableheadleft{Relation\\source}} & \multirow{3}{*}{RwR} & \multicolumn{3}{c}{RwR + $\mathcal{L}_{\mathrm{rec}}$} \\
 & & \multicolumn{3}{c}{reconstruction VFM} \\
\cmidrule(lr){3-5}
 & & DINOv3-L & DINOv3-B & DINOv3-S \\
\midrule
DINOv3-L & 85.47 & 85.43 & 85.42 & 85.43 \\
DINOv3-B & 85.64 & 85.63 & 85.62 & 85.63 \\
DINOv3-S & 85.67 & 85.65 & 85.66 & 85.66 \\
\bottomrule\end{tabular*}
\vspace{-5pt}
\end{table}
\begin{table}[!t]
\centering
\fontsize{8}{9}\selectfont
\setlength{\tabcolsep}{2pt}
\captionsetup{position=top}
\caption{Reconstruction VFM size for RwR + $\mathcal{L}_{\mathrm{rec}}$ with the DINOv3-L relation source.
The reconstruction VFM size barely affects accuracy.
RwR has no reconstruction source.}
\label{r112}\label{r113}
\vspace{-5pt}
\begin{tabular*}{\columnwidth}{@{\extracolsep{\fill}}lcccccc@{}}
\toprule
 & \multicolumn{3}{c}{VOC mIoU (\%)} & \multicolumn{3}{c}{NYUv2 $\delta_1$ (\%)} \\
\cmidrule(lr){2-4}\cmidrule(lr){5-7}
Eval. VFM & \tablehead{None\\(RwR)} & \tablehead{DINO\\v3-L} & \tablehead{DINO\\v3-S} & \tablehead{None\\(RwR)} & \tablehead{DINO\\v3-L} & \tablehead{DINO\\v3-S} \\
\midrule
DINOv2-reg & 88.0930 & 88.1122 & 88.0945 & 85.7103 & 85.6423 & 85.6361 \\
DINOv3-B & 88.7956 & 88.8632 & 88.8672 & 87.4123 & 87.3904 & 87.4302 \\
Franca & 85.6070 & 85.6291 & 85.6285 & 82.6681 & 82.6333 & 82.5553 \\
RADIO & 88.6012 & 88.6073 & 88.6004 & 86.0901 & 86.0568 & 86.0806 \\
\midrule
Mean & 87.7742 & 87.8030 & 87.7976 & 85.4702 & 85.4307 & 85.4255 \\
\bottomrule
\end{tabular*}
\vspace{-5pt}
\end{table}

\subsection{RwR training temperature}
\label{r114}
\begin{figure}[!t]
\centering
\includegraphics[width=\columnwidth]{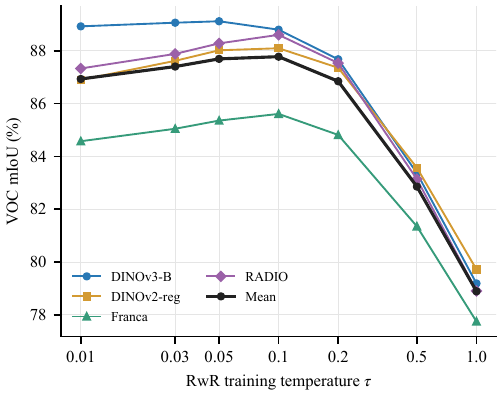}
\vspace{-5pt}
\caption{RwR training temperature $\tau$ (VOC mIoU). The default $\tau=0.1$ was set before this sweep, which uses only these four VFMs. Every tested $\tau$ in $[0.01, 0.2]$ outperforms PixelUp on average.}\vspace{-5pt}
\label{r115}
\label{r116}
\end{figure}

We initially set $\tau=0.1$. We later sweep $\tau$ only on the four VFMs of \cref{r115}, with all else as in \cref{r9}; the image--text and supervised VFMs are not used in this sweep. No tested value clearly improves on $\tau=0.1$, so we keep it. Every tested $\tau$ in $[0.01, 0.2]$ outperforms PixelUp on average over the four VFMs.

\subsection{PixelUp with RwR on additional VFMs}
\cref{r79} compares PixelUp trained with $\mathcal{L}_{\mathrm{rec}}$ and with $\mathcal{L}_{\mathrm{RwR}}$ on the image--text and supervised VFMs of \cref{r9}, under the same setting.
As in \cref{r9}, relation supervision yields gains on most VFMs, confirming that the benefit of RwR does not depend on our architecture.
Compared with our simplified architecture (\cref{r9}), PixelUp + RwR performs within 0.2 points on most VFMs.
However, it is more accurate on some supervised vision-only models, Swin-B and ConvNeXt-B, so the simplification involves a trade-off there.
In contrast, on recent state-of-the-art self-supervised and distilled VFMs, our architecture is both slightly more accurate (\cref{r29}) and faster (\cref{r88}). Thus, we find our simplified version better in practical use cases.

\begin{table}[!t]
\centering
\fontsize{7}{8.5}\selectfont
\setlength{\tabcolsep}{0pt}\renewcommand{\arraystretch}{1.15}
\newcommand{\pixelVocGain}[3]{\makebox[5mm][l]{\textcolor{#1}{\raisebox{0.45ex}{\rule{#2mm}{1mm}}}}\hspace{1pt}\makebox[22pt][c]{#3}}
\captionsetup{position=top}
\caption{PixelUp trained with $\mathcal{L}_{\mathrm{rec}}$ (repr.) and with $\mathcal{L}_{\mathrm{RwR}}$ on the image--text and supervised VFMs of \cref{r9} (VOC mIoU). Relation supervision improves every VFM.}
\label{r79}\label{r80}
\vspace{-5pt}
\begin{tabular*}{\columnwidth}{@{\extracolsep{\fill}}l*{7}{c}@{}}
\toprule
 & \multicolumn{7}{c}{Unseen} \\
\cmidrule(lr){2-8}
 & \multicolumn{2}{c}{Image-Text} & \multicolumn{3}{c}{Supervised} & & \\
\cmidrule(lr){2-3}\cmidrule(lr){4-6}
Method & \tablehead{SigLIP2\\B/16} & \tablehead{ClearCLIP\\B/16} & \tablehead{DeiT-III\\B/16} & \tablehead{Swin\\B} & \tablehead{ConvNeXt\\B} & \tablehead{Uns.\\Avg.} & \tablehead{Unseen\\Gain} \\
\midrule
Bilinear & 71.70 & 69.36 & 69.75 & 57.56 & 55.19 & 64.71 & \pixelVocGain{gray}{0}{0.00} \\
PixelUp repr. & 77.71 & 73.79 & 73.56 & 64.98 & 62.49 & 70.51 & \pixelVocGain{gray}{2.328}{+5.79} \\
PixelUp + RwR & \textbf{83.64} & \textbf{77.23} & \textbf{77.45} & \textbf{74.53} & \textbf{72.93} & \textbf{77.16} & \pixelVocGain{frameblue}{5}{\textbf{+12.44}} \\
\bottomrule
\end{tabular*}
\vspace{-5pt}
\end{table}

\subsection{Adding the LoftUp affinity loss}
To test the effect of LoftUp's affinity loss~\cite{loftup}, computed among features at the same resolution (\cref{r68}), we fine-tune PixelUp repr.\ and RwR for 5K additional steps with this loss added.
Under this fine-tuning setting, it does not improve either model and slightly lowers accuracy (\cref{r77}).

\begin{table}[!t]
\centering
\fontsize{8}{9.5}\selectfont
\setlength{\tabcolsep}{1pt}\renewcommand{\arraystretch}{1.12}
\captionsetup{position=top}
\caption{Adding the LoftUp affinity loss for 5K additional steps (VOC mIoU). Under this fine-tuning setting, it does not improve either model.}
\label{r77}\label{r78}
\vspace{-5pt}
\begin{tabular*}{\columnwidth}{@{\extracolsep{\fill}}lccccc@{}}
\toprule
Method & \tablehead{DINO\\v3-B} & \tablehead{DINO\\v2r-B} & \tablehead{Franca\\B} & RADIO & Avg. \\
\midrule
PixelUp repr. & \textbf{88.77} & \textbf{86.64} & \textbf{84.52} & \textbf{87.29} & \textbf{86.81} \\
PixelUp repr. + LoftUp & 88.56 & 85.03 & 83.59 & 86.23 & 85.85 \\
\midrule
RwR & 88.80 & \textbf{88.09} & \textbf{85.61} & \textbf{88.60} & \textbf{87.77} \\
RwR + LoftUp & \textbf{88.98} & 87.47 & 85.15 & 88.01 & 87.40 \\
\bottomrule
\end{tabular*}
\vspace{-5pt}
\end{table}

\section{Relation Diagnostics}
\label{r117}\label{r118}

This section supports \cref{r34,r43,r46}.

\subsection{Relation alignment}
\label{r119}
Relation alignment is computed on 250 ImageNet validation images with $448\times448$ LR and $896\times896$ HR inputs.
For each query, we compute the Pearson correlation between the learned query--key relations and the HR--LR cosine relations of an evaluation VFM, and average it over queries, images, and the VFMs of \cref{r9}.
The learned relation of a query is the cosine similarity between its post-RoPE query and the post-RoPE keys of its candidates.
Relation alignment therefore measures the structure of a relation (i.e., which candidates each query favors). Factors on how sharply the kernel concentrates on them (i.e., softmax temperature) are intentionally removed in this analysis; kernel sharpness is examined separately through temperature (\cref{r4,r97}).

\subsection{Alignment, reconstruction error, and accuracy}\label{r120}
\cref{r39}(a--b) includes the released baselines, RwR, RwR + $\mathcal{L}_{\mathrm{rec}}$, and the scratch models of \cref{r99} at 50K and 100K iterations.
Reconstruction error is the MSE between each model's output, sampled to the HR feature grid, and the VFM features of the HR image, on the images of \cref{r119}; accuracy uses the fitted VOC probes.
Reconstruction MSE correlates with accuracy weakly as in \cref{r39}(a), while relation alignment shows substantially stronger correlation as in \cref{r39}(b).
Moreover, the trend of \cref{r39}(b) does not stem only from the differences between clusters.
Within individual clusters, they remain strongly correlated; both the models trained with $\mathcal{L}_{\mathrm{RwR}}$ ($r_P=0.92$) and within those trained only with $\mathcal{L}_{\mathrm{rec}}$ ($r_P=0.91$), and subtracting the mean of each cluster still leaves $r_P=0.88$.
The third cluster contains only AnyUp and AnyUp-Multi, so its within-cluster correlation is not computed.
Keeping only one checkpoint from each 50K/100K pair gives $r_P=0.975$--$0.977$ over all choices.

\subsection{Kernel and feature visualization}
\cref{r74,r73} show additional DINOv2-reg-B feature PCA examples on COD10K, and \cref{r71,r72} follow the format of \cref{r1}.
PCA uses the basis of the LR feature, and color normalization per image, shared across methods, and kernel panels show the aggregation weights at the marked queries.

\subsection{Boundary-region evaluation}\label{r121}
VOC bands are pixels within 4 pixels of a ground-truth label transition, excluding void pixels.
NYUv2 bands are pixels within 4 pixels of a depth discontinuity whose relative jump exceeds 10\%.
The fitted probes of \cref{r9,r19} are reused without refitting.

\begin{figure*}[!t]
\centering
\includegraphics[width=\textwidth]{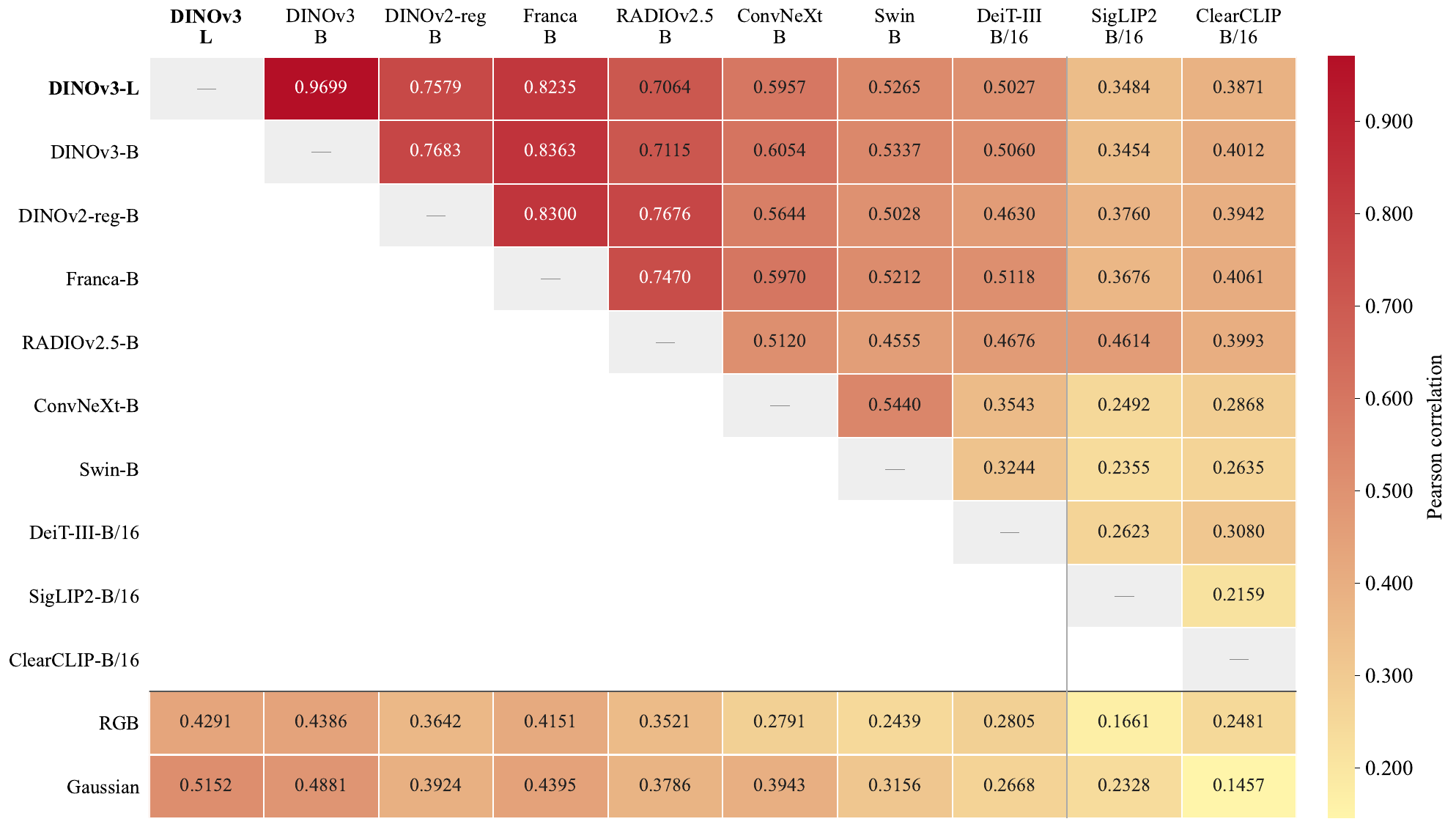}
\vspace{-8pt}
\caption{Agreement (Pearson $r$) between the HR--LR relations of DINOv3-L, the relation source, and all VFMs in \cref{r9}, together with RGB similarity and a spatial Gaussian. Agreement with DINOv3-L is high for DINO-style VFMs but much lower for image--text and supervised VFMs, on which RwR nonetheless yields clear gains.}
\label{r122}
\vspace{-8pt}
\end{figure*}

\subsection{Kernel distance and color analysis}
\label{r123}
\cref{r37} analyzes the inference kernels of DINOv2-reg-B on VOC validation images.
Each candidate is assigned to a distance bin, $[0,2)$, $[2,4)$, $[4,6)$, or $[6,8)$, by its Euclidean distance from the query in LR cells.
The attention mass and purity gain are computed without perturbation.
For color noise, we replace the RGB guidance $I$ with $(1-\alpha)I+\alpha U$, where $U$ is drawn from $\mathrm{Uniform}(0,1)$ independently for each pixel and channel, with $\alpha\in\{0,0.25,0.5\}$ and 10 noise seeds; within a seed, the same $U$ is shared across $\alpha$, and the VFM values are kept fixed.
For color attenuation, we convert $I$ to grayscale $g$ with weights $(0.299, 0.587, 0.114)$, reduce its contrast to 25\% around the image mean $\bar{g}$, and replace $I$ with $(1-\alpha)I+\alpha\big(\bar{g}+0.25(g-\bar{g})\big)$, with $\alpha\in\{0,0.25,0.5,0.75,1\}$.
That is, $\alpha=1$ gives a low-contrast grayscale image, and intermediate $\alpha$ reduce color and contrast together; this perturbation is deterministic.
For each query $i$, bin $b$, and noise seed (for color noise), the relative variation is
\begin{equation*}
100\sqrt{\frac{\sum_{j\in b}\mathrm{Var}_{\alpha}(A_{ij})}{\sum_{j\in b}\big(\mathrm{Mean}_{\alpha}A_{ij}\big)^{2}}},
\end{equation*}
where $\mathrm{Var}_{\alpha}$ is the population variance over $\alpha$.
The values are averaged over seeds and queries within each image, and then over images with equal weight.

\begin{figure*}[!t]
\centering
\includegraphics[width=\textwidth]{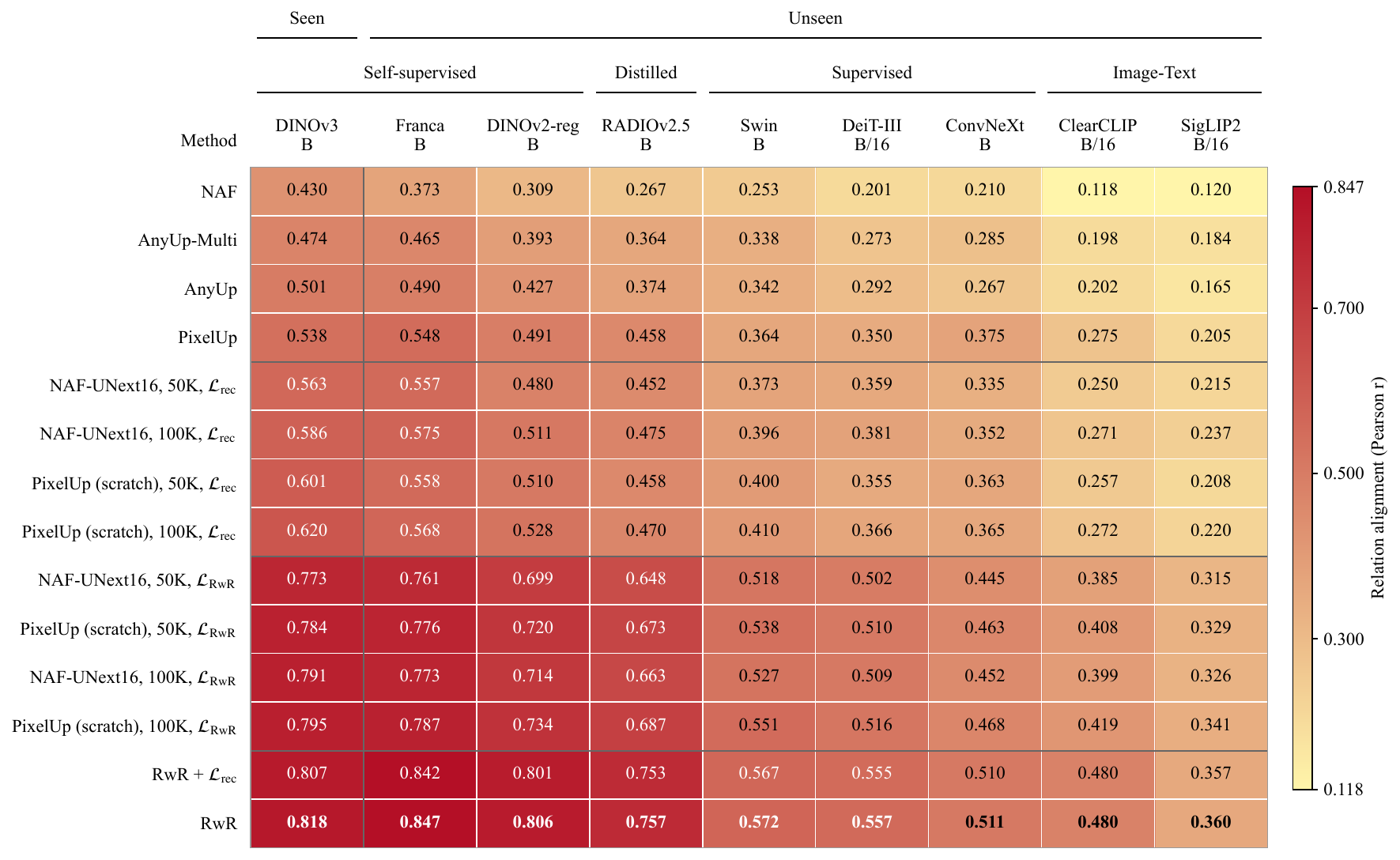}
\vspace{-5pt}
\caption{Per-VFM alignment of post-RoPE query--key relations (Pearson $r$) for the upsamplers in \cref{r39} and the VFMs in \cref{r9}. RwR aligns best with every VFM.}\vspace{-5pt}\label{r124}\label{r125}\label{r126}
\label{r127}

\end{figure*}

\section{Transfer Analyses}
\label{r128}\label{r129}
This section supports \cref{r46,r48}.

\subsection{Relation agreement across VFMs}
\label{r130}
\cref{r122} measures how much the HR--LR relations of two VFMs agree.
It is computed as the relation alignment of \cref{r119}, with the learned relation replaced by the HR--LR cosine relation of another VFM, by RGB similarity, or by a spatial Gaussian over the same candidates.
DINOv3-L agrees with DINOv3-B from the same family at $r=0.97$, and with DINOv2-reg-B, Franca-B, and RADIOv2.5-B at $r=0.71$--$0.82$.
In contrast, its agreement with image--text and supervised VFMs is much lower, at $r=0.35$--$0.60$.
Their patch-level relations tend to be spatially noisy, which has motivated refining CLIP features with the correlations of self-supervised VFMs~\cite{lan2024proxyclip,wysoczanska2024clipdinoiser}.
Nevertheless, RwR still yields clear gains on these VFMs (\cref{r47}).

\subsection{Cross-VFM alignment}

\cref{r39}(c) plots the alignment $a_{m,v}$ of each upsampler $m$ with a VFM $v$, DINOv3-B or Franca-B, against its mean alignment with the remaining VFMs of \cref{r9}.
Excluding $v$ from this mean keeps the two axes independent.
\cref{r124} lists the per-VFM alignment.

\begin{table*}[!t]
\begin{minipage}{\textwidth}
\section{Robustness}
\label{r131}\label{r132}\label{r133}

\runinheading*{Training data.}
\cref{r134,r137} train RwR and PixelUp on ImageNet instead of SA-1B/COCO, each with its default training resolutions.
RwR stays close to its default-data accuracy and outperforms PixelUp.

\par\vspace{6pt}\begingroup
\centering
\begin{minipage}[t]{0.49\textwidth}
\centering
\setlength{\tabcolsep}{1pt}
\renewcommand{\arraystretch}{1.1}
\fontsize{8}{9}\selectfont
\captionsetup{position=top}
\caption{Training on ImageNet instead of SA-1B/COCO (VOC mIoU).
RwR is insensitive to the training data.
$^\dagger$PixelUp reproduced on ImageNet.}
\label{r134}\label{r135}\label{r136}
\vspace{-5pt}
\begin{tabular*}{\linewidth}{@{\extracolsep{\fill}}llccccc@{}}
\toprule
\multirow{2}{*}{Method} & \multirow{2}{*}{Train Data} & \multicolumn{2}{c}{DINO} & Franca & RADIO & \multirow{2}{*}{Avg.} \\
\cmidrule(lr){3-4}\cmidrule(lr){5-5}\cmidrule(lr){6-6}
 & & v2r-b & v3-b & b & v2.5-b & \\
\midrule
PixelUp & SA1B+COCO & 86.37 & 88.72 & 84.35 & 87.08 & 86.63 \\
RwR & SA1B+COCO & 88.09 & 88.80 & 85.61 & 88.60 & 87.77 \\
RwR + $\mathcal{L}_{\mathrm{rec}}$ & SA1B+COCO & \textbf{88.11} & \textbf{88.86} & \textbf{85.63} & \textbf{88.61} & \textbf{87.80} \\
\midrule
PixelUp$^\dagger$ & ImageNet & 85.99 & 88.69 & 84.14 & 86.86 & 86.42 \\
RwR & ImageNet & 88.05 & 88.73 & 85.57 & 88.53 & 87.72 \\
RwR + $\mathcal{L}_{\mathrm{rec}}$ & ImageNet & \textbf{88.07} & \textbf{88.81} & \textbf{85.59} & \textbf{88.53} & \textbf{87.75} \\
\bottomrule
\end{tabular*}
\vspace{-5pt}
\end{minipage}\hfill
\begin{minipage}[t]{0.49\textwidth}
\centering
\setlength{\tabcolsep}{1pt}
\renewcommand{\arraystretch}{1.1}
\fontsize{8}{9}\selectfont
\captionsetup{position=top}
\caption{Training on ImageNet instead of SA-1B/COCO (NYUv2 $\delta_1$).
$^\dagger$PixelUp reproduced on ImageNet.}
\label{r137}\label{r138}\label{r139}
\vspace{-5pt}
\begin{tabular*}{\linewidth}{@{\extracolsep{\fill}}llccccc@{}}
\toprule
\multirow{2}{*}{Method} & \multirow{2}{*}{Train Data} & \multicolumn{2}{c}{DINO} & Franca & RADIO & \multirow{2}{*}{Avg.} \\
\cmidrule(lr){3-4}\cmidrule(lr){5-5}\cmidrule(lr){6-6}
 & & v2r-b & v3-b & b & v2.5-b & \\
\midrule
PixelUp & SA1B+COCO & 83.04 & 86.73 & 80.80 & 84.96 & 83.88 \\
RwR & SA1B+COCO & \textbf{85.71} & \textbf{87.41} & \textbf{82.67} & \textbf{86.09} & \textbf{85.47} \\
RwR + $\mathcal{L}_{\mathrm{rec}}$ & SA1B+COCO & 85.64 & 87.39 & 82.63 & 86.06 & 85.43 \\
\midrule
PixelUp$^\dagger$ & ImageNet & 82.57 & 86.58 & 80.48 & 84.68 & 83.58 \\
RwR & ImageNet & \textbf{85.73} & \textbf{87.42} & \textbf{82.67} & \textbf{86.15} & \textbf{85.49} \\
RwR + $\mathcal{L}_{\mathrm{rec}}$ & ImageNet & 85.71 & 87.41 & 82.59 & 86.08 & 85.45 \\
\bottomrule
\end{tabular*}
\vspace{-5pt}
\end{minipage}
\par\endgroup\vspace{10pt}

\runinheading*{Training variability.}
\cref{r140} reports the mean and standard deviation over three upsampler training runs with different seeds, with the probe seed fixed; the standard deviations are far smaller than the differences between methods.

\par\vspace{6pt}\begingroup
\centering
\fontsize{9}{10.5}\selectfont
\setlength{\tabcolsep}{5pt}
\renewcommand{\arraystretch}{1.15}
\captionsetup{position=top}
\caption{Variability across three upsampler training runs with different seeds; the probe seed is fixed.
Standard deviations are far smaller than the differences between methods.
$^\dagger$Reproduced PixelUp.}
\label{r140}\label{r141}\label{r142}
\vspace{-5pt}
\begin{tabular*}{\textwidth}{@{\extracolsep{\fill}}lcccc@{}}
\toprule
Method & Run & VOC mIoU (\%) $\uparrow$ & NYUv2 RMSE $\downarrow$ & NYUv2 $\delta_1$ (\%) $\uparrow$ \\
\midrule
\multirow{4}{*}{PixelUp$^\dagger$} & 1 & 86.807 & 0.47716 & 84.039 \\
 & 2 & 86.797 & 0.47714 & 84.026 \\
 & 3 & 86.786 & 0.47729 & 84.031 \\
 & Mean $\pm$ Std. & 86.797 $\pm$ 0.010 & 0.47720 $\pm$ 0.00008 & 84.032 $\pm$ 0.007 \\
\midrule
\multirow{4}{*}{RwR} & 1 & 87.774 & 0.45836 & 85.470 \\
 & 2 & 87.771 & 0.45833 & 85.476 \\
 & 3 & 87.773 & 0.45860 & 85.442 \\
 & Mean $\pm$ Std. & $87.773\pm0.002$ & $0.45843\pm0.00015$ & $85.463\pm0.018$ \\
\midrule
\multirow{4}{*}{RwR + $\mathcal{L}_{\mathrm{rec}}$} & 1 & 87.803 & 0.45898 & 85.431 \\
 & 2 & 87.806 & 0.45899 & 85.420 \\
 & 3 & 87.796 & 0.45893 & 85.428 \\
 & Mean $\pm$ Std. & $87.802\pm0.005$ & $0.45896\pm0.00003$ & $85.426\pm0.005$ \\
\bottomrule
\end{tabular*}
\vspace{-5pt}
\par\endgroup\vspace{10pt}

\end{minipage}
\end{table*}

\clearpage
\newlength{\pcapanelwidth}
\setlength{\pcapanelwidth}{\dimexpr(\textwidth-12pt)/6\relax}
\begin{figure*}[p]
\centering
\begingroup
\setlength{\tabcolsep}{0pt}
\renewcommand{\arraystretch}{0}
\small
\begin{tabular}{@{}c@{\hspace{2pt}}c@{\hspace{2pt}}c@{\hspace{2pt}}c@{\hspace{2pt}}c@{\hspace{2pt}}c@{}}
\multicolumn{1}{c}{RGB} & \multicolumn{1}{c}{Raw Feature} & \multicolumn{1}{c}{\textcolor{frameblue}{\textbf{RwR (Ours)}}} & \multicolumn{1}{c}{PixelUp~\cite{pixelup}} & \multicolumn{1}{c}{NAF~\cite{naf}} & \multicolumn{1}{c}{AnyUp~\cite{anyup}} \\[8pt]
\includegraphics[width=\pcapanelwidth]{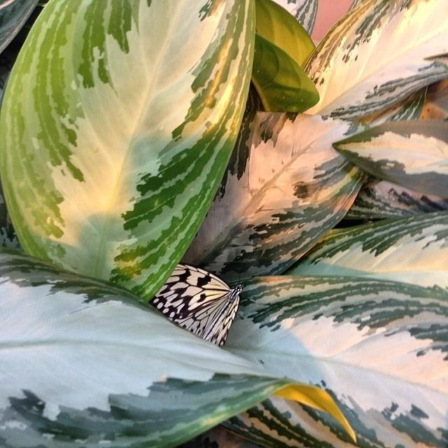} & \includegraphics[width=\pcapanelwidth]{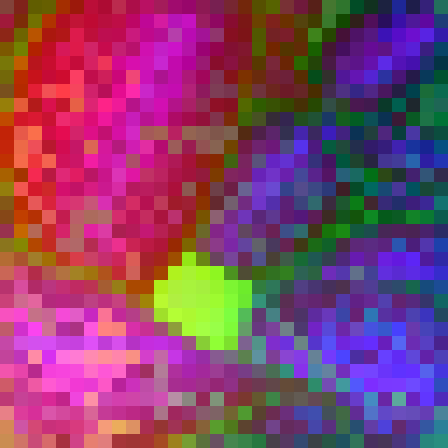} & \includegraphics[width=\pcapanelwidth]{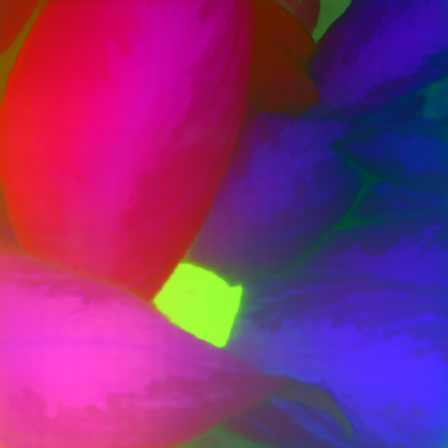} & \includegraphics[width=\pcapanelwidth]{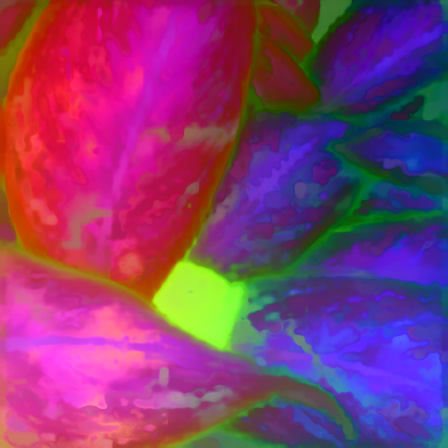} & \includegraphics[width=\pcapanelwidth]{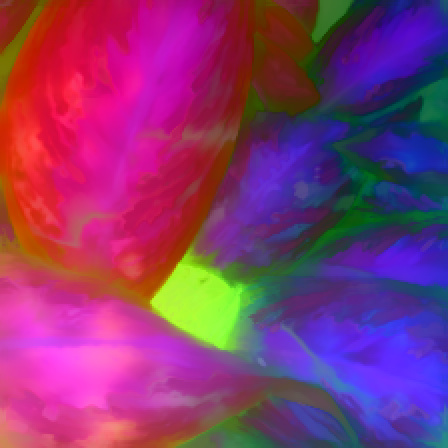} & \includegraphics[width=\pcapanelwidth]{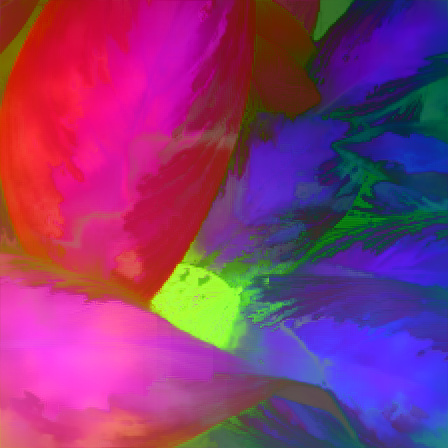} \\[3pt]
\includegraphics[width=\pcapanelwidth]{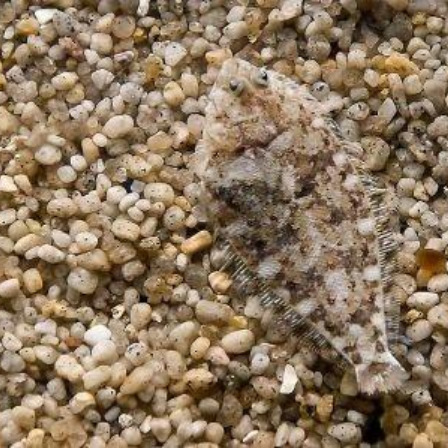} & \includegraphics[width=\pcapanelwidth]{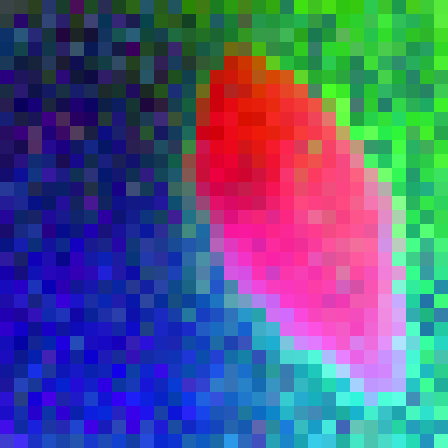} & \includegraphics[width=\pcapanelwidth]{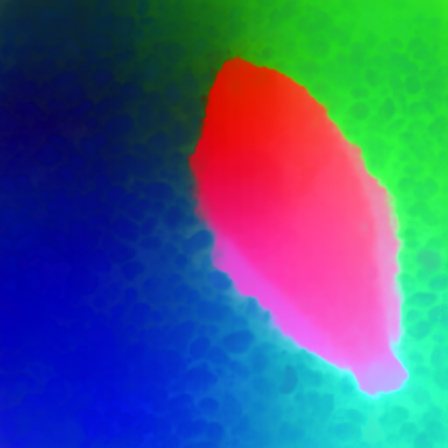} & \includegraphics[width=\pcapanelwidth]{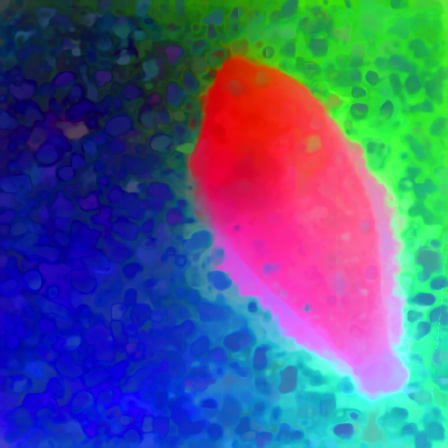} & \includegraphics[width=\pcapanelwidth]{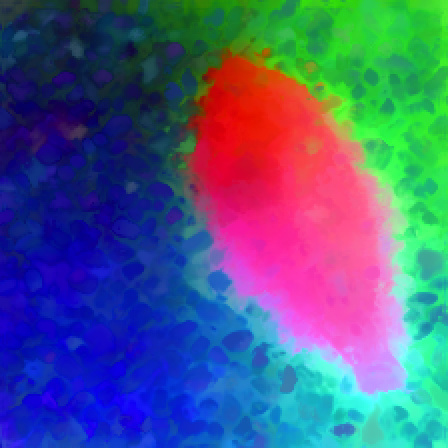} & \includegraphics[width=\pcapanelwidth]{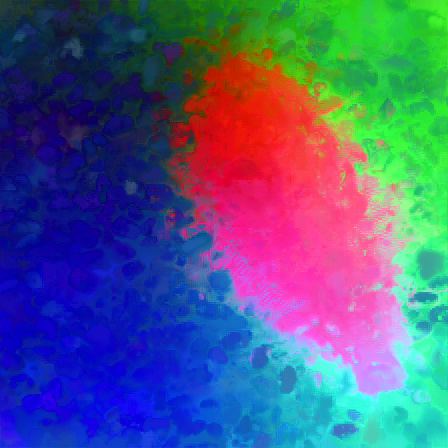} \\[3pt]
\includegraphics[width=\pcapanelwidth]{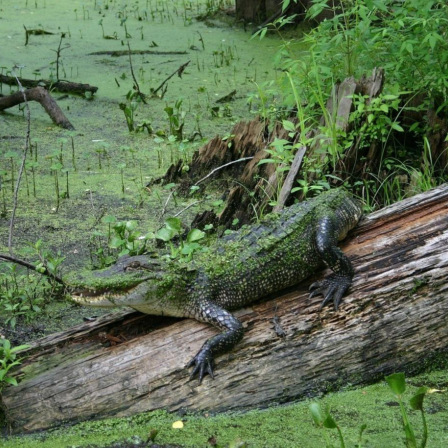} & \includegraphics[width=\pcapanelwidth]{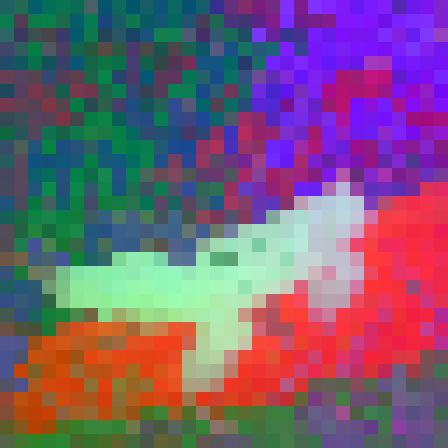} & \includegraphics[width=\pcapanelwidth]{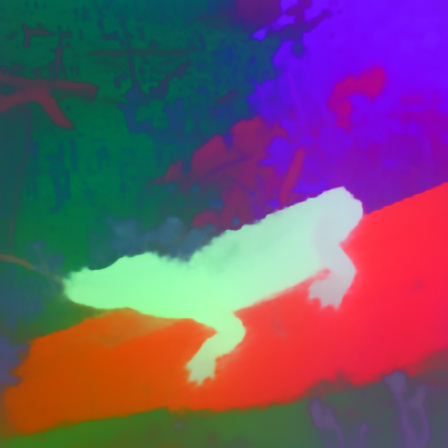} & \includegraphics[width=\pcapanelwidth]{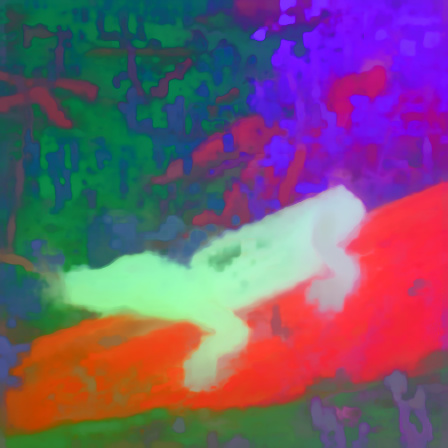} & \includegraphics[width=\pcapanelwidth]{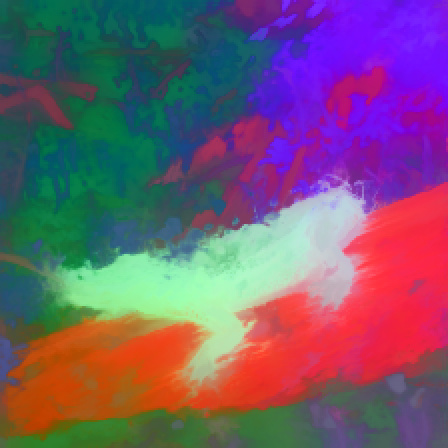} & \includegraphics[width=\pcapanelwidth]{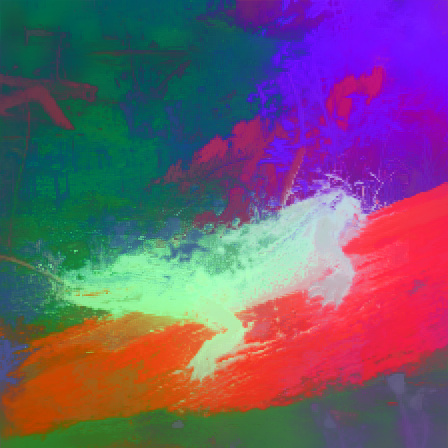} \\[3pt]
\includegraphics[width=\pcapanelwidth]{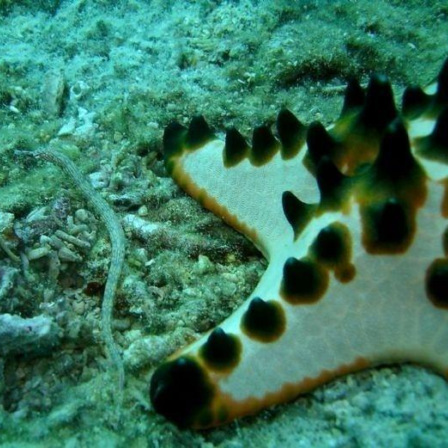} & \includegraphics[width=\pcapanelwidth]{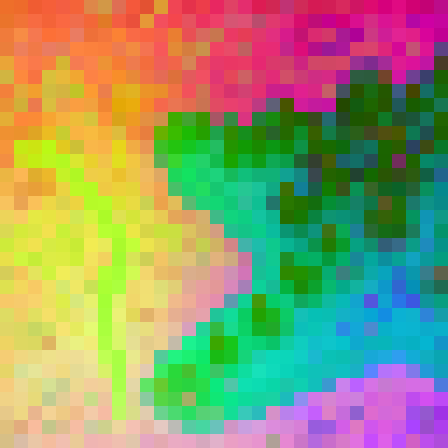} & \includegraphics[width=\pcapanelwidth]{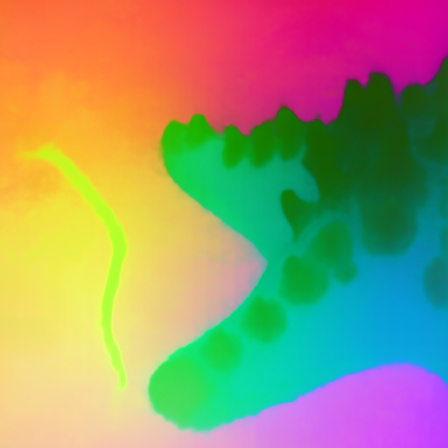} & \includegraphics[width=\pcapanelwidth]{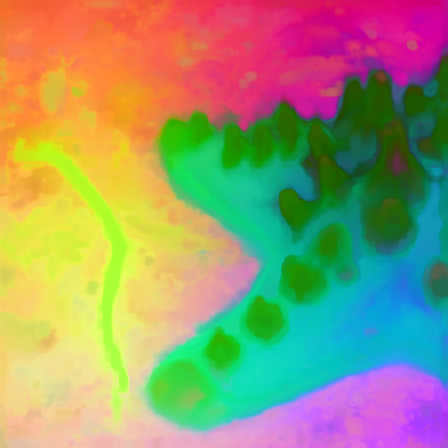} & \includegraphics[width=\pcapanelwidth]{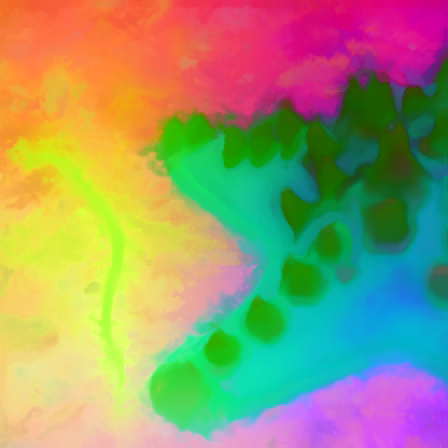} & \includegraphics[width=\pcapanelwidth]{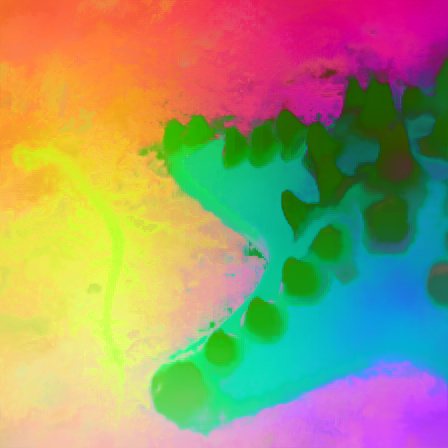} \\[3pt]
\includegraphics[width=\pcapanelwidth]{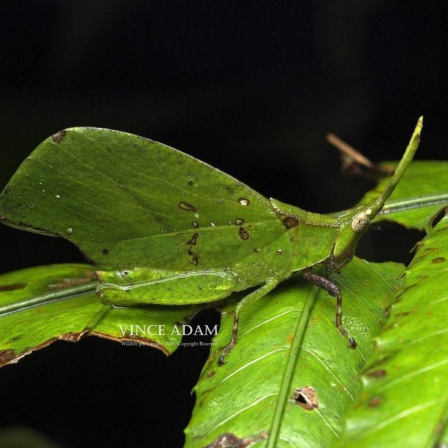} & \includegraphics[width=\pcapanelwidth]{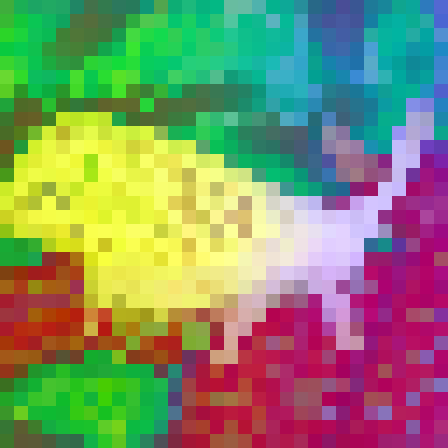} & \includegraphics[width=\pcapanelwidth]{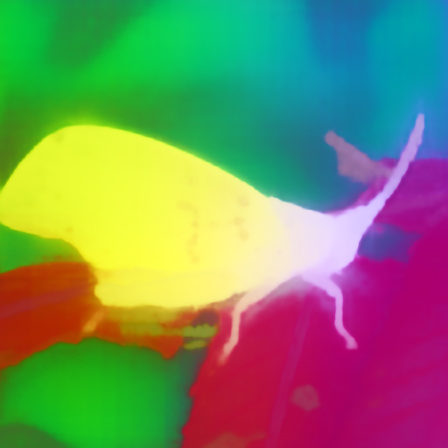} & \includegraphics[width=\pcapanelwidth]{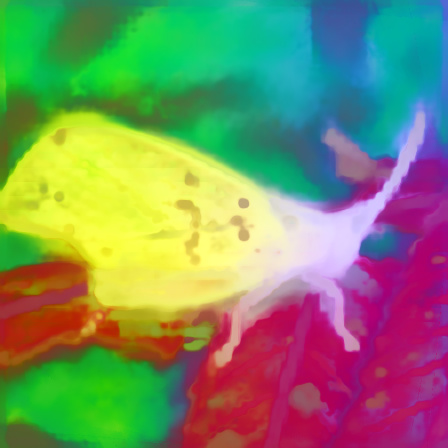} & \includegraphics[width=\pcapanelwidth]{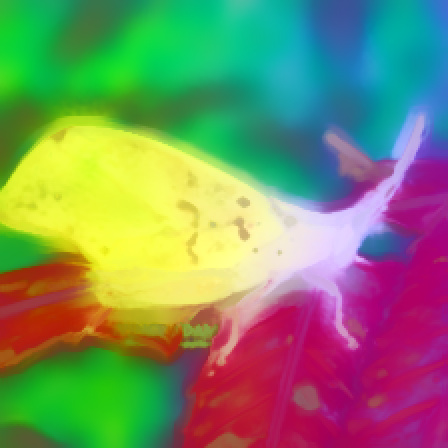} & \includegraphics[width=\pcapanelwidth]{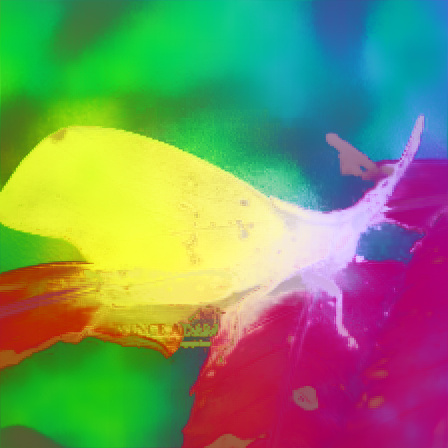} \\[3pt]
\includegraphics[width=\pcapanelwidth]{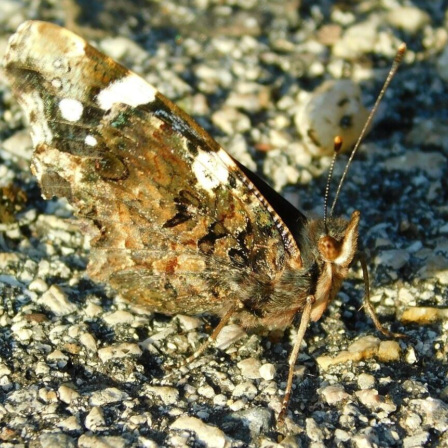} & \includegraphics[width=\pcapanelwidth]{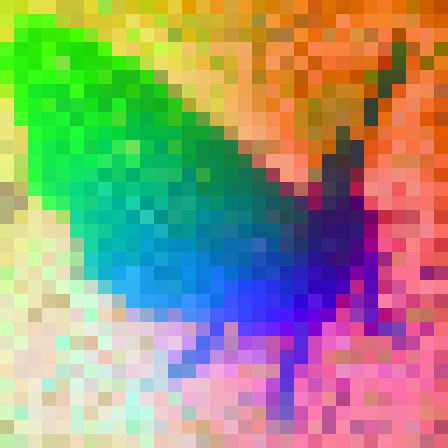} & \includegraphics[width=\pcapanelwidth]{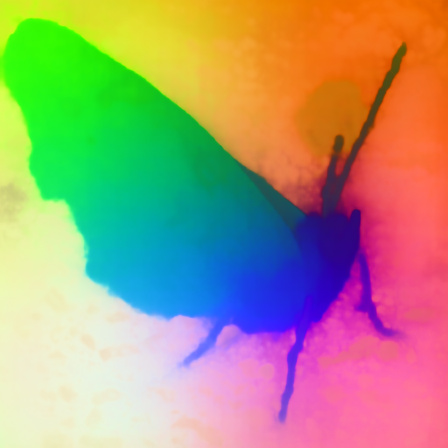} & \includegraphics[width=\pcapanelwidth]{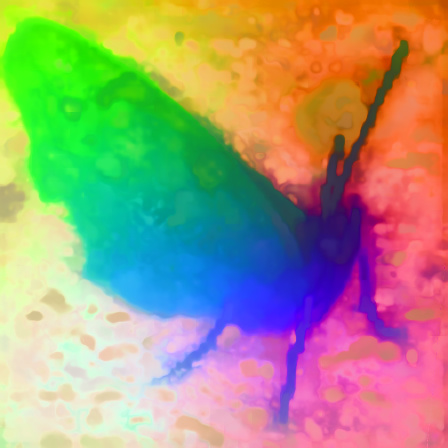} & \includegraphics[width=\pcapanelwidth]{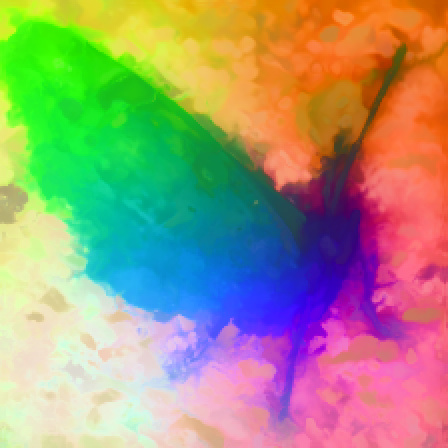} & \includegraphics[width=\pcapanelwidth]{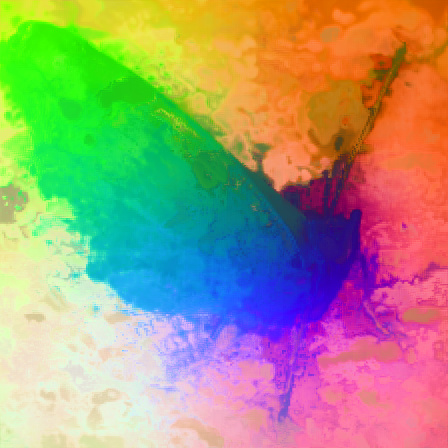}
\end{tabular}
\endgroup
\captionsetup{font=footnotesize}
\vspace{-5pt}
\caption{Additional PCA visualizations of upsampled features. As in \cref{r1}, RwR yields features that are coherent within objects and change sharply along semantic boundaries, whereas prior upsamplers carry noisy patterns that follow image texture. (COD10K dataset)}\vspace{-5pt}
\label{r73}
\end{figure*}
\clearpage
\begin{figure*}[p]
\centering
\begingroup
\setlength{\tabcolsep}{0pt}
\renewcommand{\arraystretch}{0}
\small
\begin{tabular}{@{}c@{\hspace{2pt}}c@{\hspace{2pt}}c@{\hspace{2pt}}c@{\hspace{2pt}}c@{\hspace{2pt}}c@{}}
\multicolumn{1}{c}{RGB} & \multicolumn{1}{c}{Raw Feature} & \multicolumn{1}{c}{\textcolor{frameblue}{\textbf{RwR (Ours)}}} & \multicolumn{1}{c}{PixelUp~\cite{pixelup}} & \multicolumn{1}{c}{NAF~\cite{naf}} & \multicolumn{1}{c}{AnyUp~\cite{anyup}} \\[8pt]
\includegraphics[width=\pcapanelwidth]{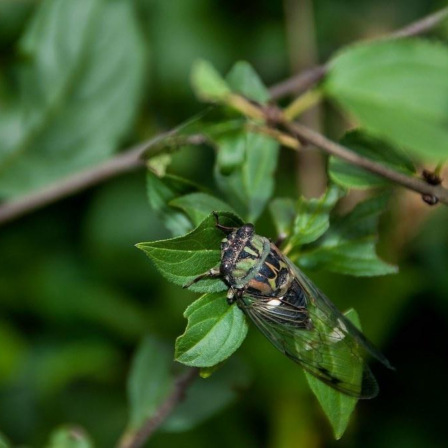} & \includegraphics[width=\pcapanelwidth]{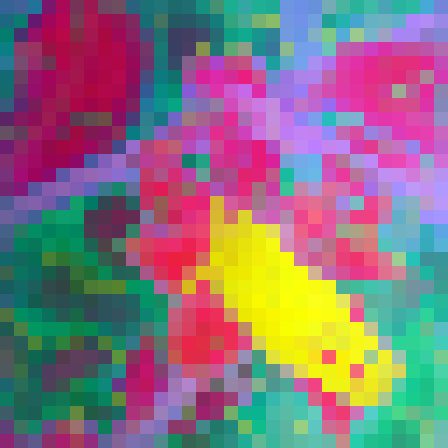} & \includegraphics[width=\pcapanelwidth]{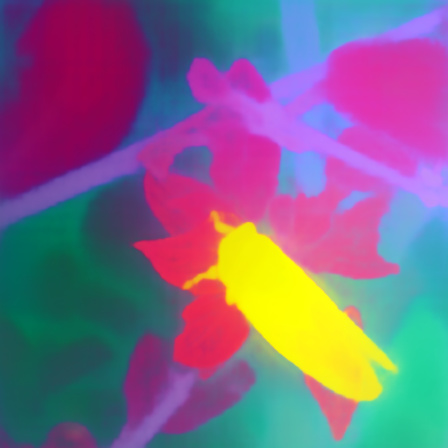} & \includegraphics[width=\pcapanelwidth]{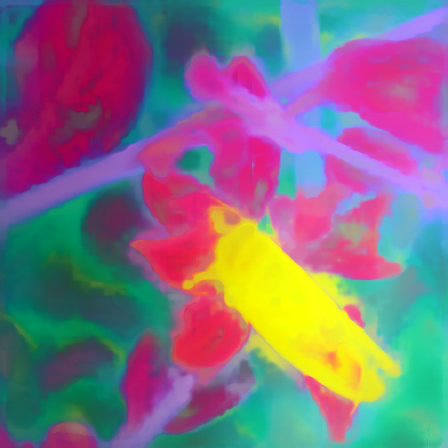} & \includegraphics[width=\pcapanelwidth]{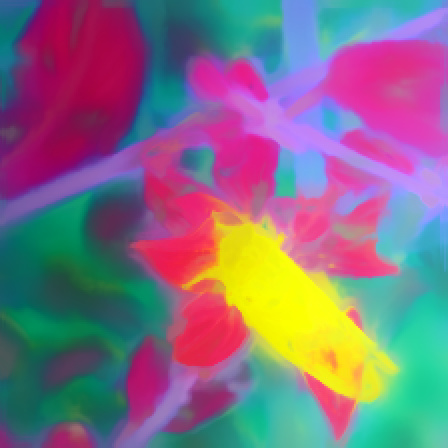} & \includegraphics[width=\pcapanelwidth]{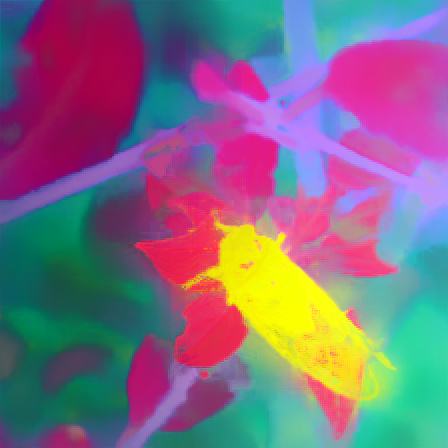} \\[3pt]
\includegraphics[width=\pcapanelwidth]{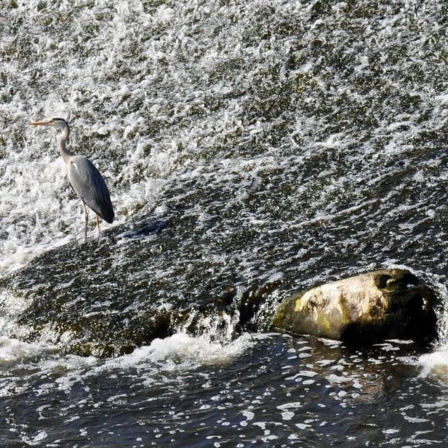} & \includegraphics[width=\pcapanelwidth]{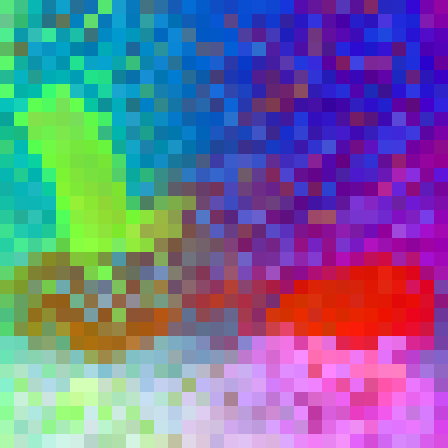} & \includegraphics[width=\pcapanelwidth]{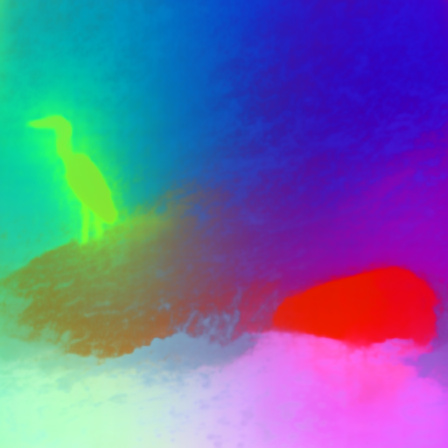} & \includegraphics[width=\pcapanelwidth]{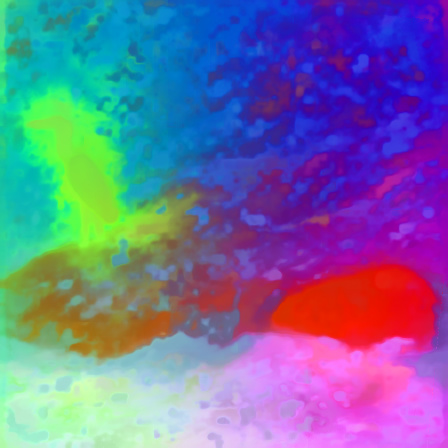} & \includegraphics[width=\pcapanelwidth]{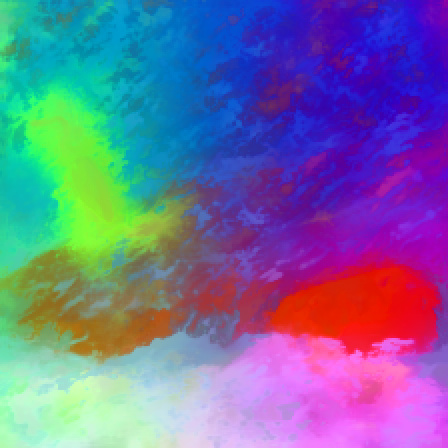} & \includegraphics[width=\pcapanelwidth]{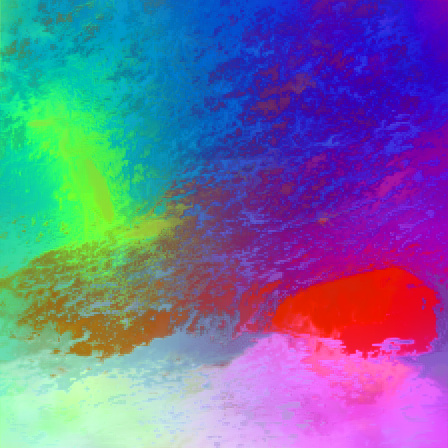} \\[3pt]
\includegraphics[width=\pcapanelwidth]{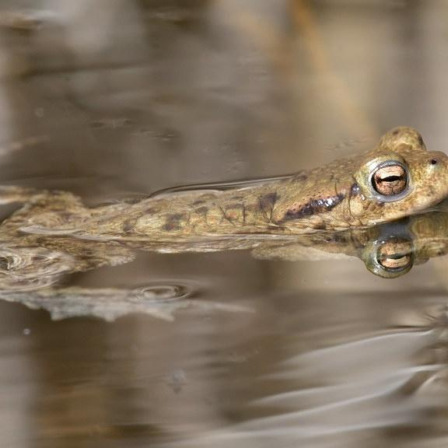} & \includegraphics[width=\pcapanelwidth]{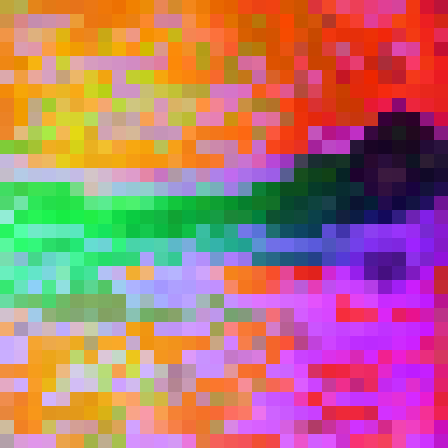} & \includegraphics[width=\pcapanelwidth]{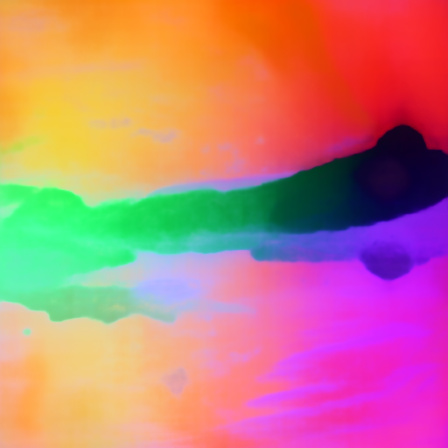} & \includegraphics[width=\pcapanelwidth]{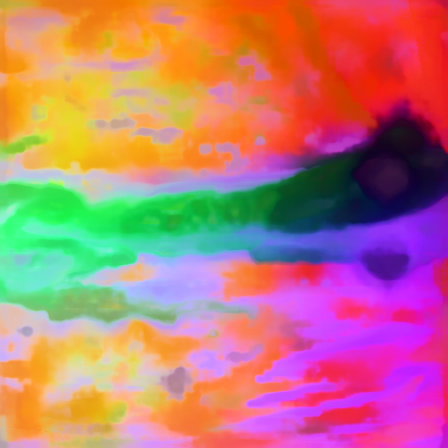} & \includegraphics[width=\pcapanelwidth]{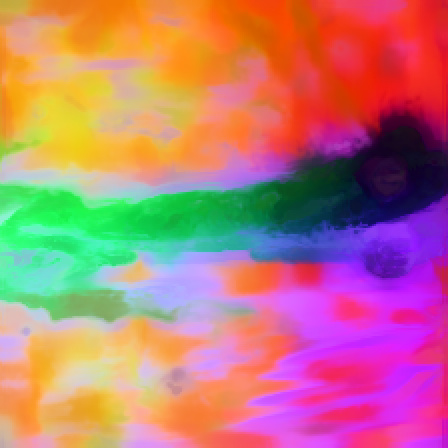} & \includegraphics[width=\pcapanelwidth]{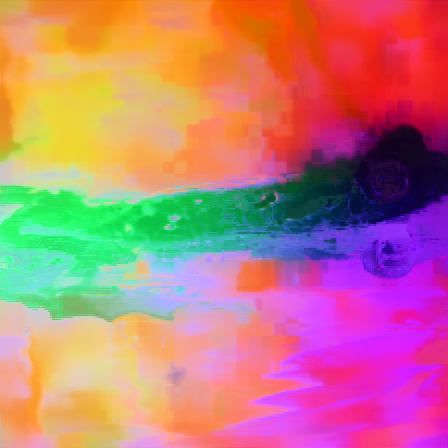} \\[3pt]
\includegraphics[width=\pcapanelwidth]{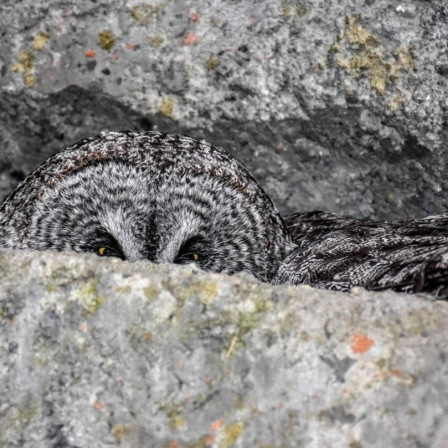} & \includegraphics[width=\pcapanelwidth]{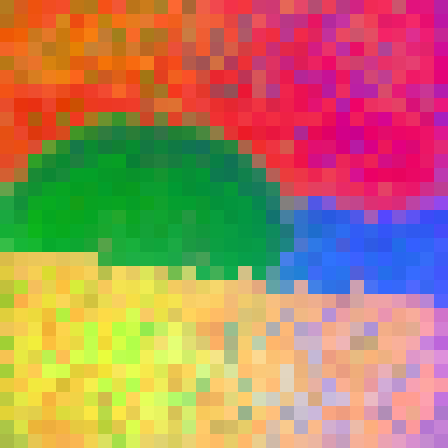} & \includegraphics[width=\pcapanelwidth]{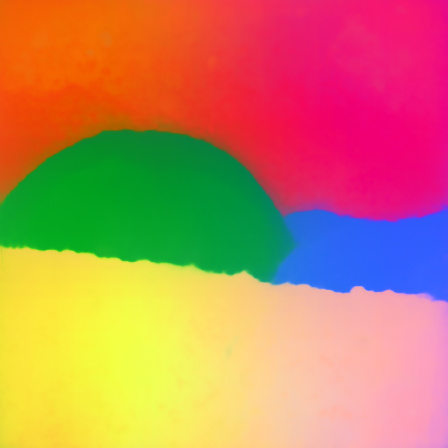} & \includegraphics[width=\pcapanelwidth]{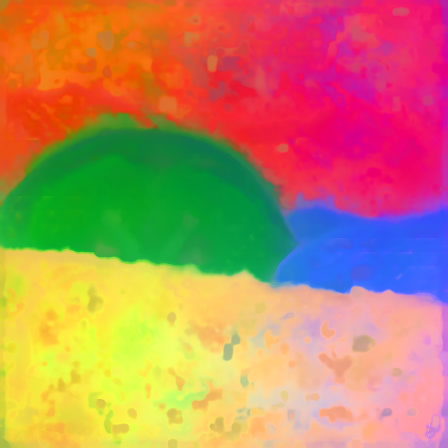} & \includegraphics[width=\pcapanelwidth]{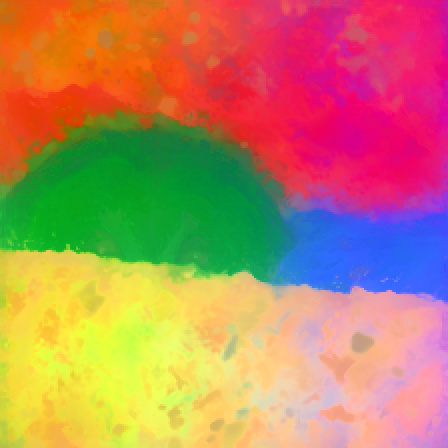} & \includegraphics[width=\pcapanelwidth]{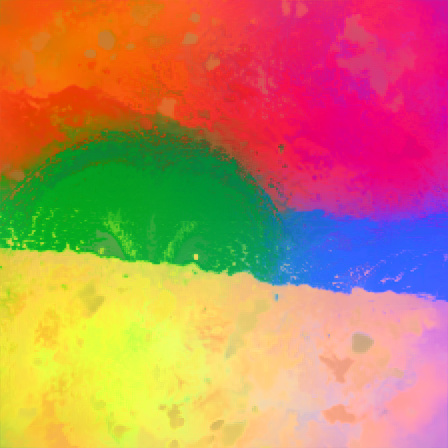} \\[3pt]
\includegraphics[width=\pcapanelwidth]{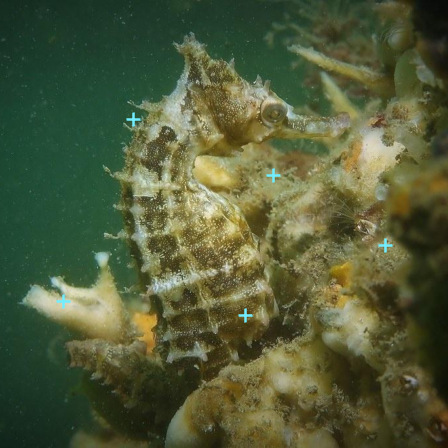} & \includegraphics[width=\pcapanelwidth]{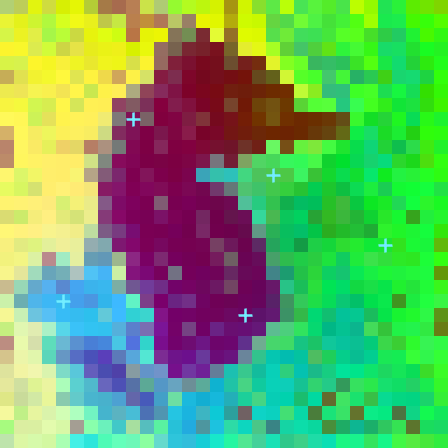} & \includegraphics[width=\pcapanelwidth]{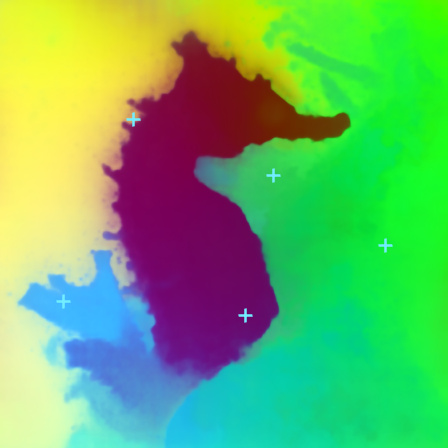} & \includegraphics[width=\pcapanelwidth]{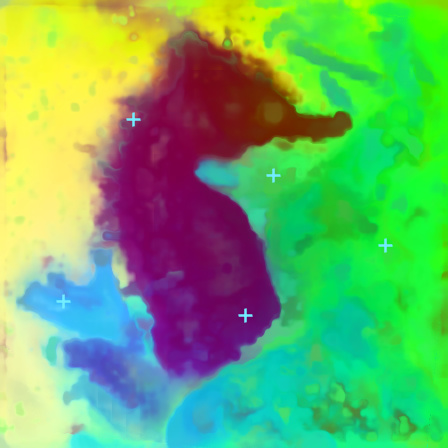} & \includegraphics[width=\pcapanelwidth]{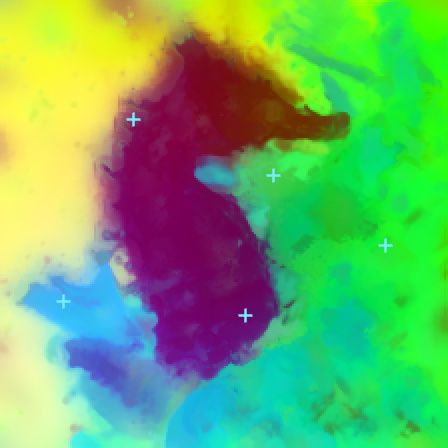} & \includegraphics[width=\pcapanelwidth]{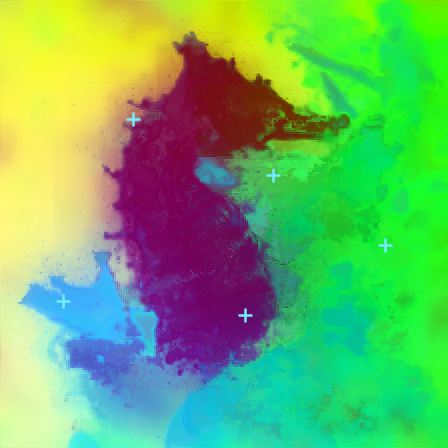} \\[3pt]
\includegraphics[width=\pcapanelwidth]{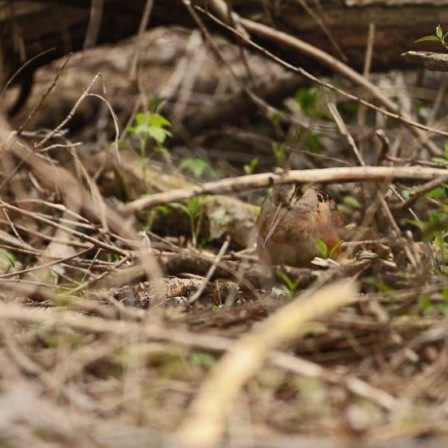} & \includegraphics[width=\pcapanelwidth]{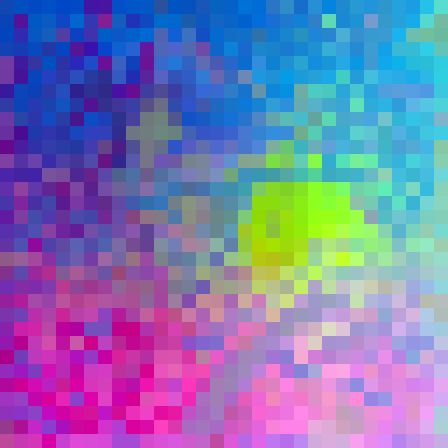} & \includegraphics[width=\pcapanelwidth]{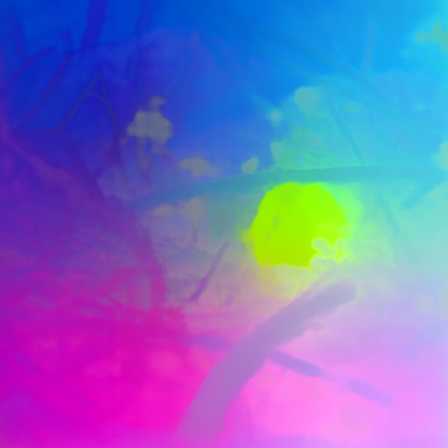} & \includegraphics[width=\pcapanelwidth]{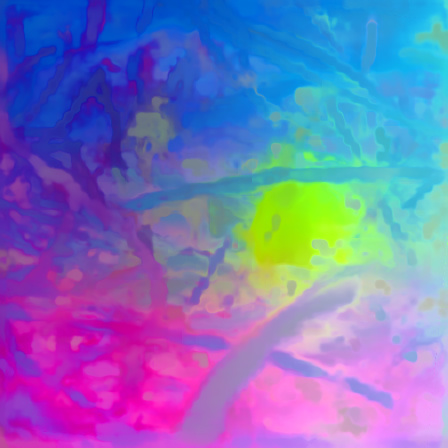} & \includegraphics[width=\pcapanelwidth]{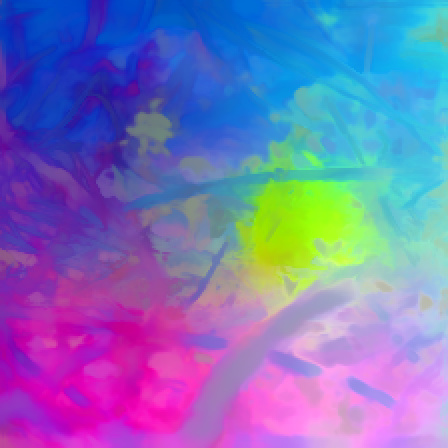} & \includegraphics[width=\pcapanelwidth]{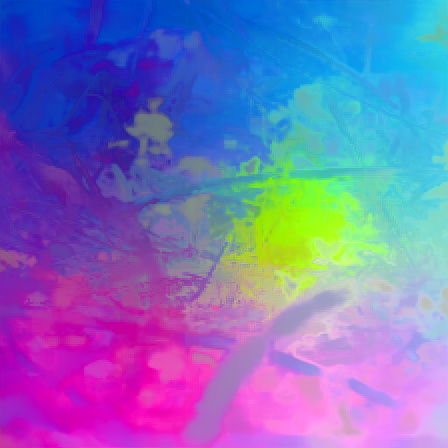}
\end{tabular}
\endgroup
\captionsetup{font=footnotesize}
\vspace{-5pt}
\caption{Additional PCA visualizations of upsampled features. As in \cref{r1}, RwR yields features that are coherent within objects and change sharply along semantic boundaries, whereas prior upsamplers carry noisy patterns that follow image texture. (COD10K dataset)}\vspace{-5pt}
\label{r74}
\end{figure*}
\clearpage

\newlength{\qualpanelwidth}
\setlength{\qualpanelwidth}{\dimexpr(\textwidth-10pt)/5\relax}
\begin{figure*}[p]
\centering
\begingroup
\setlength{\tabcolsep}{0pt}
\renewcommand{\arraystretch}{0}
\small
\begin{tabular}{@{}c@{\hspace{2pt}}c@{\hspace{2pt}}c@{\hspace{2pt}}c@{\hspace{2pt}}c@{}}
\multicolumn{1}{c}{Raw Feature / RGB} & \multicolumn{1}{c}{\textcolor{frameblue}{\textbf{RwR (Ours)}}} & \multicolumn{1}{c}{PixelUp~\cite{pixelup}} & \multicolumn{1}{c}{NAF~\cite{naf}} & \multicolumn{1}{c}{AnyUp~\cite{anyup}} \\[8pt]
\includegraphics[width=\qualpanelwidth]{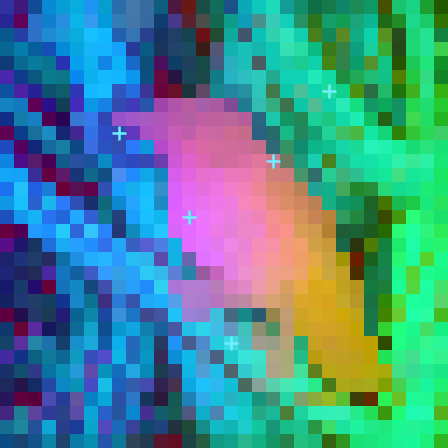} & \includegraphics[width=\qualpanelwidth]{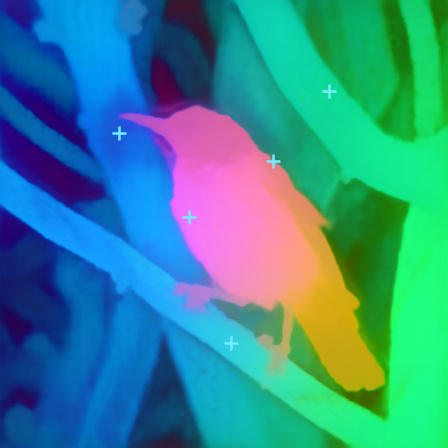} & \includegraphics[width=\qualpanelwidth]{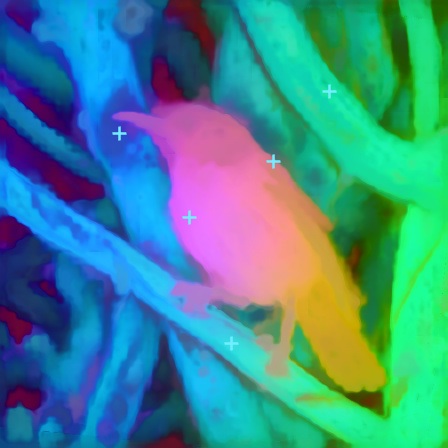} & \includegraphics[width=\qualpanelwidth]{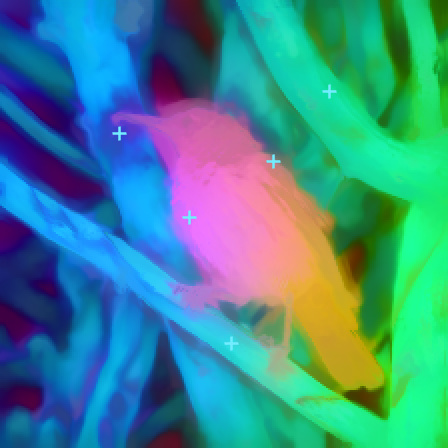} & \includegraphics[width=\qualpanelwidth]{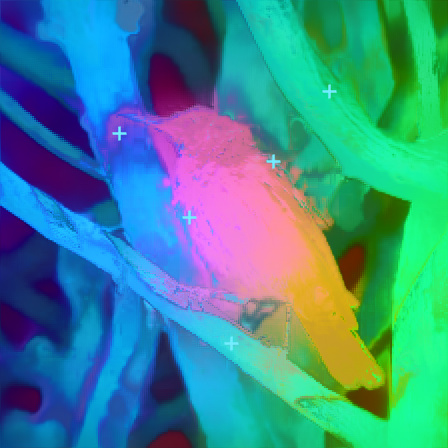} \\[-2pt]
\includegraphics[width=\qualpanelwidth]{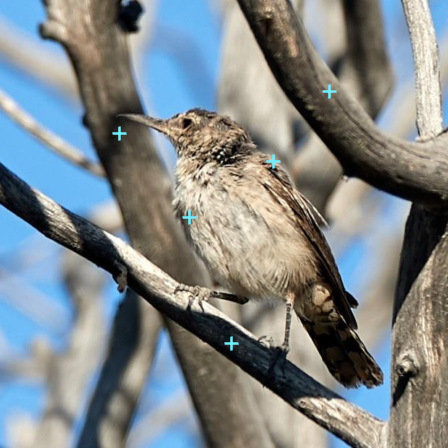} & \includegraphics[width=\qualpanelwidth]{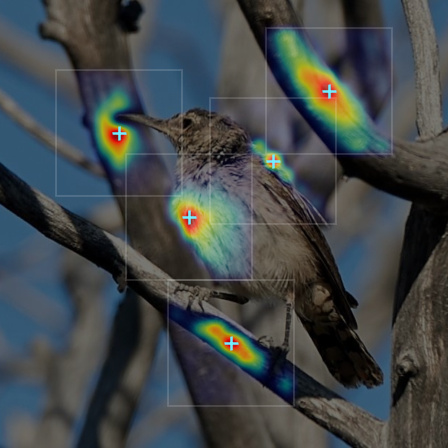} & \includegraphics[width=\qualpanelwidth]{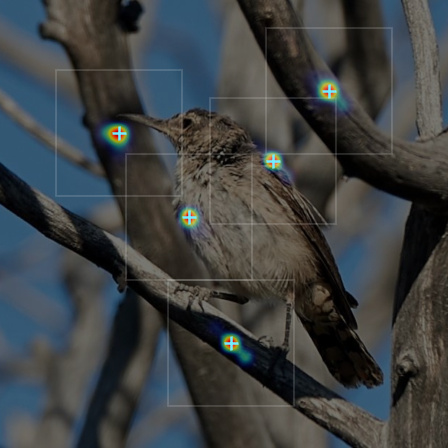} & \includegraphics[width=\qualpanelwidth]{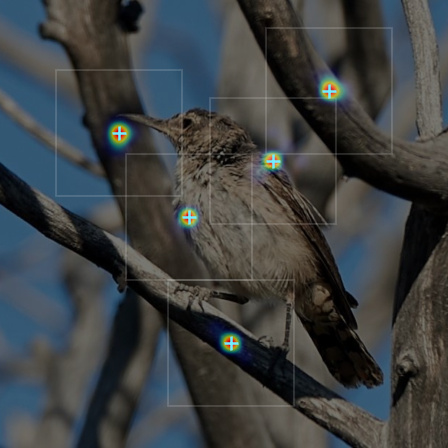} & \includegraphics[width=\qualpanelwidth]{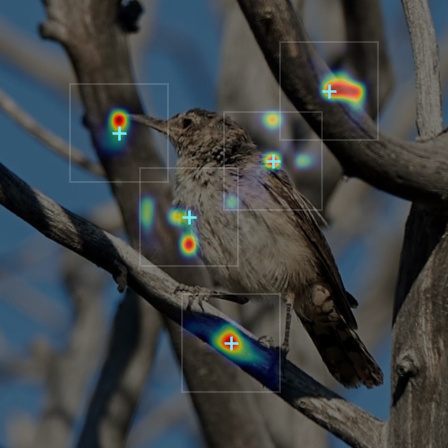}\space\space
 \\[4pt]
\includegraphics[width=\qualpanelwidth]{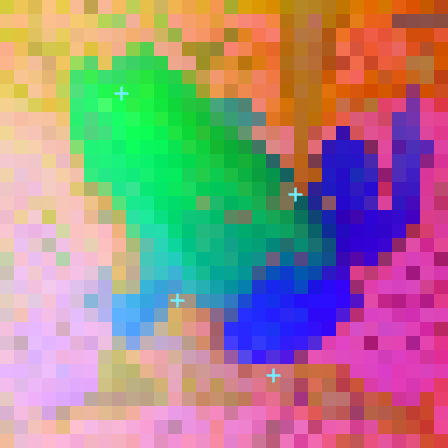} & \includegraphics[width=\qualpanelwidth]{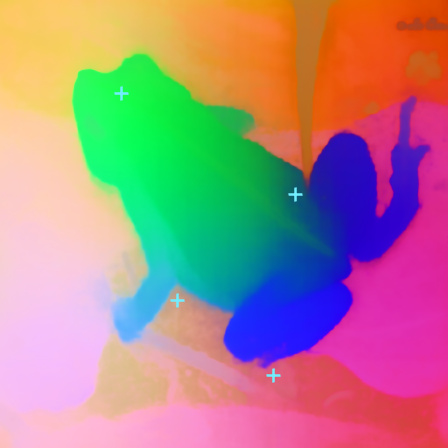} & \includegraphics[width=\qualpanelwidth]{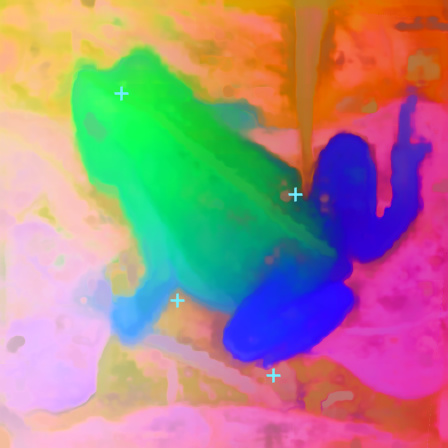} & \includegraphics[width=\qualpanelwidth]{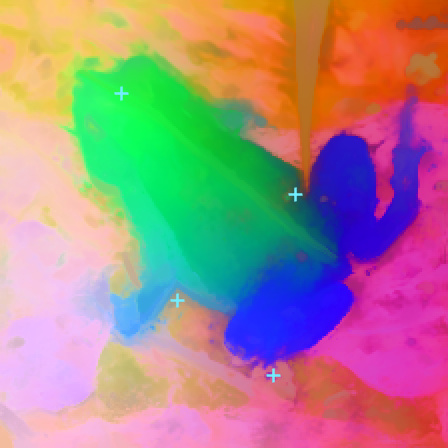} & \includegraphics[width=\qualpanelwidth]{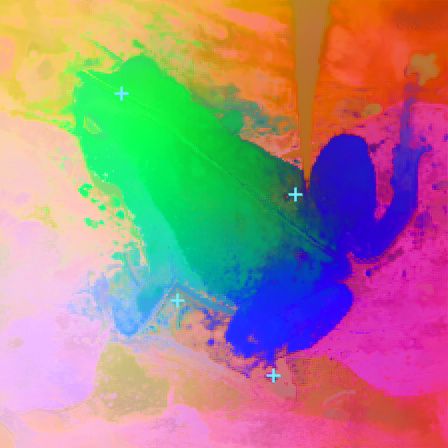} \\[-2pt]
\includegraphics[width=\qualpanelwidth]{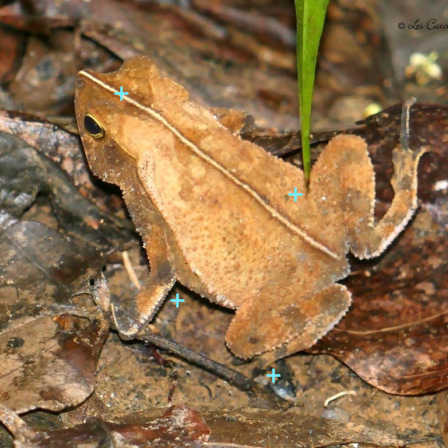} & \includegraphics[width=\qualpanelwidth]{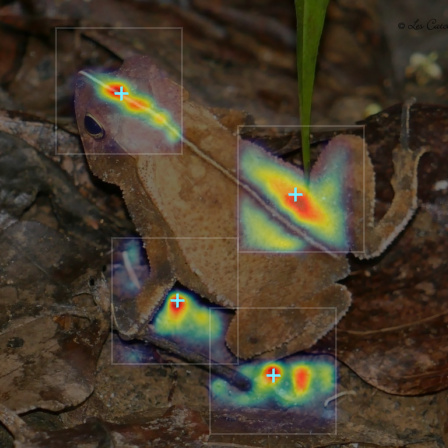} & \includegraphics[width=\qualpanelwidth]{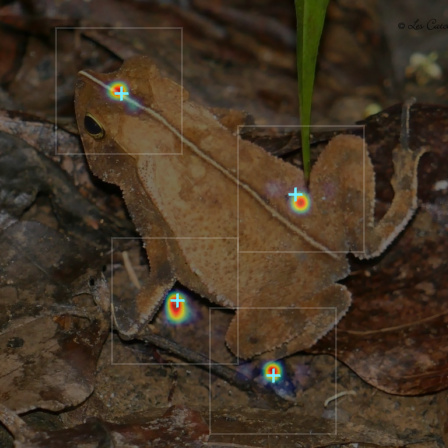} & \includegraphics[width=\qualpanelwidth]{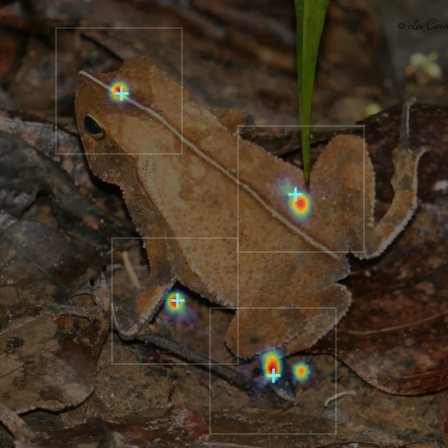} & \includegraphics[width=\qualpanelwidth]{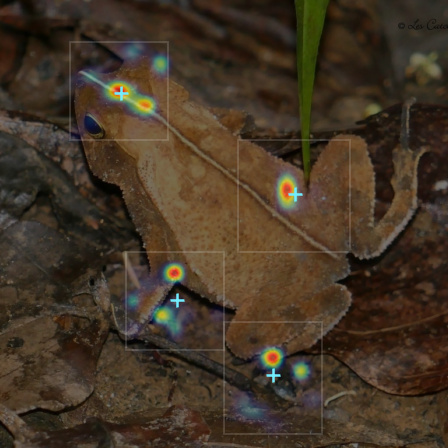}\space\space
 \\[4pt]
\includegraphics[width=\qualpanelwidth]{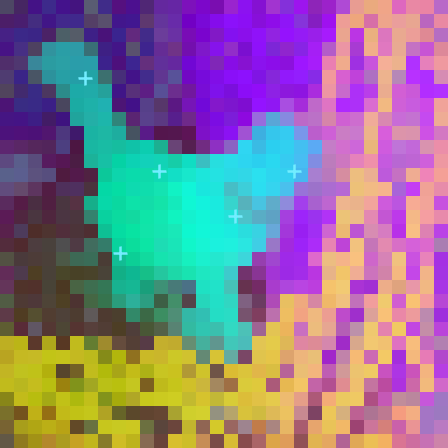} & \includegraphics[width=\qualpanelwidth]{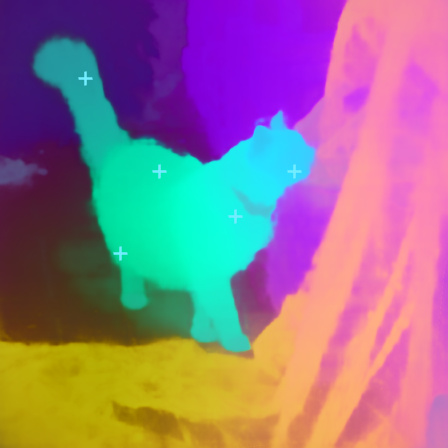} & \includegraphics[width=\qualpanelwidth]{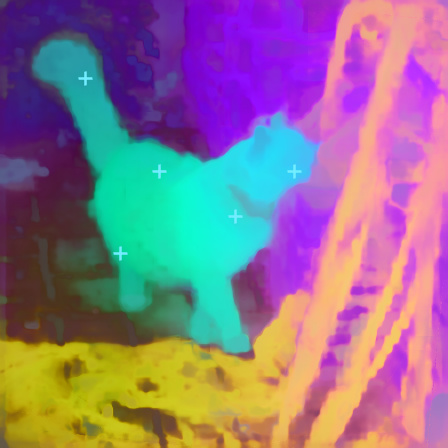} & \includegraphics[width=\qualpanelwidth]{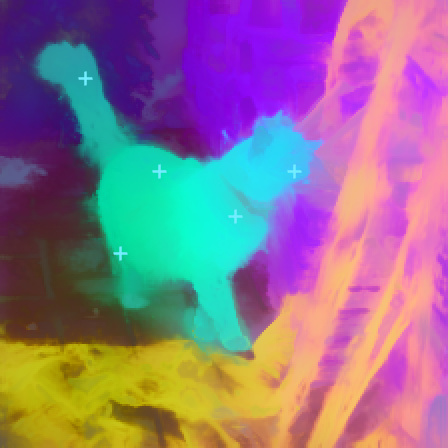} & \includegraphics[width=\qualpanelwidth]{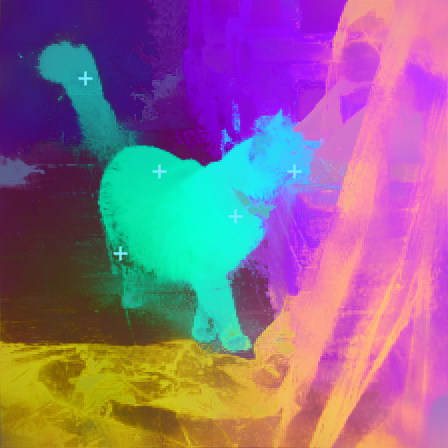} \\[-2pt]
\includegraphics[width=\qualpanelwidth]{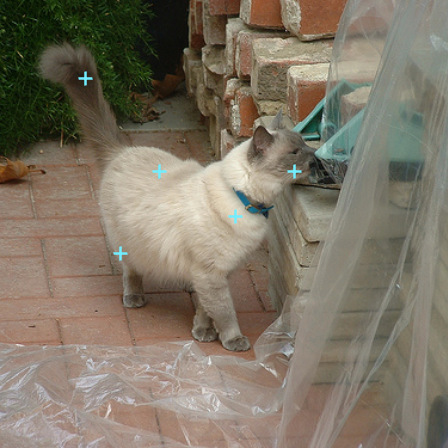} & \includegraphics[width=\qualpanelwidth]{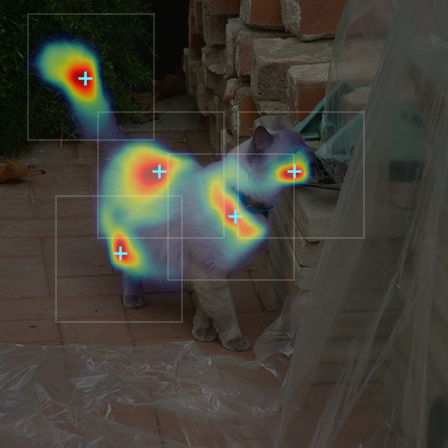} & \includegraphics[width=\qualpanelwidth]{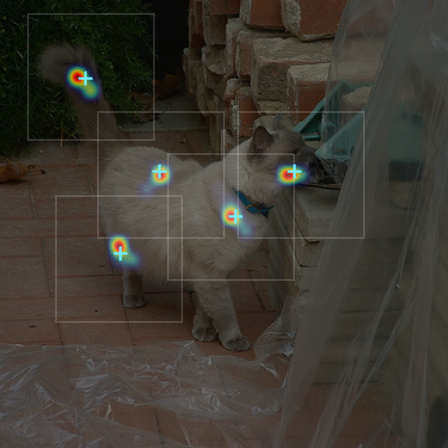} & \includegraphics[width=\qualpanelwidth]{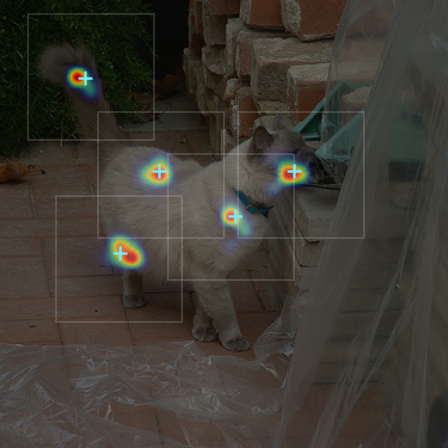} & \includegraphics[width=\qualpanelwidth]{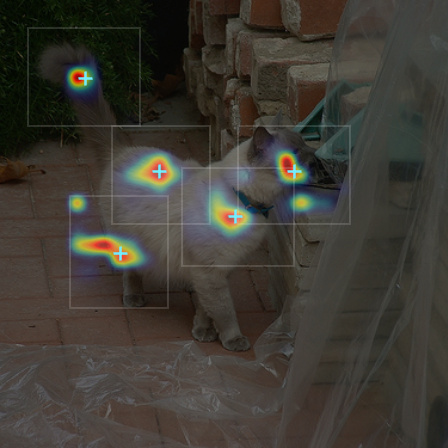}\space\space

\end{tabular}
\endgroup
\captionsetup{font=footnotesize}
\vspace{-5pt}
\caption{Additional examples of upsampled features (PCA) and aggregation kernels. RwR yields features that are coherent within objects and change sharply along semantic boundaries, and its kernels draw from the coherent region of the same object. Prior upsamplers carry noisy patterns that follow image texture and collapse weight onto the nearest candidates or scatter it over similarly colored ones.}\vspace{-5pt}
\label{r71}
\end{figure*}
\clearpage
\begin{figure*}[p]
\centering
\begingroup
\setlength{\tabcolsep}{0pt}
\renewcommand{\arraystretch}{0}
\small
\begin{tabular}{@{}c@{\hspace{2pt}}c@{\hspace{2pt}}c@{\hspace{2pt}}c@{\hspace{2pt}}c@{}}
\multicolumn{1}{c}{Raw Feature / RGB} & \multicolumn{1}{c}{\textcolor{frameblue}{\textbf{RwR (Ours)}}} & \multicolumn{1}{c}{PixelUp~\cite{pixelup}} & \multicolumn{1}{c}{NAF~\cite{naf}} & \multicolumn{1}{c}{AnyUp~\cite{anyup}} \\[8pt]
\includegraphics[width=\qualpanelwidth]{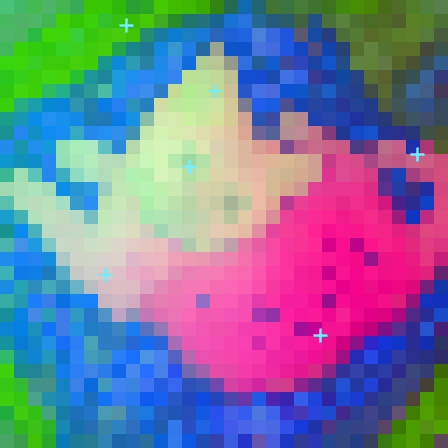} & \includegraphics[width=\qualpanelwidth]{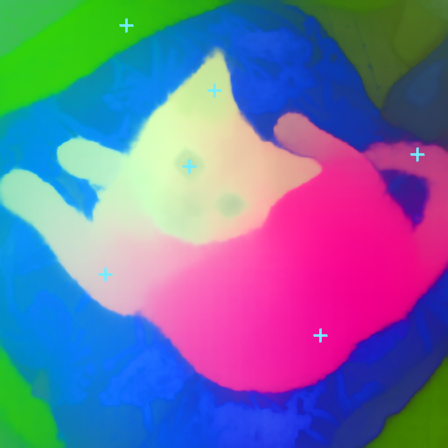} & \includegraphics[width=\qualpanelwidth]{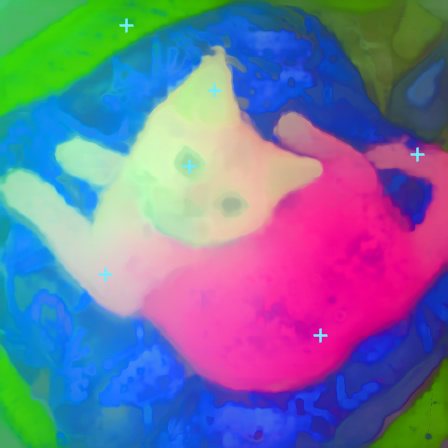} & \includegraphics[width=\qualpanelwidth]{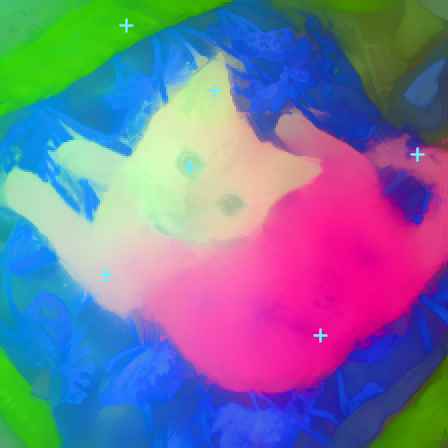} & \includegraphics[width=\qualpanelwidth]{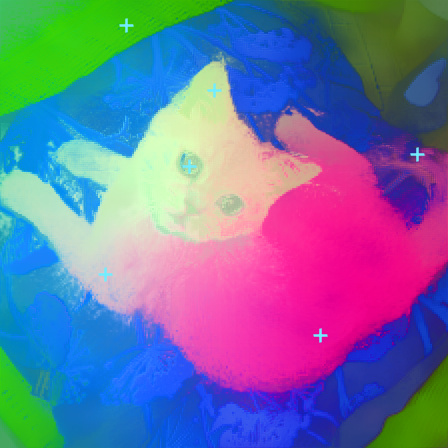} \\[-2pt]
\includegraphics[width=\qualpanelwidth]{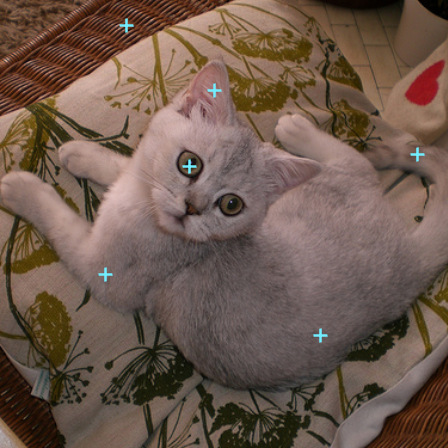} & \includegraphics[width=\qualpanelwidth]{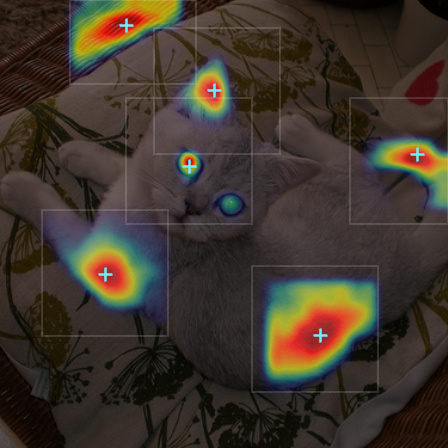} & \includegraphics[width=\qualpanelwidth]{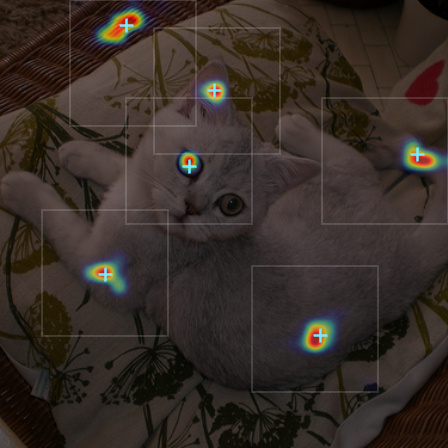} & \includegraphics[width=\qualpanelwidth]{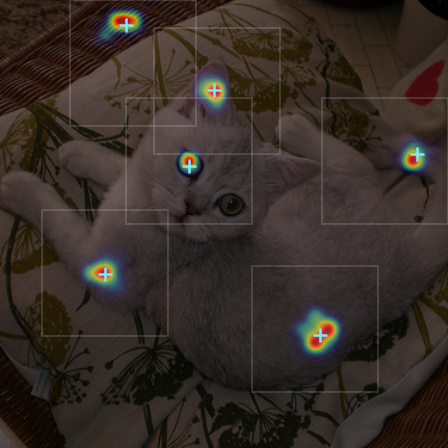} & \includegraphics[width=\qualpanelwidth]{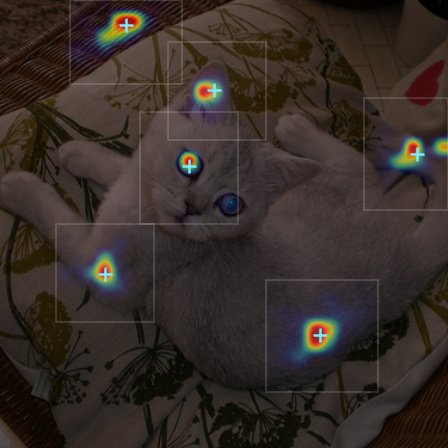}\space\space
 \\[4pt]
\includegraphics[width=\qualpanelwidth]{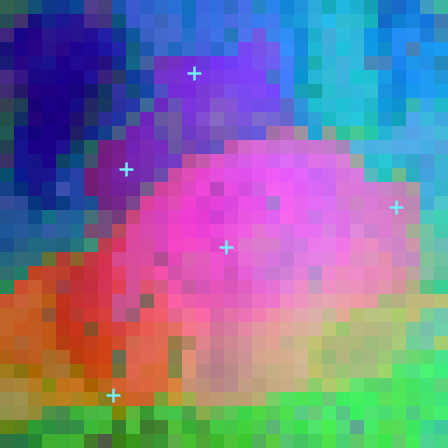} & \includegraphics[width=\qualpanelwidth]{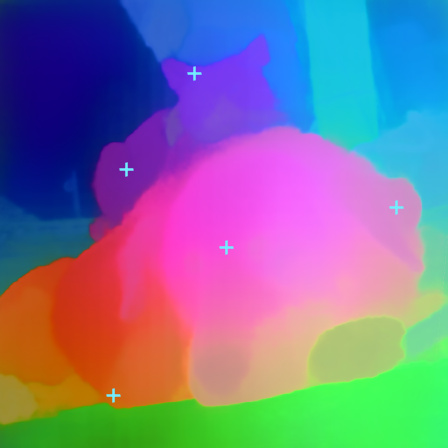} & \includegraphics[width=\qualpanelwidth]{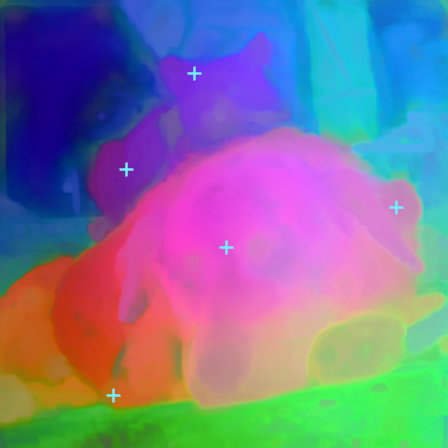} & \includegraphics[width=\qualpanelwidth]{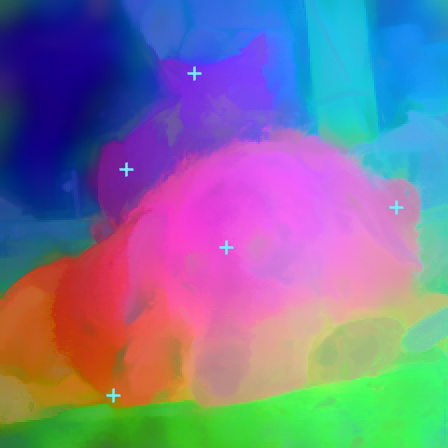} & \includegraphics[width=\qualpanelwidth]{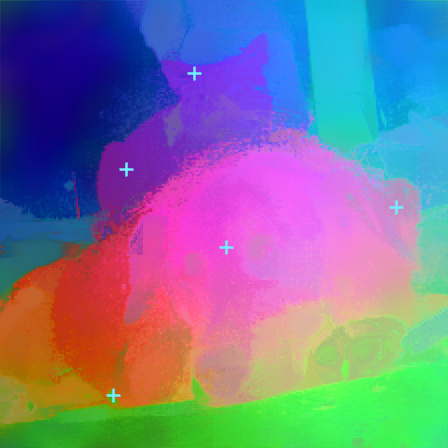} \\[-2pt]
\includegraphics[width=\qualpanelwidth]{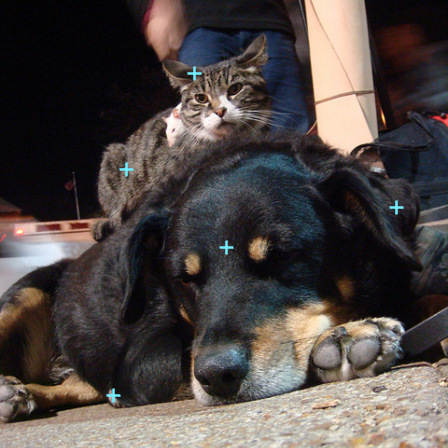} & \includegraphics[width=\qualpanelwidth]{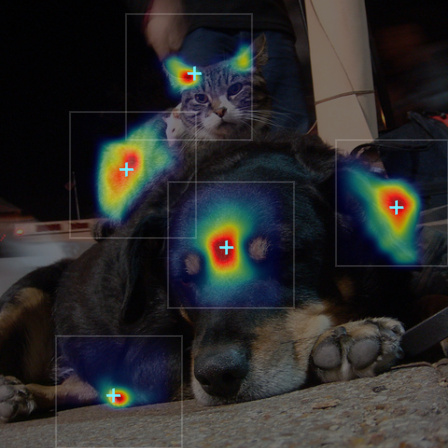} & \includegraphics[width=\qualpanelwidth]{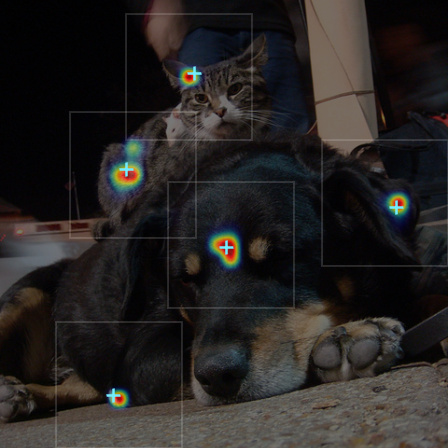} & \includegraphics[width=\qualpanelwidth]{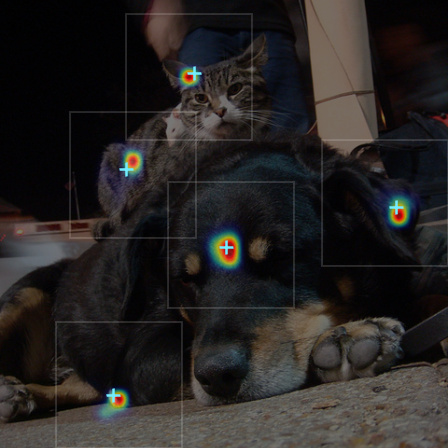} & \includegraphics[width=\qualpanelwidth]{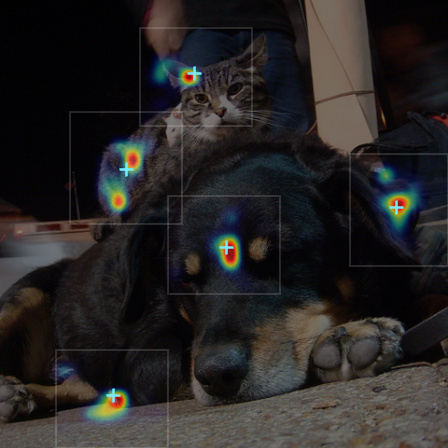}\space\space
 \\[4pt]
\includegraphics[width=\qualpanelwidth]{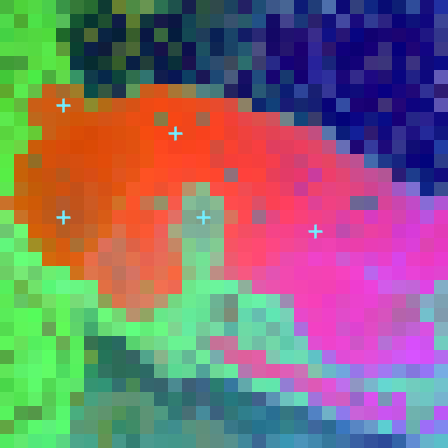} & \includegraphics[width=\qualpanelwidth]{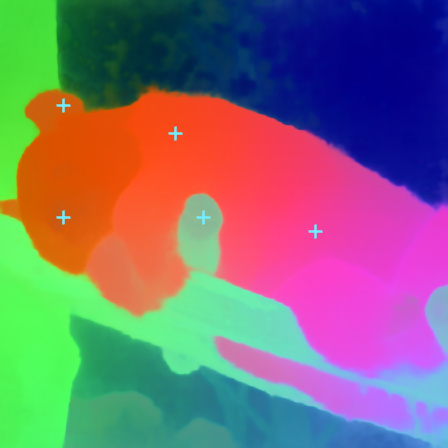} & \includegraphics[width=\qualpanelwidth]{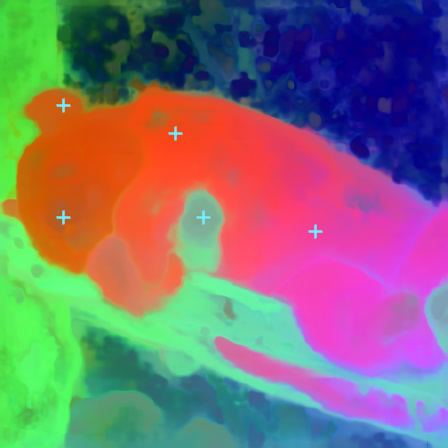} & \includegraphics[width=\qualpanelwidth]{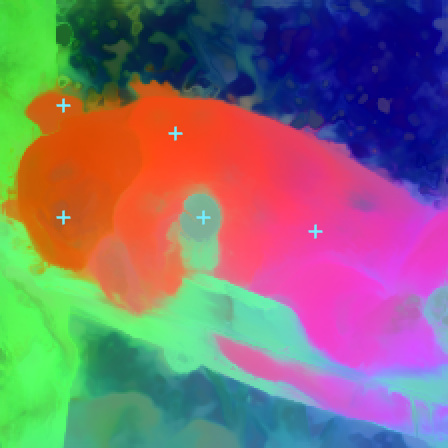} & \includegraphics[width=\qualpanelwidth]{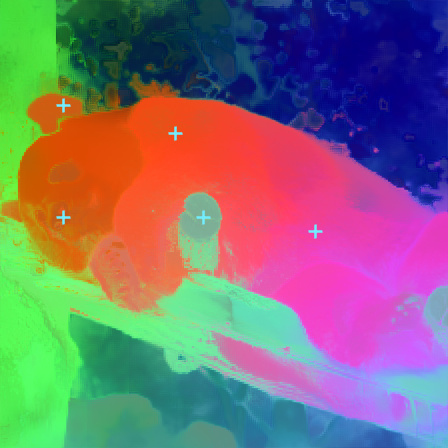} \\[-2pt]
\includegraphics[width=\qualpanelwidth]{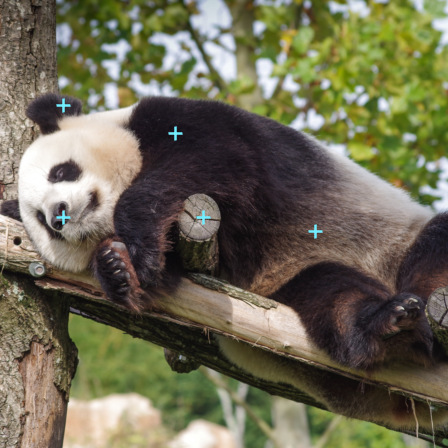} & \includegraphics[width=\qualpanelwidth]{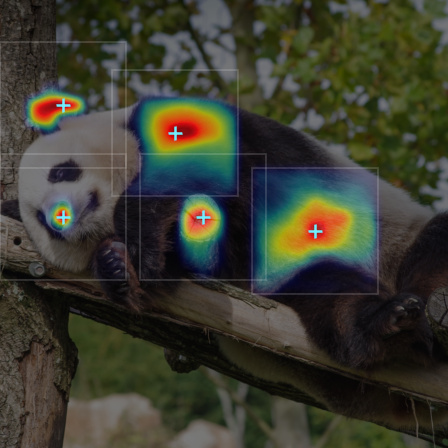} & \includegraphics[width=\qualpanelwidth]{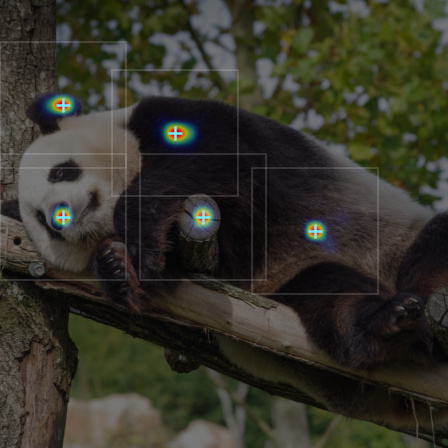} & \includegraphics[width=\qualpanelwidth]{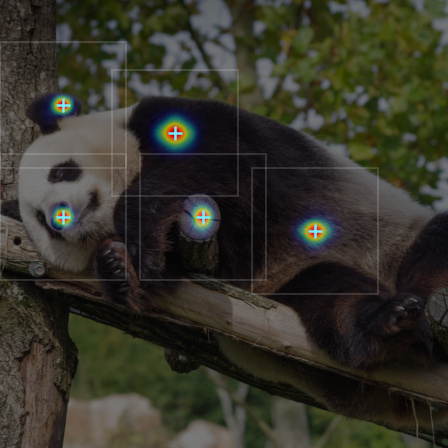} & \includegraphics[width=\qualpanelwidth]{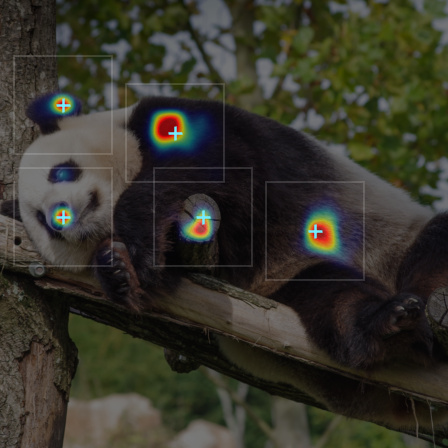}\space\space

\end{tabular}
\endgroup
\captionsetup{font=footnotesize}
\vspace{-5pt}
\caption{Additional examples of upsampled features (PCA) and aggregation kernels. RwR yields features that are coherent within objects and change sharply along semantic boundaries, and its kernels draw from the coherent region of the same object. Prior upsamplers carry noisy patterns that follow image texture and collapse weight onto the nearest candidates or scatter it over similarly colored ones.}\vspace{-5pt}
\label{r72}
\end{figure*}
\clearpage

\begin{figure*}[p]
\centering
\includegraphics[width=\textwidth,height=0.94\textheight,keepaspectratio]{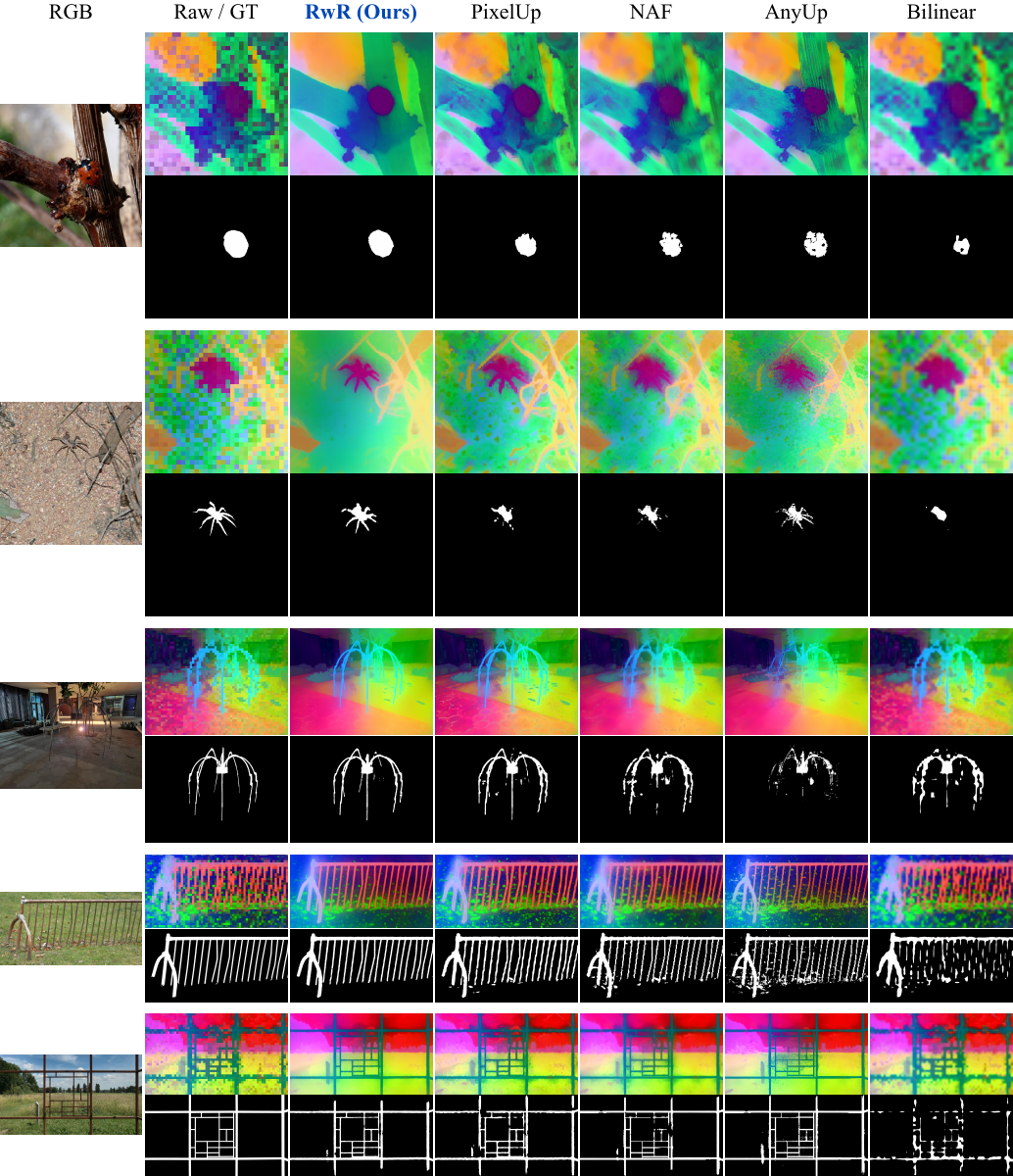}
\captionsetup{font=footnotesize}
\caption{PCA visualizations of features (top) and segmentation results (bottom) on COD10K and DIS5K.}
\label{r75}
\end{figure*}
\clearpage

\begin{figure*}[p]
\centering
\includegraphics[width=\textwidth,height=0.94\textheight,keepaspectratio]{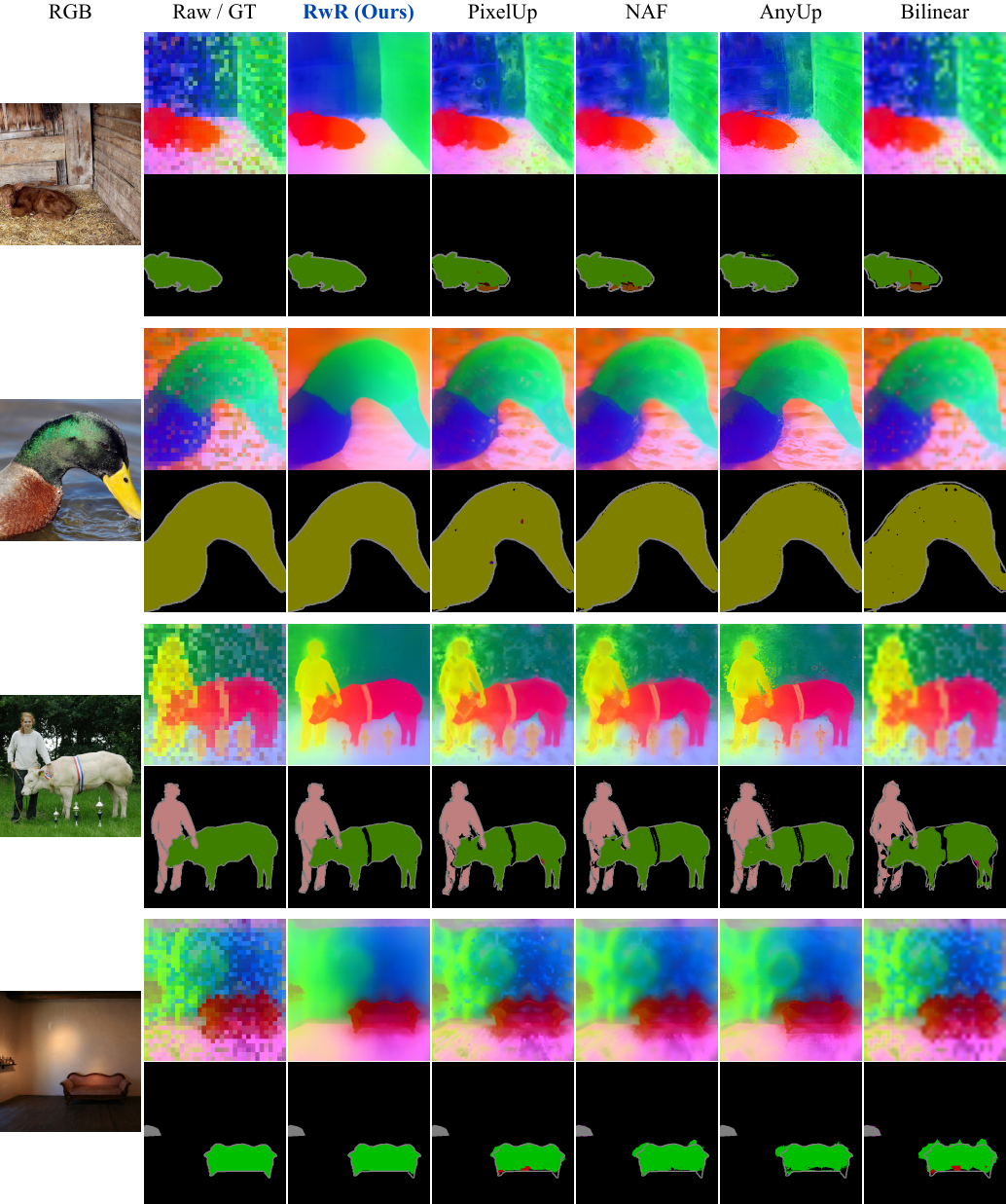}
\captionsetup{font=footnotesize}
\caption{PCA visualizations of features (top) and segmentation results (bottom) on PASCAL VOC.}
\label{r76}
\end{figure*}
\clearpage

\begin{figure*}[p]
\centering
\includegraphics[width=\textwidth,height=0.94\textheight,keepaspectratio]{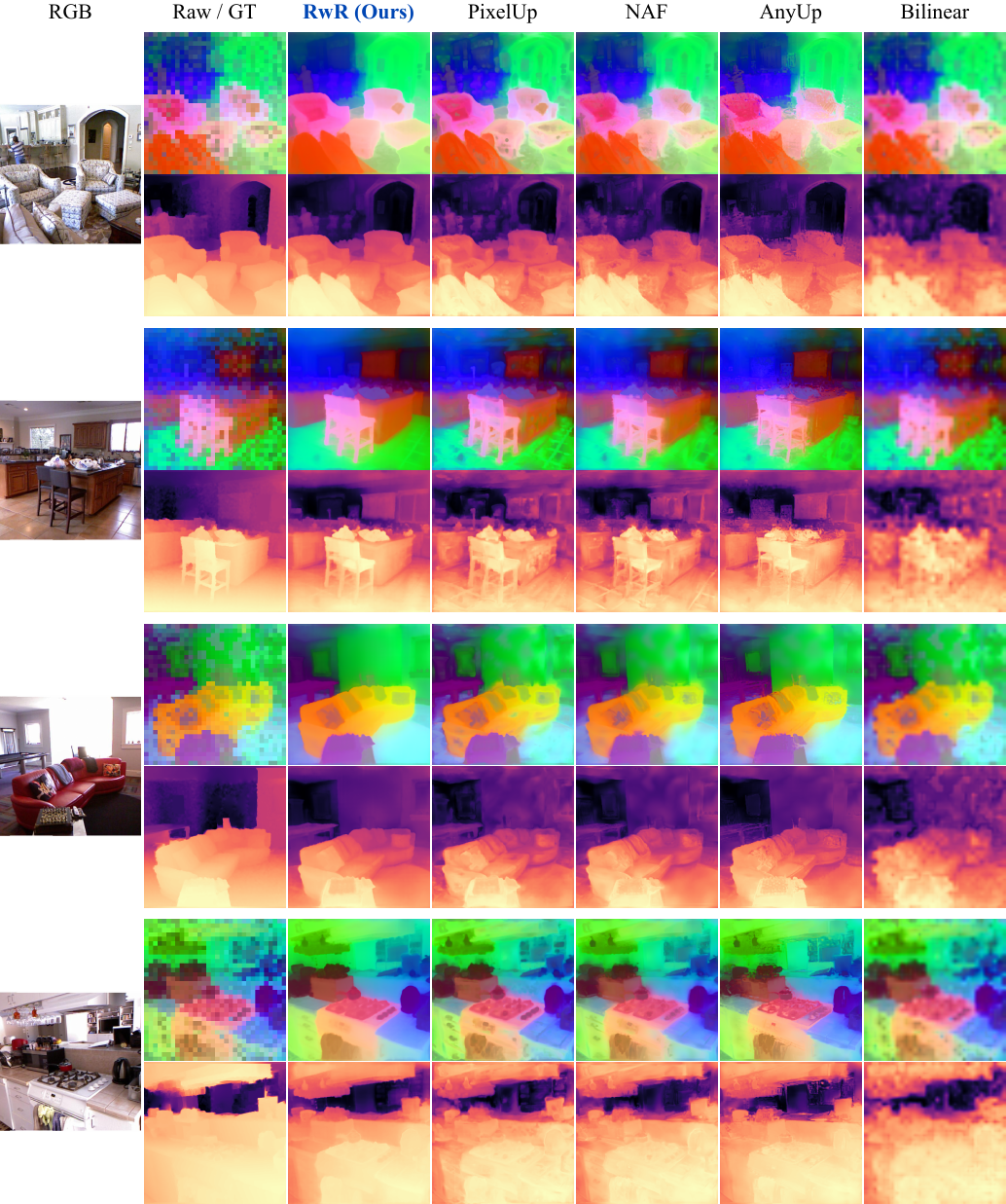}
\captionsetup{font=footnotesize}
\caption{PCA visualizations of features (top) and depth estimation results (bottom) on NYUv2.}
\label{r69}
\end{figure*}
\clearpage

\begin{figure*}[p]
\centering
\includegraphics[width=\textwidth,height=0.94\textheight,keepaspectratio]{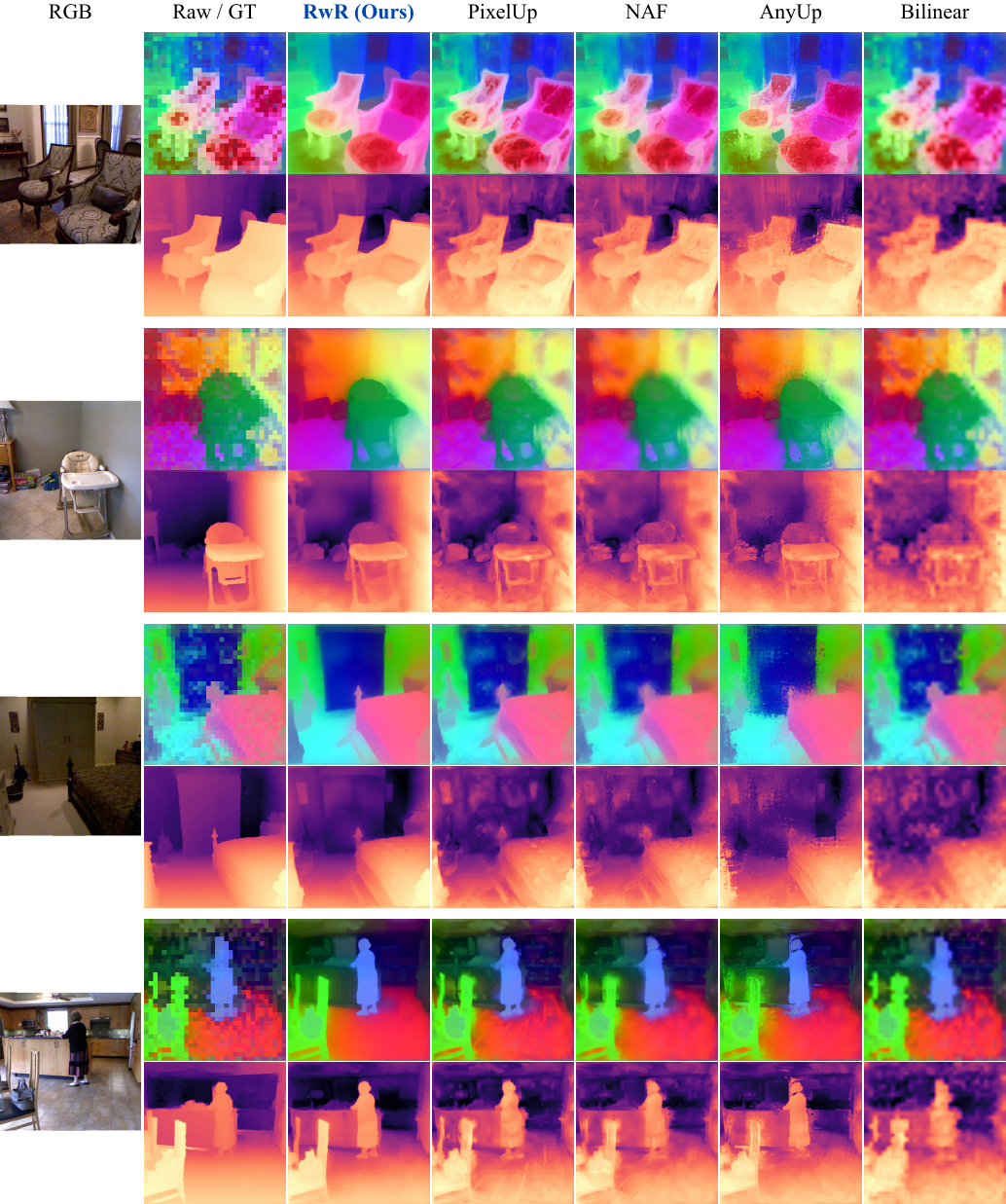}
\captionsetup{font=footnotesize}
\caption{PCA visualizations of features (top) and depth estimation results (bottom) on NYUv2.}
\label{r70}
\end{figure*}
\clearpage

\end{document}